\documentclass[11pt]{article}
\usepackage[margin=1in]{geometry}
\usepackage{amsmath,amssymb,amsthm}
\usepackage{booktabs}
\usepackage{array}
\usepackage{graphicx}
\usepackage{longtable}
\usepackage{algorithm}
\usepackage{algorithmic}
\usepackage[round,authoryear]{natbib}
\usepackage[hidelinks]{hyperref}

\newtheorem{theorem}{Theorem}
\newtheorem{lemma}{Lemma}
\newtheorem{corollary}{Corollary}
\newtheorem{definition}{Definition}

\newcommand{\KL}{\mathrm{KL}}
\newcommand{\KLs}{KL_{s}}
\newcommand{\Dir}{\mathrm{Dirichlet}}

\title{Bayesian Inference for Block-Regularized Cross-Validation:\\ Model Evaluation and Selection in Text Learning}
\author{Jihong Li\thanks{Computing Center, Shanxi University, Taiyuan 030006, China.\newline\texttt{lijh@sxu.edu.cn}.} \and Yan Xue\thanks{School of Computer and Information Technology, Shanxi University, Taiyuan 030006, China.\newline\texttt{202012407011@email.sxu.edu.cn}.} \and Ruibo Wang\thanks{Computing Center, Shanxi University, Taiyuan 030006, China.\newline\texttt{wangrb@sxu.edu.cn}.} \and Xingli Yang\thanks{School of Mathematics and Statistics, Shanxi University, Taiyuan 030006, China.\newline\texttt{yangxingli@sxu.edu.cn}.} \and Xuefei Cao\thanks{School of Automation and Software Engineering, Shanxi University, Taiyuan 030006, China.\newline\texttt{caoxf@sxu.edu.cn}.} \and Yu Wang\thanks{Computing Center, Shanxi University, Taiyuan 030006, China.\newline\texttt{wangyu@sxu.edu.cn}.}}
\date{}

\begin{document}
\maketitle

\begin{abstract}
In supervised learning on text data, model evaluation and selection are usually carried out by hold-out (HO) or $K$-fold cross-validation, and models are compared directly through point estimates of performance on a validation set. Because the annotated units of text data are attached to sentences or documents, the smallest unit of a split can only be a sentence or a paragraph; random splitting therefore readily yields inconsistent class-label distributions between the training and validation sets, the evaluation conclusion depends heavily on a single split, and reproducibility is low. At the same time, the modeling process as a whole lacks quantitative statistical inference, so that the genuine difference between models can hardly be separated from the random variation induced by sampling.

To address these issues, this paper treats data splitting as a problem of experimental design and data analysis, proposes a block-regularized cross-validation ($m{\times}2$ BCV) approach to modeling, and builds a unified Bayesian inferential framework for the whole modeling process. A Dirichlet--multinomial model is used to derive the posterior distribution of the class-label frequencies of text data; the KL divergence measures the distributional consistency between the training and validation sets; an analytical result is given for the minimum sample size $n$ required for modeling under different splitting proportions; under $m{\times}2$ BCV the sampling distribution of the confusion matrix is derived, together with the posterior distributions of the simple-average and vote-aggregated estimators of accuracy ($Acc$), precision ($P$), recall ($R$) and $F_1$, and the superiority of the vote-aggregated estimator is proved; Bayesian hypothesis tests are constructed for model significance, for the comparison of two models, and for the importance of features and hyperparameters; and an algorithm is given for constructing the final model by incremental vote aggregation. In experiments on English semantic role labeling (SRL) with FrameNet 1.7, and in experiments on the reproducibility of English NER and Chinese chunking, model selection under $m{\times}2$ BCV is more reproducible and the final model performs better than with the conventional 8:2 split; the vote-aggregated model attains $F_1=0.7579$ on the FrameNet 1.7 open test set, above the $0.7473$ of the baseline model AGED.

From the perspective of Bayesian statistical inference, this paper provides a modeling methodology for text data in which splits are designable, conclusions testable and results reproducible; the framework applies equally to the fine-tuning and hyperparameter tuning of pre-trained large models on small annotated corpora.
\end{abstract}


\section{Background}

In natural language processing (NLP), statistical machine learning on manually annotated corpora remains the mainstream approach to modeling \citep{CIPS2016}. Even today, when pre-trained large models are widely used, the stages of fine-tuning and hyperparameter tuning still have to be completed on annotated corpora, so research on modeling methods for text data remains of practical importance. In general, supervised learning on text data involves five stages: (1) the design of a data resampling scheme, that is, how to split the corpus into a training set and a validation set; (2) the estimation of performance measures and the model significance test, that is, whether the trained model is significantly better than random guessing; (3) the assessment of the importance of features and hyperparameters, that is, whether the differences between features, or between levels of a hyperparameter, are statistically significant; (4) the significance test for model comparison, that is, whether the difference between candidate models, or between a candidate model and the state of the art (SOTA), is significant; and (5) the construction of the final model to be released.

With the shift towards pre-trained language models, these problems have not disappeared but have become more acute. The prevailing practice is to take a pre-trained model, a BERT-style encoder or a generative large model, fine-tune it on several hundred to several thousand annotated instances, and select among candidate features, prompt templates, adapter architectures and hyperparameters according to the metrics obtained on a validation set. This stage amplifies both the cost and the risk of splitting. First, the annotated corpus is small: after an 8:2 or 9:1 split the validation set often contains only tens to a few hundred instances, so the standard errors of measures such as $F_1$ and precision are large, and the accidental variation of a single split suffices to change the ranking of the models. Second, the fine-tuned model is rather sensitive to the data partition: if near-duplicate instances taken from the same document, or generated from the same template, fall on opposite sides of the split, the metrics on the validation set are inflated. At the same time, low-cost schemes such as parameter-efficient fine-tuning (LoRA, for instance) have reduced the cost of a single training run to an acceptable level, which makes ``train repeatedly under resampling and compare by statistical tests'' feasible again in the large-model setting. The block-regularized cross-validation and the Bayesian inferential framework proposed here therefore apply equally to the fine-tuning and hyperparameter tuning of large models on small annotated corpora: the block constraint keeps the distributions of the training and validation sets as close as possible; the $m{\times}2$ resampling reduces the accidental variation of a single split; and the Bayesian posterior distributions of the measures, together with vote aggregation, yield more reliable rankings of models in the small-sample, high-variance regime.

Current practice usually adopts hold-out (HO) or $K$-fold cross-validation (CV), with an 8:2 HO split between training and validation, or an 8:1:1 split into training, validation and test sets, taken as the standard. Studies by Kyle et al. (2019), Martijn et al. (2018) and Antske et al. (2013) show that for many NLP tasks the difference between performance estimates under different 8:2 splits can reach 20\%, and that different splits can even lead to opposite conclusions, so that reproducibility is poor. Since deep neural networks became the mainstream, models have been highly sensitive to architecture, features and hyperparameters, and the choice of the optimal configuration depends almost entirely on the validation set that happens to be cut out; the larger the distributional gap between the training and validation sets, the lower the reproducibility of the conclusions. New data resampling methods are therefore needed.

From the viewpoint of statistical machine learning theory, a model must be trained and evaluated on the same distribution if reliable conclusions are to be drawn. In conventional modeling of structured tabular data this assumption is largely satisfied: the model is fitted on the training set and assessed on the validation set, following the bias--variance trade-off from empirical risk minimization to structural risk minimization. For deep neural networks with a very large number of parameters, however, the empirical risk on the training set is often close to zero, the classical bias--variance trade-off no longer applies, and model evaluation and selection rest almost entirely on the validation set, whose quality is thus crucial. To evaluate and select a genuinely good model reliably, one has to evaluate it repeatedly on several validation sets from the same distribution and aggregate the results. Yet training a large text model is time-consuming, so resampling on the scale of bagging (bootstrap aggregation) is unrealistic: the number of replications must be limited, the information provided by a single split must be exploited fully, and efficient cross-validated methods for evaluation and selection must be constructed.

Text data also carry structural constraints of their own: annotated units of different classes, named entities in NER for instance, are scattered at random over sentences or paragraphs, whereas the smallest unit of a split can only be a sentence or a paragraph. If the random splitting used for structured tabular data is retained, the distributions of annotated units between the training and validation sets readily differ substantially, the basic assumption of distributional consistency between the two sets is violated, and model evaluation loses its reliable foundation. Moreover, the experimental conclusions of most current papers rest on the outcome of a single HO split, which makes their reliability even more doubtful.

In addition, whatever the resampling scheme, the selection of features and hyperparameters is essentially a problem of model comparison. Since a performance estimate is a random variable, one should not compare estimated values alone but should also carry out the necessary tests of statistical significance; statistical inference must be embedded in every stage of modeling if reliable conclusions are to be reached. For a given splitting scheme, for example, one needs the sampling distribution of the performance estimates in order to judge whether the trained model is significantly better than random guessing (the model significance test), and to assess the importance of features and hyperparameters in the sense of statistical significance, in analogy with the analysis of variance (ANOVA) in statistics rather than with the merely empirical comparison of an ablation study. At the level of individual measures, one further needs the estimators of the usual confusion-matrix measures (accuracy, precision, recall and $F_1$) together with their sampling distributions, and the corresponding analysis of variance and hypothesis tests.

Finally, the goal of modeling is to produce a final model that can be released. The traditional practice is to retrain on the whole corpus with the features and hyperparameters selected through HO evaluation and selection; this implicitly assumes that the hyperparameters selected on the HO split are optimal for the whole corpus, an assumption that hardly holds for most machine learning models. The way in which the final model is constructed therefore also needs to be improved.

To address these problems, this paper treats the splitting of text data as a problem of experimental design and data analysis and, drawing on the ideas of factorial effect models and of the analysis of variance in statistics, builds a modeling methodology based on block-regularized cross-validation ($m{\times}2$ BCV) together with Bayesian statistical inference for the whole process. $m{\times}2$ BCV adds two regularization constraints on top of $m$ replications of two-fold splits, an intragroup constraint and an intergroup constraint: the intragroup constraint keeps the class-label distributions of the training and validation sets within a single split as consistent as possible, and the intergroup constraint controls the size of the sample overlap between different splits and hence preserves the diversity of the sub-models, so that the scheme is suited to text corpora whose splitting units are sentences or documents. Bayesian inference is adopted here because the estimators of the measures are not normally distributed and the estimates obtained from repeated splits are correlated, so that the classical effect model and the analysis of variance have to be modified accordingly.

The main contributions of this paper are as follows.

(1) We formulate the splitting of text data as a problem of experimental design, give the overall framework and workflow of $m{\times}2$ BCV modeling, clarify the problems of statistical inference at the stages of split design, measure estimation, significance testing and final model construction, and provide the definition of a split with intragroup and intergroup regularization constraints together with an implementation algorithm.

(2) We show that the posterior distribution of the class-label frequencies of the training and validation sets is a Dirichlet distribution, and measure the distributional consistency of the two sets by the symmetric KL divergence $\KLs$ and by the $JS$ divergence; we prove that, as $n\to\infty$ with $\tau$ fixed and $n\gg K$, both $E[\KLs]$ and $E[JS]$ converge to a finite constant determined only by the number of classes $K$ and the splitting proportion $\tau$, that this constant decomposes into an explicit deterministic leading term $c(K,\tau)$ and $c_{JS}(K,\tau)=\rho(\tau)c(K,\tau)$ with $\frac{1}{4}\le\rho<\frac{1}{2}$, plus an $O(1)$ additive term contributed by the count fluctuation (Theorem~\ref{thm:KL}); that $c(K,\tau)$ and $c_{JS}(K,\tau)$ increase strictly in $\tau$, so that a larger $\tau$ means a larger discrepancy between the two distributions and the 5:5 split gives the smallest; and that at $\tau=1/2$ the leading term vanishes and the limits are due entirely to the count fluctuation, $E[\KLs]\to K-1$ and $E[JS]\to(K-1)/4$. On this basis we analyse the minimum sample size $n$ required for modeling under different splitting proportions.

(3) Under $m{\times}2$ BCV we derive the sampling distribution of the confusion matrix and the posterior distributions of the simple-average and vote-aggregated estimators of accuracy ($Acc$), precision ($P$), recall ($R$) and $F_1$; we prove that the expectation of the vote-aggregated estimator is non-decreasing in $m$, is strictly larger than that of the simple-average estimator, and has a non-trivial limiting upper bound (Theorem~\ref{thm:upper}). We further show, under a weak-classifier condition, that vote aggregation increases the mode, the expectation and the signal-to-noise ratio of the posterior probabilities as $m$ grows, which improves the robustness of the estimator.

(4) We construct a Bayesian hypothesis test for the comparison of two models, and hence a test of whether a model is significantly better than random guessing; we give upper and lower bounds on the Bayes factor in terms of the signal-to-noise ratio of the difference between the two measures (Theorem~\ref{thm:bfs}), and correct the threshold of the test through the splitting error $e(\nu)$ and the multiple-comparison correction coefficient $\gamma$.

(5) We give a Bayesian test for the comparison of levels of features and hyperparameters, and classify the importance of features and hyperparameters by degree of significance, which replaces the empirical judgement of an ablation study.

(6) We give an algorithm for constructing the final model by incremental vote aggregation and validate the methodology on the English semantic role labeling (SRL) task with FrameNet 1.7: the vote-aggregated model attains $F_1=0.7579$, above the $0.7473$ of the baseline model AGED; in reproducibility experiments on Chinese SRL, English NER and Chinese chunking, model selection and the conclusions of the tests under $m{\times}2$ BCV are clearly more reproducible than under the conventional 8:2 split.

The rest of the paper is organized as follows. Section~2 presents the main ideas and the overall framework of the methodology; Section~3 describes the distribution of text data and analyses the relation between the splitting proportion and the minimum sample size; Section~4 gives the constraints on the split and the implementation algorithm for $m{\times}2$ BCV; Section~5 derives the cross-validated estimators of the performance measures and their sampling distributions; Section~6 presents the Bayesian tests for comparing the performance of two models; Section~7 discusses model selection; Section~8 reports experiments on semantic role labeling and other tasks; Section~9 concludes the paper.

\subsection{Related work}

Related research falls into three lines: the variance of cross-validation estimators and split design, block-regularized cross-validation, and statistical inference in model evaluation.

\textbf{(1) Variance of cross-validation estimators and split design.} Dietterich compared the variance and the number of training instances consumed by several resampling estimators and gave a resampled $t$-test \citep{Dietterich_1998}; Alpaydin derived a resampled $F$-test on this basis \citep{Alpaydin_1999}; Yildiz gave a corrected pairwise test for one-versus-all rule induction \citep{yildiz2013omnivariate}; and Benavoli et al. argued for replacing frequentist tests by Bayesian analysis \citep{Benavoli2016Time}. A common premise of these studies is that the splits are constructed at random, so that the variance of the estimator can only be accepted passively and cannot be controlled at the design stage.

\textbf{(2) Block-regularized cross-validation.} Markatou et al. analysed the effect of the number of overlapping instances between two training sets on the variance of cross-validation, showing that the overlap follows a hypergeometric distribution with expectation one quarter of the sample size \citep{Markatou2005}; on this basis Wang et al. proposed a block-regularized $m{\times}2$ cross-validation, which constrains the overlap between any two training sets to a neighbourhood of $n'/4$, constructs the splits by means of a two-level orthogonal array, and shows that the covariance between estimators is smallest when the overlap equals $n'/4$, with an analytic expression in a special case and simulation support in the general case \citep{Wang2017}. Along the same line, a test based on $3{\times}2$ block-regularized cross-validation \citep{Wang2014blocked3x2}, a measure of the quality of a split \citep{Wang2015partition}, and an adaptation to Chinese text data \citep{WangRB2019CCL} supply, respectively, the test, the measure and the domain application. More recently, Xue et al. formulated the reproducibility of model comparison as a probability function of the conclusion, showed that reproducibility is dominated by the signal-to-noise ratio of the performance estimator, and gave a hybrid estimator based on $3{\times}2$ BCV \citep{Xue2023EMNLP}; for the comparison of the measures themselves, Wang and Li gave a Bayesian test of $P$, $R$ and $F_1$ for two models \citep{Ruibo2019BayesTest}. In addition, within the $5{\times}2$ BCV framework, previous work compresses the ten correlated contingency tables into a single effective contingency table and constructs on it a McNemar test for comparing two classification algorithms \citep{WangRB2023mcnemar}, a study currently available as a preprint.

\textbf{(3) Statistical inference in model evaluation.} Hagmann et al. characterized performance differences involving random factors by a linear mixed-effects model, drew inferences by a generalized likelihood ratio test, and gave a variance-component analysis and a reliability coefficient \citep{Hagmann2023}; Iyengar et al. compared, from an asymptotic viewpoint, the bias of $K$-fold cross-validation with that of the plug-in estimator and the accuracy of interval coverage \citep{Iyengar2024}. Such studies provide general inferential tools, but they do not address the structural constraint of text data, whose splitting units are sentences and documents, nor do they handle the power-law distribution of the class labels.

In summary, existing work has contributed to split design, variance control and statistical testing, but has not yet brought split design, distributional consistency, posterior distributions of the measures, vote aggregation, significance testing and final model construction into a single framework. This paper addresses exactly this gap: intragroup (label distribution) and intergroup (overlap) regularization constraints are used to control the distributional shift and the variance induced by splitting, and Bayesian posteriors provide inference throughout the modeling process.

\section{Main ideas and overall framework}

In statistical machine learning, the usual data resampling methods include bootstrap, jackknife and cross-validation; the resampling discussed in this paper refers mainly to cross-validation. Which cross-validation scheme to adopt is itself an \textbf{optimization design problem}: given a data set $D_n$ of size $n$, how should it be split into a training set and a validation set so that the conclusions drawn are more reproducible and more reliable in the sense of statistical inference?

In statistical inference, the design of experiments together with the analysis of variance (ANOVA) of effect models are effective tools; they cover the significance test of a model, the contrast tests of effects and the selection of an optimal combination of levels. Conventional statistical machine learning, however, makes little use of these techniques: a model trained on the training set is simply compared on the validation set and a conclusion is drawn, without error analysis and without tests of statistical significance, so that the conclusions are poorly reproducible. Traditional machine learning methodology needs to be improved on this point.

\subsection{Main ideas}

From the viewpoint of experimental design, the design of a data split has to meet four requirements:
\begin{enumerate}
\item the distributions of the training and validation sets should be as consistent as possible, which is the basic assumption of statistical machine learning;
\item the split must be replicated; only replication yields an experimental error and hence makes effective contrast tests possible;
\item the splitting scheme should be easy to implement and of feasible computational complexity;
\item every stage of modeling should be accompanied by inference grounded in statistics.
\end{enumerate}

\subsection{Overall framework}

The overall framework of the supervised learning methodology for text data based on block-regularized cross-validation ($m{\times}2$ BCV) is given in Table~\ref{tab:framework}. The five stages are, in order, the design of the data resampling scheme, measure estimation and the model significance test, the assessment of the importance of features and hyperparameters, the test of model comparison, and the construction of the final releasable model; each stage comes with the corresponding Bayesian inference.

\begin{table}[!tbp]
\scriptsize
\renewcommand{\arraystretch}{1.02}
\caption{\textbf{Workflow of block-regularized cross-validation ($m{\times}2$ BCV) modeling: comparison of methods and Bayesian inference}}\label{tab:framework}
\begin{tabular*}{\textwidth}{@{\extracolsep{\fill}}>{\raggedright\arraybackslash}p{3.4cm}>{\raggedright\arraybackslash}p{8.9cm}>{\raggedright\arraybackslash}p{3.3cm}@{}}
\toprule
\textbf{Conventional resampling} & \textbf{Block-regularized CV ($m{\times}2$ BCV)} & \textbf{Bayesian inference} \\
\midrule
\multicolumn{3}{@{}p{15.6cm}}{\textbf{\textcircled{1} Design of the data resampling scheme} (Sections 3 and 4): given $D_n$, how to split so that the training and validation sets may be regarded as drawn from the same distribution}\\
$\bullet$ HO: a random split into a training and a validation set in a fixed proportion (8:2 or 9:1 in common use), repeatable;
$\bullet$ $m{\times}K$ CV: a random equal division into $K$ parts, $K-1$ parts used for training and one for validation in turn, replicated $m$ times
& $\bullet$ whether the sample size suffices is judged from the distributional consistency of the training and validation sets;
$\bullet$ the $n'$ splitting units (sentences or documents) are randomly halved and this is replicated $m$ times, i.e.\ $m$ groups of two-fold cross-validation, subject to the \textbf{block-regularization condition}: (1) between any two groups the number of splitting units shared by the training sets (or by the validation sets) is the same, with expectation $n'/4$; (2) within each group the label distributions of the two sets are consistent, measured by $\KLs$ and bounded by $c$; the scheme is denoted $m{\times}2$ BCV
& $\bullet$ a Dirichlet distribution serves as the posterior of the label frequencies of the two sets, from which an analytic form of $\KLs$ is derived;
$\bullet$ the minimum annotation size is inferred from the $n$ at which $E[\KLs]$ stabilizes \\
\midrule
\multicolumn{3}{@{}p{15.6cm}}{\textbf{\textcircled{2} Measure estimation and model significance test} (Sections 5 and 6): is the trained model significantly better than random guessing?}\\
$\bullet$ HO: one split, one model, evaluated on the validation set;
$\bullet$ $K$-fold CV: a macro-average of the validation results of $K$ trainings
& the validation results of $2m$ sub-models are obtained; within each group the two directions are first macro-averaged into $m$ groups of measures $\nu_i$. The conventional \textbf{simple-average estimator} $\hat\nu_a$ averages the $2m$ results (a macro-average with $\omega=1$); this paper proposes a \textbf{vote-aggregated estimator} $\hat\nu_m$ over the $m$ groups
& $\bullet$ posterior distributions of the vote-aggregated $P$, $R$, $F_1$, together with unbiasedness, variance and reproducibility;
$\bullet$ the test $H_0:\nu_m>\nu_a$ vs $H_1:\nu_m\le\nu_a$, with the threshold corrected by $e(\nu)$ (Section 6)\\
\midrule
\multicolumn{3}{@{}p{15.6cm}}{\textbf{\textcircled{3} Importance of features and hyperparameters} (Sections 6 and 7): ranking or classifying features and hyperparameters by the measures}\\
ablation experiments under HO or $K$-fold CV, comparing the measures at different settings
& each feature (hyperparameter) is given 2--3 levels, combined according to the $L_{18}(2*3^7)$ orthogonal array; the vote-aggregated estimate of $\nu$ is computed at each level and its importance judged by the Bayes factor
& Bayesian tests for all pairwise contrasts of levels, with the threshold corrected by $e(\nu)$ and $\gamma$, classified by the evidence grades of \citet{Kass1995} \\
\midrule
\multicolumn{3}{@{}p{15.6cm}}{\textbf{\textcircled{4} Test of model comparison} (Section 6): comparison of the best model with the remaining candidates}\\
direct comparison and ranking of the estimated measures, or comparison with a baseline model, without error analysis
& for a candidate set $\mathcal{M}=\{h_1,\dots,h_s\}$ the estimates $\hat\nu_m(h_i)$ are computed and ranked; the top-ranked model is tested pairwise against every other model, and those without a significant difference are merged into the optimal model subset $\mathcal{M}^*$
& $\bullet$ the test $H_0:\nu^A>\nu^B$ vs $H_1:\nu^A\le\nu^B$, with the threshold corrected by $e(\nu)$ and $\gamma$;
$\bullet$ the bias of the top-ranked model, which results from selection, is absorbed by $e(\nu)$;
$\bullet$ the comparison test against the baseline model \\
\midrule
\multicolumn{3}{@{}p{15.6cm}}{\textbf{\textcircled{5} Final releasable model} (Sections 7 and 8)}\\
all the data (training plus validation) are used to \textbf{retrain a single model}, without aggregation
& a \textbf{vote-aggregated model} is built from $\mathcal{M}^*$: sub-models without a significant difference in performance are aggregated by voting, which reduces the variance of a single split and avoids the performance fluctuation caused by full retraining, and no new model has to be trained
& $\bullet$ the vote-aggregated $P$, $R$, $F_1$ of the aggregated model under $m{\times}2$ BCV serve as the performance estimates;
$\bullet$ evaluation and comparison on an open test set \\
\bottomrule
\end{tabular*}
\par\smallskip
\noindent\parbox{\textwidth}{\footnotesize Note: HO denotes hold-out, $K$-fold CV denotes $K$-fold cross-validation; this paper takes $m=15$ and splitting proportion $\tau=1/2$ (i.e.\ 5:5), the choice of $m$ being justified in Section 8; $n$ is the total number of annotated units and $n'$ the total number of splitting units (sentences or documents); $\nu$ is the performance measure to be estimated, which may be $P$, $R$ or $F_1$; $c$ is the upper bound on the intragroup distributional consistency.}
\end{table}

\section{Describing the distribution of text data}

What is meant by the distribution of a data set in the text setting? This is itself an open problem in natural language processing (NLP). Here we may as well \textbf{describe the distribution of text data solely by the probability distribution of the class labels of the corpus}. We shall argue from the viewpoint of the distributional consistency of the training and validation sets that, for a given data set, a 5:5 split is better than the conventional 8:2 and 9:1 splits, and we analyse the minimum sample size $n$ required by the requirement of distributional consistency.

The notation used in this paper is as follows.

$D_n$: a given text data set (corpus).

$n$: the total number of \textbf{annotated units} of the NLP task in $D_n$. In named entity recognition (NER), for instance, $n$ is the total number of named entities of all types in the data set; in semantic role labeling (SRL) it is the total number of semantic roles of all types.

$n'$: the total number of basic \textbf{splitting units} of the text data, which may be sentences or documents depending on the task. In text classification the splitting unit is the document; in NER, part-of-speech (POS) tagging and SRL it is usually the sentence.

$I=\{1,2,\dots,n'\}$: the index set of the splitting units of the text data set.

$m{\times}2$ CV: $m$ replications of two-fold cross-validation with random splits.

$m{\times}2$ BCV: block-regularized cross-validation, a special $m{\times}2$ CV with splitting constraints.

$m{\times}8{:}2$ HO: hold-out cross-validation with $m$ random 8:2 splits into training and validation sets.

$m{\times}5$ CV and $m{\times}10$ CV: $m$ replications of 5-fold and 10-fold cross-validation.

\subsection{The Dirichlet distribution of the class labels of text data}

Suppose that the data set $D_n$ has $K$ distinct class labels with frequencies $\alpha=(n_1,n_2,\dots,n_K)$ and $n_1+n_2+\dots+n_K=n$. Then the distribution of $D_n$, denoted by $\mathrm{distr}(D_n)$, can be approximated by a Dirichlet distribution, written $\Dir(\alpha|D_n)$.

In fact the frequency distribution of the class labels should be the multinomial distribution $\mathrm{Multinomial}(n;p^{(1)},p^{(2)},\dots,p^{(K)})$. If $(p^{(1)},p^{(2)},\dots,p^{(K)})\sim \Dir(\lambda,\lambda,\dots,\lambda)$, then the posterior distribution of the class-label frequencies $(\hat p^{(1)},\hat p^{(2)},\dots,\hat p^{(K)})$ is $\Dir(\alpha|D_n)$, that is,
\[
(\hat p^{(1)},\hat p^{(2)},\dots,\hat p^{(K)})\sim \Dir(\alpha|D_n)=\Dir(n_1+\lambda,n_2+\lambda,\dots,n_K+\lambda).
\]
The usual choice $\lambda=1$ corresponds to the uniform prior, that is, to a non-informative prior.

Accordingly, the distributions of the class labels of the training and validation sets are written as
\[
\Dir(\alpha^{(t)}|D^{(t)}),\qquad \alpha^{(t)}=(n_1^{(t)}+1,n_2^{(t)}+1,\dots,n_K^{(t)}+1),\quad \sum_{i=1}^{K}n_i^{(t)}=n^{(t)},
\]
\[
\Dir(\alpha^{(v)}|D^{(v)}),\qquad \alpha^{(v)}=(n_1^{(v)}+1,n_2^{(v)}+1,\dots,n_K^{(v)}+1),\quad \sum_{i=1}^{K}n_i^{(v)}=n^{(v)},
\]
where $n^{(t)}$ is the total number of class labels in the training set and $n_i^{(t)}$ the number of labels of class $i$ in the training set, $n^{(v)}$ and $n_i^{(v)}$ being defined analogously for the validation set, and $K$ is the total number of classes.

Since the divergence between two Dirichlet distributions is
\begin{align}
\KL&\left[\Dir(\alpha^{(t)}|D^{(t)})\,\|\,\Dir(\alpha^{(v)}|D^{(v)})\right]\notag\\
&=\log\frac{B(\alpha^{(t)})}{B(\alpha^{(v)})}+\sum_{i=1}^{K}\left(n_i^{(t)}-n_i^{(v)}\right)\left[\psi(n_i^{(t)}+1)-\psi(n^{(t)}+1)\right],
\end{align}
where $\psi(\cdot)$ is the digamma function, the logarithmic derivative of the gamma function, and $B(\cdot)$ is the multivariate beta function.

For brevity, the posterior distributions corresponding to the training and validation sets obtained from a split are denoted by $\mathcal{F}^{(t)}=\Dir(\alpha^{(t)}|D^{(t)})$ and $\mathcal{F}^{(v)}=\Dir(\alpha^{(v)}|D^{(v)})$, and their symmetric KL divergence by
\begin{equation}
\KLs\left(\mathcal{F}^{(t)},\mathcal{F}^{(v)}\right)=\frac{1}{2}\left\{\KL\left(\mathcal{F}^{(t)}\,\|\,\mathcal{F}^{(v)}\right)+\KL\left(\mathcal{F}^{(v)}\,\|\,\mathcal{F}^{(t)}\right)\right\}.
\end{equation}
If the mixture of the two distributions is taken as the reference, the Jensen--Shannon ($JS$) divergence can be defined as
\begin{align}
JS&\left(\mathcal{F}^{(t)},\mathcal{F}^{(v)}\right)\notag\\
&=\frac{1}{2}\Big\{\KL\big[\Dir(\alpha^{(t)}|D^{(t)})\,\|\,\Dir(\alpha^{(1/2)}|D_n)\big]\notag\\
&\qquad+\KL\big[\Dir(\alpha^{(v)}|D^{(v)})\,\|\,\Dir(\alpha^{(1/2)}|D_n)\big]\Big\},
\end{align}
where, by the definition of the $JS$ divergence, for any split of $D_n$ one obtains $\Dir(\alpha^{(1/2)}|D_n)=\frac{1}{2}[\Dir(\alpha^{(t)}|D^{(t)})+\Dir(\alpha^{(v)}|D^{(v)})]$, with $\alpha^{(1/2)}=(\frac{n_1}{2}+\lambda,\frac{n_2}{2}+\lambda,\dots,\frac{n_K}{2}+\lambda)$.

\begin{theorem}\label{thm:KL}
Let the annotated units of the text data be split at random in a fixed proportion $\tau=n^{(t)}/n\in[1/2,1)$ (5:5 corresponds to $\tau=0.5$, 8:2 to $\tau=0.8$ and 9:1 to $\tau=0.9$), giving a training set $D^{(t)}$ and a validation set $D^{(v)}$, so that $n^{(t)}$ and $n^{(v)}$ grow with the total sample size $n$ at fixed proportions and $n^{(t)}+n^{(v)}=n$. If the counts $n_i^{(t)}$ and $n_i^{(v)}$ of every class tend to infinity as $n\to\infty$, then:
\begin{enumerate}
\item[(i)] in the sense that $\tau\in(1/2,1)$ is fixed and $n\gg K$ (the sample size is far larger than the number of classes), the expectations of the symmetric KL divergence and of the $JS$ divergence both converge to a finite constant determined only by the number of classes $K$ and the splitting proportion $\tau$, independent of $n$, and this constant can be written as a deterministic leading term plus an additive term:
\[
E\left[\KLs\right]\rightarrow c(K,\tau)+\kappa(K,\tau),\qquad
E\left[JS\right]\rightarrow c_{JS}(K,\tau)+\kappa_{JS}(K,\tau),\qquad n\rightarrow\infty,
\]
where the deterministic leading term determined by the splitting proportion is
\[
c(K,\tau)=\frac{(K-1)(2\tau-1)^{2}}{4\tau(1-\tau)},\qquad c_{JS}(K,\tau)=\rho(\tau)\,c(K,\tau),
\]
$\kappa(K,\tau)$ and $\kappa_{JS}(K,\tau)$ are the $O(1)$ additive terms contributed by the count fluctuation, whose size depends on $\tau$ (no general analytic form is available; see Table~4 for numerical values). $\rho(\tau)$ is determined only by the splitting proportion and is independent of the number of classes $K$, and satisfies $\frac{1}{4}\le\rho(\tau)<\frac{1}{2}$: $\rho\to1/4$ as $\tau\to1/2$, and $\rho\to1/2$ as $\tau$ approaches 1. Numerical checks for $K=2,5,10,51$ and $n=5\times10^{6}$ give the same set of $\rho$, for instance $\rho\approx0.251,0.302,0.356,0.467$ at $\tau=0.55,0.8,0.9,0.99$. At $\tau=1/2$ the leading term vanishes and the limit is given by the additive term alone, see item (iii).

\item[(ii)] for fixed $K$, both $c(K,\tau)$ and $c_{JS}(K,\tau)$ are strictly increasing in $\tau$ on $(1/2,1)$; that is, the more unbalanced the sample sizes of the training and validation sets, the larger the deterministic leading term of the discrepancy between the two label distributions.

\item[(iii)] at $\tau=1/2$ (the 5:5 split) the leading terms $c(K,\tau)$ and $c_{JS}(K,\tau)$ degenerate to zero and the limit is given entirely by the additive term, which has to be stated separately: here $\Delta_k=n_k^{(t)}-n_k^{(v)}$ has zero mean and standard deviation $O(\sqrt{n})$, so that the premise of item (i), namely replacing empirical proportions by the population class proportions, no longer holds. Taking this fluctuation into account,
\[
\lim_{n\rightarrow\infty}E\left[\KLs\left(\mathcal{F}^{(t)},\mathcal{F}^{(v)}\right)\right]=K-1,\qquad\lim_{n\rightarrow\infty}E\left[JS\left(\mathcal{F}^{(t)},\mathcal{F}^{(v)}\right)\right]=\frac{K-1}{4},
\]
that is, $\kappa(K,1/2)=K-1$ and $\kappa_{JS}(K,1/2)=(K-1)/4$, neither of which vanishes. Hence, on $\tau\in[1/2,1)$, both $E[\KLs]$ and $E[JS]$ attain their minimum at $\tau=1/2$, the corresponding minima being $K-1$ and $(K-1)/4$; in other words, the discrepancy between the label distributions of the two sets is smallest when their sample sizes are equal, that is, under the 5:5 split.
\end{enumerate}
Here $E(\cdot)$ denotes the expectation over the random splits at a fixed splitting proportion.
\end{theorem}

\textbf{Remark.} The limits above are limits \textbf{in expectation}. As random variables, $JS$ and $\KLs$ do not converge to a constant: the value of a single split still shows a random scatter of order $O(1)$ around the expectation; see the applicability conditions at the end of the proof.

\textbf{On the two symbols $JS$ and $\KLs$.} The two are not interchangeable: $JS$ takes the mixture distribution $\mathcal{M}=\frac{1}{2}(\mathcal{F}^{(t)}+\mathcal{F}^{(v)})$ as its reference, is bounded ($0\le JS\le\ln 2$) and is convenient for comparison with distributional distances in the literature; $\KLs$ takes each of the two as the reference of the other, is one half of the Jeffreys divergence and is unbounded. Their ratio is not a constant: as $\tau\to1/2$, $JS/\KLs\to1/4$ (so $\KLs$ is about four times $JS$), and the ratio tends to $1/2$ (about twice) as $\tau$ increases. Both the simulations of Section 3 and the intragroup constraint of Section 4 are based on $\KLs$; throughout the paper, ``KL divergence'' without a subscript always means $\KLs$.

\textbf{Proof.} Write $\Delta_k=n_k^{(t)}-n_k^{(v)}$. The parameters of the two posteriors are $\alpha^{(t)}=(n_1^{(t)}+1,\dots,n_K^{(t)}+1)$ and $\alpha^{(v)}=(n_1^{(v)}+1,\dots,n_K^{(v)}+1)$, with sums $\alpha^{(t)}_0=n^{(t)}+K$ and $\alpha^{(v)}_0=n^{(v)}+K$. Since $0\le JS\le\ln 2$, $E[JS]$ is uniformly bounded, so it suffices to derive the limit of $\KLs$ first and then to obtain the limit of $JS$ from the identity relating the two. The proof proceeds in three steps: the first derives the explicit limit of $\KLs$; the second obtains $c_{JS}(K,\tau)$ from the identity relating $JS$ and $\KLs$; the third discusses monotonicity and the singular case $\tau=1/2$, proving items (ii) and (iii).

\textbf{Step 1 (explicit limit of the symmetric KL divergence, item (i)).} For Dirichlet distributions,
\begin{equation}
\KL\left[\Dir(\alpha)\,\|\,\Dir(\beta)\right]=\ln\frac{B(\beta)}{B(\alpha)}+\sum_{k=1}^{K}\left(\alpha_k-\beta_k\right)\left[\psi(\alpha_k)-\psi(\alpha_0)\right].\label{eq:KL_dir}
\end{equation}
Adding the two directions of the KL divergence cancels the $\ln B$ terms; noting $\alpha^{(t)}_0=n^{(t)}+K$ and $\alpha^{(v)}_0=n^{(v)}+K$, we obtain
\begin{equation}
\KLs=\frac{1}{2}\sum_{k=1}^{K}\Delta_k\left[\psi(\alpha_k^{(t)})-\psi(\alpha_k^{(v)})\right]-\frac{1}{2}\left(n^{(t)}-n^{(v)}\right)\left[\psi(\alpha_0^{(t)})-\psi(\alpha_0^{(v)})\right].\label{eq:KLs_psi}
\end{equation}
From $\psi(m)=\ln m-\frac{1}{2m}+O(m^{-2})$ and
\[
\frac{1}{\alpha_k^{(v)}}-\frac{1}{\alpha_k^{(t)}}=\frac{\Delta_k}{\alpha_k^{(t)}\alpha_k^{(v)}},\qquad
\frac{1}{\alpha_0^{(v)}}-\frac{1}{\alpha_0^{(t)}}=\frac{n^{(t)}-n^{(v)}}{\alpha_0^{(t)}\alpha_0^{(v)}},
\]
we get
\begin{align}
\psi(\alpha_k^{(t)})-\psi(\alpha_k^{(v)})&=\ln\frac{\alpha_k^{(t)}}{\alpha_k^{(v)}}+\frac{\Delta_k}{2\,\alpha_k^{(t)}\alpha_k^{(v)}}+O(n^{-2}),\notag\\
\psi(\alpha_0^{(t)})-\psi(\alpha_0^{(v)})&=\ln\frac{\alpha_0^{(t)}}{\alpha_0^{(v)}}+\frac{n^{(t)}-n^{(v)}}{2\,\alpha_0^{(t)}\alpha_0^{(v)}}+O(n^{-2}).\label{eq:psi_expand}
\end{align}
Under $n\gg K$ we substitute the population class proportions: $\alpha_k^{(t)}\approx\tau np^{(k)}$, $\alpha_k^{(v)}\approx(1-\tau)np^{(k)}$, $\Delta_k\approx(2\tau-1)np^{(k)}$, $\alpha_0^{(t)}\approx\tau n+K$ and $\alpha_0^{(v)}\approx(1-\tau)n+K$, and note that
\[
\ln\frac{\alpha_k^{(t)}}{\alpha_k^{(v)}}=\ln\frac{\tau}{1-\tau}+\ln\frac{(\tau np^{(k)}+1)(1-\tau)}{\left((1-\tau)np^{(k)}+1\right)\tau}=\ln\frac{\tau}{1-\tau}+\frac{2\tau-1}{\tau(1-\tau)np^{(k)}}+O(n^{-2}).
\]
Substituting \eqref{eq:psi_expand} into \eqref{eq:KLs_psi}, the four groups of terms are
\begin{align}
\frac{1}{2}\sum_{k=1}^{K}\Delta_k\ln\frac{\alpha_k^{(t)}}{\alpha_k^{(v)}}&=\frac{1}{2}(2\tau-1)n\ln\frac{\tau}{1-\tau}+\frac{K(2\tau-1)^{2}}{2\tau(1-\tau)}+O(n^{-1}),\notag\\
\frac{1}{2}\sum_{k=1}^{K}\frac{\Delta_k^{2}}{2\,\alpha_k^{(t)}\alpha_k^{(v)}}&=\frac{K(2\tau-1)^{2}}{4\tau(1-\tau)}+O(n^{-1}),\notag\\
-\frac{1}{2}\left(n^{(t)}-n^{(v)}\right)\ln\frac{\alpha_0^{(t)}}{\alpha_0^{(v)}}&=-\frac{1}{2}(2\tau-1)n\ln\frac{\tau}{1-\tau}-\frac{K(2\tau-1)^{2}}{2(1-\tau)}\cdot\frac{n}{\tau n+K}+O(n^{-1}),\notag\\
-\frac{1}{2}\left(n^{(t)}-n^{(v)}\right)\frac{n^{(t)}-n^{(v)}}{2\,\alpha_0^{(t)}\alpha_0^{(v)}}&=-\frac{(2\tau-1)^{2}}{4\tau(1-\tau)}+O(n^{-1}),\label{eq:KLs_parts}
\end{align}
where the second line uses $\sum_{k}\Delta_k^{2}/(\alpha_k^{(t)}\alpha_k^{(v)})\approx K(2\tau-1)^{2}/(\tau(1-\tau))$. On adding the four lines the terms in $\ln\frac{\tau}{1-\tau}$ cancel, and noting $\frac{n}{\tau n+K}\rightarrow\frac{1}{\tau}$ we obtain
\begin{align}
\KLs&=\frac{(2\tau-1)^{2}}{\tau(1-\tau)}\left[\frac{K}{2}+\frac{K}{4}-\frac{K}{2}-\frac{1}{4}\right]+O(n^{-1})\notag\\
&=\frac{(K-1)(2\tau-1)^{2}}{4\tau(1-\tau)}+O(n^{-1}).\label{eq:KLs_limit}
\end{align}
Hence, when empirical proportions are replaced by population proportions, the deterministic leading term of $\KLs$ tends to $c(K,\tau)$ above; the second-order contribution of the count fluctuation, however, does not vanish as $n$ grows and forms the separate $O(1)$ additive term $\kappa(K,\tau)$ (its origin is described under (d) and its numerical values are given in Table~4 of Section 3.4).

\textbf{Step 2 (the corresponding constant of the $JS$ divergence, item (i)).} By the definition of $JS$ and by \eqref{eq:KL_dir}, the $JS$ divergence of the two posteriors can be written as
\begin{equation}
JS=\frac{1}{2}\KLs+\frac{1}{2}\left[2\ln B\left(\alpha^{(1/2)}\right)-\ln B\left(\alpha^{(t)}\right)-\ln B\left(\alpha^{(v)}\right)\right],\label{eq:JS_vs_KLs}
\end{equation}
where the bracketed quantity is the second-order difference of $\ln B$ at the mid-point. Since $\ln B$ is convex, a second-order expansion at $\alpha^{(1/2)}$ gives
\[
2\ln B\left(\alpha^{(1/2)}\right)-\ln B\left(\alpha^{(t)}\right)-\ln B\left(\alpha^{(v)}\right)=-\frac{1}{4}\Delta^{\top}F\Delta+O\left(\|\Delta\|^{3}\right),
\]
with $F$ the Fisher information matrix of the Dirichlet distribution, while by Step 1 $\KLs=\frac{1}{2}\Delta^{\top}F\Delta+O(\|\Delta\|^{3})$. Hence, when $\|\Delta\|=O(\sqrt{n})$ (that is, $\tau\to1/2$) the quadratic form dominates, $JS=\frac{1}{4}\KLs+o(1)$ and the ratio of the two tends to $1/4$; when $\tau$ is fixed and $\Delta_{k}=(2\tau-1)np^{(k)}=O(n)$, the terms of third and higher order cannot be neglected, and the ratio is a constant $\rho(\tau)$ depending only on $\tau$, so that $c_{JS}(K,\tau)=\rho(\tau)c(K,\tau)$; numerical checks show that $\rho$ is independent of $K$ and that $\frac{1}{4}\le\rho(\tau)<\frac{1}{2}$. The leading terms $c(K,\tau)$ and $c_{JS}(K,\tau)$ of item (i) are thereby determined.

\textbf{Remark.} In the expansion of $\psi$ the term $\frac{1}{2\alpha}$ cannot be dropped: multiplied by the weight $\frac{1}{2}(2\tau-1)n$ it is of order $O(1)$, the same order as what the logarithmic terms leave behind, and omitting it would double the resulting constant.

\textbf{Step 3 (monotonicity of $c(K,\tau)$ and the singular case $\tau=1/2$, items (ii) and (iii)).} From $c(K,\tau)=(K-1)(2\tau-1)^{2}/[4\tau(1-\tau)]$ and the identity $4\tau(1-\tau)+(2\tau-1)^{2}\equiv1$ we have
\begin{align}
\frac{\partial c(K,\tau)}{\partial\tau}&=\frac{K-1}{4}\cdot\frac{4(2\tau-1)\tau(1-\tau)-(2\tau-1)^{2}(1-2\tau)}{\tau^{2}(1-\tau)^{2}}\notag\\
&=\frac{(K-1)(2\tau-1)}{4\tau^{2}(1-\tau)^{2}},
\end{align}
which is positive for $\tau\in(1/2,1)$ since $2\tau-1>0$; hence $c(K,\tau)$ is strictly increasing on $(1/2,1)$ and tends to zero as $\tau\to1/2^{+}$. Since $\rho(\tau)>0$, $c_{JS}(K,\tau)$ is monotone in the same way as $c(K,\tau)$, which proves item (ii).

\textbf{(The singular case $\tau=1/2$.)} Here $n^{(t)}=n^{(v)}$, the second term of \eqref{eq:KLs_psi} vanishes identically, $E(\Delta_k)=0$ and $E\Delta_k^{2}=np^{(k)}(1-p^{(k)})$; expanding $\psi$ at $\alpha_k$ and noting $\psi^{\prime}(\alpha_k)\approx2/(np^{(k)})$ gives
\begin{align}
E\left[\KLs\right]\approx\frac{1}{2}\sum_{k=1}^{K}E\left[\Delta_k^{2}\right]\cdot\frac{2}{np^{(k)}}=\sum_{k=1}^{K}\left(1-p^{(k)}\right)=K-1,
\end{align}
that is, once the drift leading term of the type $(2\tau-1)^{2}$ vanishes at $\tau=1/2$, what remains is the $K-1$ contributed by the count fluctuation; $JS=\frac{1}{4}\KLs+o(1)$ then gives $E[JS]\rightarrow(K-1)/4$. Hence $c(K,1/2)=0$ is only the value of the leading term at that point and must not be read as an absence of discrepancy between the two label distributions under the 5:5 split; together with item (ii), both $E[\KLs]$ and $E[JS]$ attain their minimum at $\tau=1/2$ on $\tau\in[1/2,1)$. Numerically, for $K=2$ and $n=2000$ under a 5:5 split, $E[\KLs]\approx0.96$, in agreement with Figures 1 and 2 and with Table 3. This proves item (iii) and completes the proof. \hfill$\square$

\textbf{Applicability conditions and scope of the proof:}
\begin{enumerate}
\item[(a)] The derivation presupposes that the counts $n_i^{(t)}$ and $n_i^{(v)}$ of every class tend to infinity at the same order as $n$ (that is, $n\gg K$). For the power-law long-tailed distributions common in text data, the counts of rare classes remain of order $O(1)$ for a long time and the premise fails, so that the asymptotic expansion is no longer strictly valid; nevertheless, the Monte Carlo simulations of Section 3 (Figures 1--5) show that under splits at a fixed proportion both $E[\KLs]$ and $E[JS]$ still enter a stable region as $n$ grows, and in the long-tailed case this property is supported empirically by the simulations.
\item[(b)] The theorem concerns splits at a fixed proportion, with $n^{(t)}$ and $n^{(v)}$ given in advance. If an unconstrained split whose size is itself random is used, $n^{(t)}-n^{(v)}$ becomes a random variable and the derivation above must be modified by taking the expectation over the split size; it cannot be applied directly.
\item[(c)] The theorem asserts only that the expectations of $JS$ and $\KLs$ converge to constants; it does not imply that the value of a single split converges.
\item[(d)] The limit in item (i) is obtained under $n\gg K$ and in the sense of replacing the empirical proportions realized by the split with the population class proportions $p^{(k)}$. The discarded terms have two origins: first, the deterministic bias of this replacement, whose residual is $O(n^{-1})$; second, the contribution of the randomness of the realized split to the second-order terms, which does not vanish as $n$ grows and is exactly the source of the additive terms $\kappa(K,\tau)$ and $\kappa_{JS}(K,\tau)$, whose numerical values are given in Table~4 of Section 3.4. Hence $c(K,\tau)$ should be understood as the deterministic part of the distributional discrepancy that is determined by the splitting proportion, and its monotonicity in $\tau$ (a larger discrepancy for larger $\tau$, smallest under the 5:5 split) agrees with the Monte Carlo results of Section 3. The derivation of the leading term further requires $\tau>1/2$; at $\tau=1/2$ the leading term vanishes and the limit is supplied by the additive term (see item (iii)).
\end{enumerate}

By items (i) and (ii) of Theorem~\ref{thm:KL}, the constants to which the divergence tends under different splitting proportions are not equal, and the deterministic leading term $c(K,\tau)$ is strictly increasing in $\tau$; by item (iii), the divergence is smallest under the two-equal-part (5:5) split.

\textbf{Remark.} Only when the expectation of $JS(\mathcal{F}^{(t)},\mathcal{F}^{(v)})$ has stabilized can its value represent the true discrepancy between the two distributions; a $JS$ distance computed at a large sample size $n$ may therefore be used to measure distributional discrepancy (the $JS$ value of a single split still fluctuates at random). The examples below show that the larger the number of classes, or the more skewed the class distribution, the larger the sample size $n$ required for the expectation of the $JS$ divergence to enter the stable region.

\subsection{Comparison of the KL divergence under different splits}
\label{sec:KLsplit}

We analyse by simulation how the class-label distributions of the training and validation sets depend on the splitting proportion.

\textbf{Simulating the class-label distribution of text data by a power law.} Suppose that $D_n$ contains $K$ classes, labelled $y_i\in\{1,2,\dots,K\}$; let $n_i$ be the number of occurrences of $y_i$, and assume that
\begin{align}
(n_1,n_2,\dots,n_K)\sim\mathrm{Multinomial}(n;p_j,\ j=1,2,\dots,K),
\end{align}
where $p_j$ is the probability of the $j$-th class and $n_1+n_2+\cdots+n_K=n$.

To simulate the class-label proportions $p_j$ of a text data set, we assume that $p_j$ is generated by a power law,
\begin{align}
p_j\propto j^{\alpha},\qquad \alpha<0,\ j=1,2,\dots,K,
\end{align}
that is,
\begin{align}
p_j=P(y_i=j)=\frac{\exp(\beta+\alpha\ln j)}{\sum_{j'=1}^{K}\exp(\beta+\alpha\ln j')},\qquad \alpha<0,\ j=1,2,\dots,K.
\end{align}
Here $\alpha<0$ measures the steepness of the long tail and $\beta$ is the normalizing constant; the two forms are equivalent, since $j^{\alpha}=1/j^{-\alpha}$ for $\alpha<0$. Table~\ref{tab:prior} reports the proportions generated for $K=4$ under several values of $\alpha$ with $\beta=1$.

\begin{table}[htbp]
\centering
\caption{Class proportions $p_j$ generated under different $\alpha$ with $\beta=1$.}
\label{tab:prior}
\begin{tabular}{lcccc}
\toprule
$(\alpha,\beta)$ & $p_1$ & $p_2$ & $p_3$ & $p_4$ \\
\midrule
$(-1,1)$   & 0.4800 & 0.2400 & 0.1600 & 0.1200 \\
$(-2,1)$   & 0.7024 & 0.1756 & 0.0780 & 0.0439 \\
$(-2.5,1)$ & 0.7861 & 0.1390 & 0.0504 & 0.0246 \\
$(-2.6,1)$ & 0.8002 & 0.1320 & 0.0460 & 0.0218 \\
$(-3,1)$   & 0.8491 & 0.1061 & 0.0314 & 0.0133 \\
\bottomrule
\end{tabular}
\end{table}

\begin{figure}[htbp]
\centering
\includegraphics[width=0.78\textwidth]{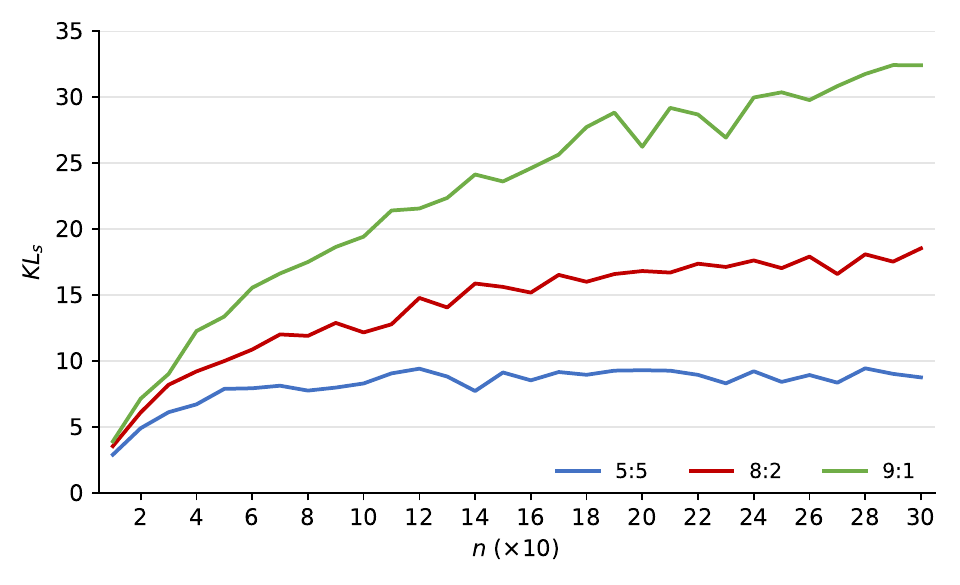}
\caption{KL divergence as a function of $n$ under the three splitting proportions ($K=10$, $\alpha=-1$, $\beta=1$).}
\label{fig:KLn}
\end{figure}

\textbf{Simulation comparison.} We compare the KL divergence between the class labels of the training and validation sets as the data-set size $n$ grows under the $5{:}5$, $8{:}2$ and $9{:}1$ splits (corresponding to 2-fold, 5-fold and 10-fold CV); the results are shown in Figure~\ref{fig:KLn} for $K=10$, $\alpha=-1$, $\beta=1$; each point is the average over 100 independent random splits.

Figure~\ref{fig:KLn} shows that, for a fixed number of classes ($K=10$, $\alpha=-1$, $\beta=1$):

(1) the KL divergence under the $5{:}5$ split is the smallest of the three, so that the two-equal-part split is the reasonable choice;

(2) under $m{\times}2$ CV the expectation of the KL divergence begins to stabilize once $n\ge 100$, whereas $m{\times}5$ CV requires $n>250$ and $m{\times}10$ CV requires $n>300$. Hence, if 5-fold or 10-fold cross-validation is to be used, it should be applied only after the KL divergence between the training and validation distributions has stabilized, that is, when the sample size $n$ is large enough, so that the two distributions can be regarded as consistent.

It should be stressed that in Figure~\ref{fig:KLn} the expectation of the KL divergence rises with $n$ and then stabilizes, but it does not tend to zero as $n$ grows: by item (i) of Theorem~\ref{thm:KL} (the proportions of the power-law population are fixed and positive, so the premise holds asymptotically, while the deviation at finite $n$ is documented by the simulations of Section~\ref{sec:minsample}), this stable value is precisely the constant determined only by the number of classes and the splitting proportion, whose deterministic leading part is $c(K,\tau)$. A smaller KL value computed at a small $n$ therefore does not mean that the two label distributions are more consistent; it means that the sample size is insufficient to resolve their difference. The PAC description of the discrepancy between two discrete distributions given by \citet{Batu2013} shows that only when the sample size $n$ reaches a certain scale can the discrepancy between the two distributions be measured correctly with high probability. This agrees with the trend in Figure~\ref{fig:KLn}: for $n$ in $(10,100)$ the computed KL is small, yet it is not reliable in the PAC sense. This yields the criterion for the minimum sample size adopted in this paper: \textbf{the $n$ at which the expectation of the KL divergence enters its stable region is the minimum sample size required for cross-validation learning under a power-law label distribution}; below this scale the KL divergence itself cannot be measured reliably, and a comparison between different splitting proportions ($5{:}5$ versus $8{:}2$ and $9{:}1$) is out of the question.

For the real movie-review corpus IMDB (50{,}000 sentences, 2 classes of equal size), we draw 1000 examples at random without replacement, keep this sampled data set fixed, and repeat the split 1000 times; the mean and the sample variance of the KL divergence are given in Table~\ref{tab:KL_vs_SA}, and again the KL divergence of the $5{:}5$ split is the smallest.

From the viewpoint of distributional consistency, therefore, \textbf{the conventional $8{:}2$ split of the training and validation sets is not a good split}. But even under the $5{:}5$ split, since the splitting unit of text data is usually a sentence (or a document or a paragraph), additional constraints are needed under random splitting in order to keep the distributional discrepancy as small as possible.

\begin{table}[htbp]
\centering
\caption{Relation between the splitting proportion and the KL divergence on the IMDB corpus.}
\label{tab:KL_vs_SA}
\begin{tabular}{ccccccc}
\toprule
Corpus size & No. of sentiment classes & $5{:}5$ & $6{:}4$ & $7{:}3$ & $8{:}2$ & $9{:}1$ \\
\midrule
50{,}000 sentences & 2 & 0.9489 & 1.0336 & 1.3633 & 2.1504 & 4.3639 \\
(variance)         &   & (1.646) & (1.895) & (2.630) & (4.456) & (11.635) \\
\bottomrule
\end{tabular}
\end{table}

\subsection{Determining the minimum sample size required for modeling from distributional consistency}
\label{sec:minsample}

Given a data set $D_n$ and its class-label frequencies $(\hat p^{(1)},\hat p^{(2)},\dots,\hat p^{(K)})$, a natural question is whether the current sample size $n$ is large enough to guarantee that the posterior label distributions of the training and validation sets agree. This section measures that agreement by $\KLs$ and gives a procedure for deciding the minimum $n$ required.

The aim of this section is twofold. First, assuming the conditions of Theorem~\ref{thm:KL}, we examine whether the expected discrepancy between the training and validation distributions converges to a finite constant as the sample size grows, thus providing a numerical confirmation of the analytic result. Second, for the power-law long-tailed label distributions common in text data, we examine the convergence behaviour and use it to estimate, for different splitting proportions, the minimum annotation scale required for modeling. Note that under a power law the class proportions differ greatly, so that for small $n$ the counts of rare classes are small or even zero, and the requirement of the theorem that all class counts tend to infinity with $n\gg K$ does not hold at finite sample sizes; the finite-$n$ convergence behaviour in the latter case is therefore supported empirically by the simulation results, while the asymptotic conclusion still serves as a reference, of which the agreement between Table~\ref{tab:KL_vs_SA} and the explicit leading part of Section~\ref{sec:additive} is an example.

\begin{figure}[htbp]
\centering
\includegraphics[width=0.78\textwidth]{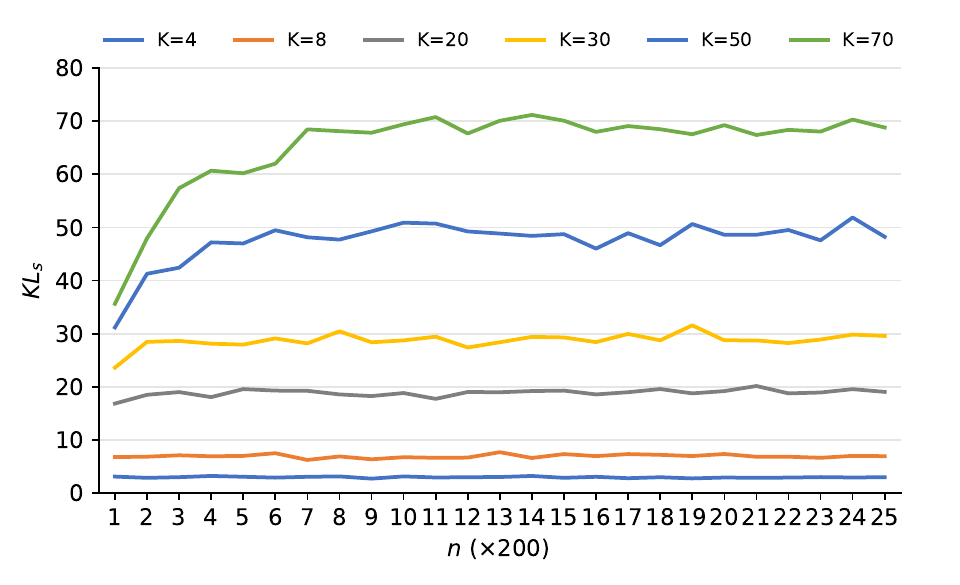}
\caption{$\KLs$ as a function of $n$ for different numbers of classes $K$ (the horizontal axis is scaled by $n/200$; $\alpha=-1$, $\beta=1$).}
\label{fig:Kstable}
\end{figure}

\begin{figure}[htbp]
\centering
\includegraphics[width=0.78\textwidth]{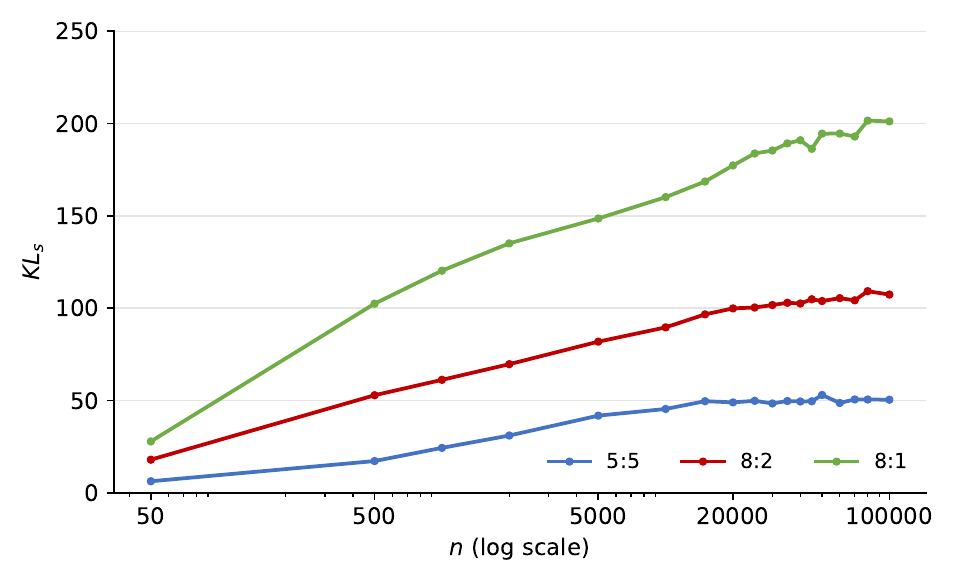}
\caption{$\KLs$ as a function of $n$ under three splitting proportions ($5{:}5$, $8{:}2$, $8{:}1$; $K=51$, $\alpha=-2$, $\beta=1$).}
\label{fig:K51}
\end{figure}

Section~\ref{sec:KLsplit} shows that, at the same $n$, $\KLs$ under 2-fold cross-validation enters the stable region earlier than under 5-fold or 10-fold cross-validation; in other words, from the viewpoint of distributional consistency, 2-fold cross-validation requires the smallest sample size. Here ``stable'' means that the expectation of $\KLs$ approaches its limiting constant (whose deterministic leading part is $c(K,\tau)$) rather than zero. We therefore take the $n$ at which 2-fold cross-validation reaches convergence as the minimum sample size required for modeling: below this scale $\KLs$ itself cannot be measured reliably (see the PAC argument of Section~\ref{sec:KLsplit}), and a comparison between splitting proportions is again out of the question. Figures~\ref{fig:Kstable} and~\ref{fig:K51} show that this minimum sample size varies with the number of classes and with the skewness of the distribution; the simulation procedure and the estimates are given below.

Given $D_n$ and its class-label proportions $(\hat p^{(1)},\hat p^{(2)},\dots,\hat p^{(K)})$, the KL divergence can be computed. Since we assume the class-label frequencies to follow $\mathrm{Multinomial}(n;\hat p^{(1)},\hat p^{(2)},\dots,\hat p^{(K)})$, for each fixed $n$ we simulate the class-label counts $(n_1,n_2,\dots,n_K)$ by Monte Carlo (MC) and split them at random into two equal parts, the counts of the training and validation sets being
\begin{align}
&\left(n_1^{(t)},n_2^{(t)},\dots,n_K^{(t)}\right),\quad \sum_{k=1}^{K}n_k^{(t)}=n^{(t)};\notag\\
&\left(n_1^{(v)},n_2^{(v)},\dots,n_K^{(v)}\right)=\left(n_1-n_1^{(t)},n_2-n_2^{(t)},\dots,n_K-n_K^{(t)}\right),\quad \sum_{k=1}^{K}n_k^{(v)}=n^{(v)};\notag\\
&n^{(t)}+n^{(v)}=n.\notag
\end{align}
Both sets of counts follow multinomial distributions. Taking them as the parameters of the Dirichlet posterior of Section~3.1, we compute $\KLs$ and then increase $n$ step by step until the expectation of $\KLs$ enters the stable region; the corresponding $n$ is the minimum sample size under that setting. To avoid the subjectivity of judging by eye whether the curve has flattened out, we adopt a quantitative convergence criterion: when the sample size is increased by a fixed step, the relative change of the expected KL divergence must stay below a prescribed threshold (0.005 in this paper) for several consecutive steps before convergence is declared, and the corresponding $n$ is taken as the minimum sample size under that setting. For each fixed $n$ the random split is repeated independently many times (100 in this paper) and the results are averaged, so as to suppress the fluctuation of a single simulation; if the count of some class is zero in the training or the validation set, that split is discarded and redrawn, so that empty classes do not disturb the distance measure. This rule in effect conditions the statistic on the set of splits in which all class counts are non-zero, which is in line with the premise of Theorem~\ref{thm:KL} that all class counts tend to infinity, but it makes the estimated expectation at small $n$ systematically too low.

Figure~\ref{fig:Kstable} shows that, whatever the number of classes $K$, the expectation of $\KLs$ rises with $n$ and gradually stabilizes; and the larger $K$, the larger the $n$ needed to enter the stable region (the horizontal axis is $n/200$). For instance, $K=20$ requires roughly $n\gtrsim 1000$ and $K=50$ roughly $n\gtrsim 2000$. This gives a rough estimate of the annotation scale required for model learning from the viewpoint of distributional consistency.

Figure~\ref{fig:K51} shows $\KLs$ as a function of $n$ under the three splitting proportions for $K=51$ and $\alpha=-2$. Compared with Figure~\ref{fig:Kstable} ($\alpha=-1$, $K=50$, about $n\ge 2000$), a more skewed distribution raises the sample size required for the same order of magnitude of classes by one order: under the $5{:}5$ split roughly $n\gtrsim 10^{4}$. Hence, from the viewpoint of distributional consistency, the more skewed the class distribution, the larger the annotation scale required for model learning.

A further comparison of the sample sizes needed for convergence shows that the power-law long-tailed case generally demands a larger annotation scale before the expectation of the distributional discrepancy enters the stable region. The reason is that rare classes have very small proportions in a long-tailed distribution, so that when the total sample is not large, a random split easily leaves rare classes missing from the training or the validation set, or makes their counts fluctuate violently, which keeps disturbing the measurement of the distributional discrepancy; only when the total sample is large enough for the rare classes to be supported by stable counts is the randomness gradually smoothed out. This suggests that, for text tasks with highly imbalanced classes, enlarging the total sample alone is not enough to guarantee the consistency of the splits: rare classes must also be protected in the resampling procedure, which is the reason for introducing the intragroup distributional-consistency constraint later.

We now estimate, for several corpora commonly used in natural language processing---the Chinese FrameNet knowledge base (CFN1.0 and CFN2.0), English FrameNet 1.7, PropBank 2.0, which is widely used in semantic role labelling, and several NER corpora---the minimum annotation scale required for modeling from the viewpoint of the consistency of the training and validation distributions.

(1) PropBank 2.0 is the most widely used corpus for Chinese semantic role labelling (SRL). Each frame (usually a verb) may take a number of arguments (roles): 6 core semantic roles (ARG0--ARG5) and 45 general non-core roles (ARGM, such as the time role ARGM-TMP and the locative role ARGM-LOC), 51 semantic roles in total, whose distribution is clearly skewed ($\alpha\approx-2$). PropBank contains about 120{,}000 sentences, with 3--5 annotated roles per sentence on average, that is, about 360{,}000--600{,}000 annotated roles in total.

Figure~\ref{fig:K51} shows that the two distributions become consistent at about $n>6\times10^{4}$ under the $8{:}1$ split (in Figure~\ref{fig:K51} the corresponding curve is still rising slowly there, so this value should be read as a lower bound), at about $n>2.5\times10^{4}$ under the $8{:}2$ split, and at \textbf{only about $n>10^{4}$ under the $5{:}5$ split}.

Hence the 120{,}000 sentences of PropBank 2.0 (about 360{,}000--600{,}000 annotated roles) already guarantee the consistency of the training and validation distributions under the $8{:}1$ split, and are more than sufficient under the $5{:}5$ split.

(2) The Chinese FrameNet knowledge base (CFN1.0) contains 25 frames and 6690 example sentences, with at least 54 examples per frame, that is, about 30{,}000 annotated roles in total. The role system of CFN is broadly the same as that of FrameNet and PropBank: the roles ARG0--ARG5 of PropBank are named concretely in each frame, and the general non-core roles are essentially the same across frames, so the number of semantic roles is still counted as 51, as in PropBank 2.0. Since the number of classes and the degree of skewness are comparable ($K\approx51$, $\alpha\approx-2$), the estimates of Figure~\ref{fig:K51} can be used directly: about 10{,}000 annotated roles are needed under the $5{:}5$ split and about 60{,}000 under the $8{:}1$ split.

Hence, \textbf{the 6690 sentences of CFN1.0 (about 30{,}000 annotated roles) are not sufficient to guarantee the consistency of the training and validation distributions under the $8{:}1$ split, whereas the $5{:}5$ split is sufficient.}

(3) The Chinese FrameNet knowledge base (CFN2.0) contains 202 frames and about 40{,}000 example sentences, with at least 10 examples per frame, that is, about 200{,}000 annotated roles in total.

Hence the about 200{,}000 annotated roles of CFN2.0 satisfy the distributional-consistency requirement even under the $8{:}1$ split (which requires about 60{,}000).

(4) English FrameNet (FN1.7) contains 1221 frames and about 200 fully annotated documents, with 19{,}875, 2309 and 6722 annotated roles in the training, development and open test sets respectively. If only the training set is used and the semantic roles are again counted as 51, about 10{,}000 annotated roles are needed under the $5{:}5$ split, while the training set already contains 19{,}875: \textbf{the $5{:}5$ random split therefore satisfies the distributional-consistency requirement, whereas the $8{:}1$ split commonly used in the literature (which requires about 60{,}000) does not.}

\textbf{Note 1:} It should be emphasized that if the annotated examples of a single frame are taken as the unit of modeling (each frame defines about 10 frame elements, $K\approx10$), then even under the $5{:}5$ split each frame needs at least about 90 annotated roles when $\alpha\approx-1$ and about 150 when $\alpha\approx-2$ (see Figure~\ref{fig:KLn}).

\textbf{Note 2:} The analysis above also shows that if exemplars of FrameNet are added only to the training set and not to the validation set, the splitting proportion will become more and more skewed, the distributional discrepancy between the training and validation sets will widen accordingly, model selection based on the validation set will become less and less stable, and the reproducibility of the results will become poorer and poorer.

(5) Named entity recognition (NER) corpora.

The Weibo data set has 1350 training sentences (\#NE $=$ 1900), 270 development sentences (410) and 270 test sentences (414), with 8 NE classes and about 2800 NEs in total. The Resume data set has 3819 training sentences (13{,}438), 463 development sentences (1497) and 477 test sentences (1630), with 8 NE classes and about $1.6\times10^{4}$ NEs in total. The OntoNotes 4.0 data set has 15{,}650 training sentences (22{,}400), 4301 development sentences (7600) and 4346 test sentences (7700), with 4 NE classes and about $4\times10^{4}$ NEs in total.

\begin{figure}[htbp]
\centering
\includegraphics[width=0.78\textwidth]{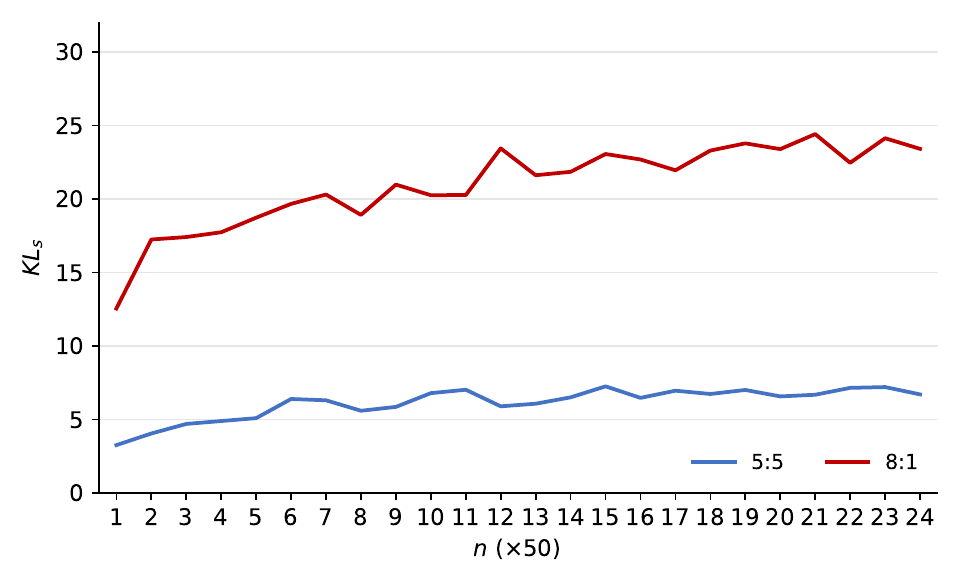}
\caption{$\KLs$ as a function of $n$ under two splitting proportions ($5{:}5$, $8{:}1$) for $K=8$ ($\alpha=-2.5$, $\beta=1$).}
\label{fig:K8a25}
\end{figure}

\begin{figure}[htbp]
\centering
\includegraphics[width=0.78\textwidth]{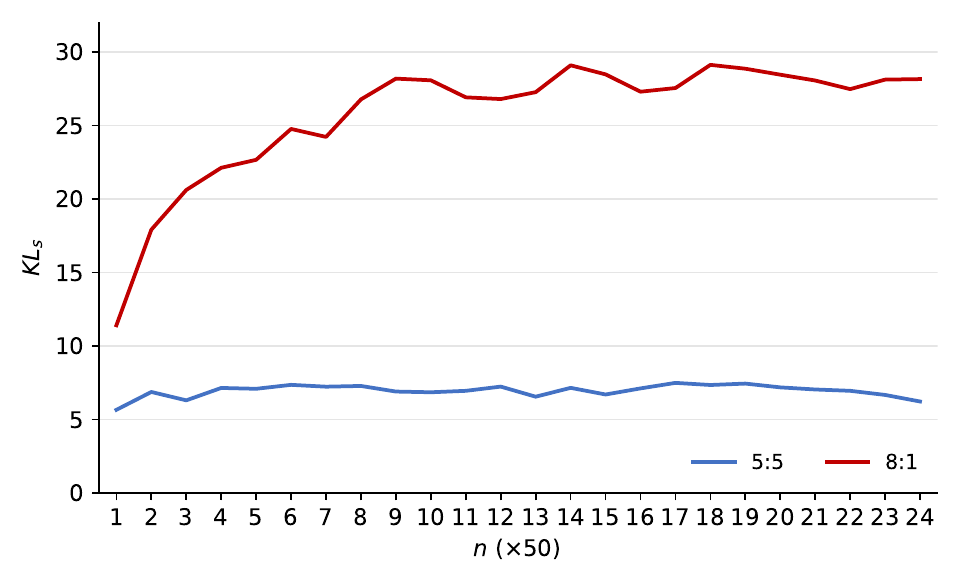}
\caption{$\KLs$ as a function of $n$ under two splitting proportions ($5{:}5$, $8{:}1$) for $K=8$ ($\alpha=-1$, $\beta=1$).}
\label{fig:K8a1}
\end{figure}

If the power-law exponent of the class distribution lies in $\alpha\in[-2.5,-1]$ (in the notation $p_j\propto j^{\alpha}$ with $\alpha<0$), Figures~\ref{fig:K8a25} and~\ref{fig:K8a1} imply that the minimum number of annotation units is about 200--500 under the $5{:}5$ random split and about 800--1200 under the $8{:}1$ split. Hence \textbf{the three NER corpora above all meet the distributional-consistency requirement between the training and validation sets.}

In summary, we obtain the following conclusions.

For a given data set $D_n$, if its distribution is described only by the frequency distribution of the class labels and $D_n$ is split into a training set and a validation set, then:

(1) the Bayesian posterior of the class-label frequencies is a Dirichlet distribution, from which an analytic expression for the KL divergence between the training and validation sets follows; as the sample size tends to infinity, the expectation of $\KLs$ between the two distributions obtained by splitting at a fixed proportion tends to a finite constant, in agreement with item (i) of Theorem~\ref{thm:KL} on the expected $\KLs$ and $JS$ divergences. Extensive simulations show that $\KLs$ under the $5{:}5$ random split is smaller than under the $8{:}2$, $8{:}1$ and $9{:}1$ random splits;

(2) at a given splitting proportion, the empirical label distributions of the training and validation sets both converge to the same power-law population, yet the expectation of the KL divergence between them does not tend to zero: the simulations show that it rises with $n$ and ends up at a finite constant. By the PAC argument of \citet{Batu2013}, the KL discrepancy between two power-law distributions can be measured correctly with high probability only when the sample size reaches a certain scale; the $n$ at which the expectation of the KL divergence enters the stable region in the simulations is therefore the minimum sample size required for cross-validation learning under a power-law label distribution, and the sample size required by the $5{:}5$ random split is smaller than that required by the $8{:}2$, $8{:}1$ and $9{:}1$ random splits;

(3) in summary, the $5{:}5$ random split is preferable to the conventional $8{:}2$, $8{:}1$ and $9{:}1$ random splits.

It should be pointed out that the simulations and estimates of this section are all carried out at the level of class-label frequencies and do not yet involve the block structure inherent in text, such as sentences and documents: even if the label proportions are satisfactory, an unconstrained random split may still destroy the integrity of linguistic units and introduce an additional distributional shift. Moreover, the minimum sample size obtained from the convergence criterion depends on the number of classes, the degree of imbalance and the threshold setting, and is a reference value for the given setting; the class associations and the annotation-unit structure of real corpora will change the convergence behaviour, so that a task-specific check is still needed in practice. The block-regularized $m{\times}2$ BCV resampling framework proposed below imposes an intragroup distributional-consistency constraint and an intergroup sample-overlap constraint at the stage of split design, so as to improve the stability and reproducibility of model evaluation.

\subsection{Magnitude and numerical verification of the additive terms}
\label{sec:additive}

Item (i) of Theorem~\ref{thm:KL} gives an explicit expression only for the deterministic leading part $c(K,\tau)$; the additive terms $\kappa$ and $\kappa_{JS}$ have no general analytic form. To verify this decomposition and to quantify the additive terms, we again use the Dirichlet--multinomial posterior of Section~3.1 in a Monte Carlo study: we take $K=2,5,10,51$, $\tau=0.55,0.7,0.8,0.9,0.95$ and $n=2\times10^{4}$, repeat the experiment independently 4000 times, estimate $E[\KLs]$ and $E[JS]$ directly, and subtract $c(K,\tau)$ and $c_{JS}(K,\tau)=\rho(\tau)c(K,\tau)$ respectively to obtain $\kappa$ and $\kappa_{JS}$; the results are reported in Table~\ref{tab:kappa}.

Table~\ref{tab:kappa} exhibits two stable regularities. First, the ratio $(E[\KLs]-(K-1))/c(K,\tau)$ lies between 1.90 and 2.06 on the 16 cells with $\tau\ge0.7$, that is,
\begin{align}
\kappa(K,\tau)&\approx(K-1)+c(K,\tau),\notag\\
E[\KLs]&\approx(K-1)+2c(K,\tau)=(K-1)\left[1+\frac{(2\tau-1)^{2}}{2\tau(1-\tau)}\right].
\end{align}
This ratio is unchanged as $K$ grows from 2 to 51 and as $n$ grows from $5\times10^{3}$ to $4\times10^{5}$, and it degenerates to $K-1$ as $\tau\rightarrow1/2$, in full agreement with item (iii). Second, the ratio of $E[JS]$ to $E[\KLs]$ depends only on $\tau$ and not on $K$; writing it as $\sigma(\tau)$,
\begin{align}
\sigma(0.55)\approx0.253,\quad\sigma(0.7)\approx0.287,\quad\sigma(0.8)\approx0.330,\quad\sigma(0.9)\approx0.389,\quad\sigma(0.95)\approx0.430,
\end{align}
the values agree to three decimal places over the four values of $K$, and $\sigma\rightarrow1/4$ as $\tau\rightarrow1/2$, in accordance with $JS=\frac{1}{4}\KLs+o(1)$ obtained in the third step of the proof.

It is worth pointing out that $(K-1)+2c(K,\tau)$ is also confirmed independently on a real corpus. For the IMDB corpus of Table~\ref{tab:KL_vs_SA} ($K=2$, 50{,}000 sentences), the measured $\KLs$ under the five splits from $5{:}5$ to $9{:}1$ and the values predicted by the expression above are compared as follows:
\begin{center}
\begin{tabular}{lccccc}
\toprule
Split & $5{:}5$ & $6{:}4$ & $7{:}3$ & $8{:}2$ & $9{:}1$ \\
\midrule
Measured $\KLs$ & 0.9489 & 1.0336 & 1.3633 & 2.1504 & 4.3639 \\
$(K-1)+2c(K,\tau)$ & 1.000 & 1.083 & 1.381 & 2.125 & 4.556 \\
\bottomrule
\end{tabular}
\end{center}
The relative deviations over the five columns range from $-5.1\%$ to $+1.2\%$, which shows that the explicit form ``leading part plus additive term'' also holds on a real corpus.

It should be noted that $c(K,\tau)$ does not always dominate the total: $c/E[\KLs]\approx1\%$ at $\tau=0.55$ and about $45\%$ at $\tau=0.95$. The ``deterministic leading part'' in item (i) should therefore be understood as the part that can be described explicitly in terms of $\tau$, not as the dominant term in magnitude; the property that $E[\KLs]$ increases with $\tau$ and attains its minimum $K-1$ at $\tau=1/2$ follows jointly from the $(K-1)$ term and the $c$ term. If analytic proofs of the two expressions above can be supplied, item (i) can be upgraded to an explicit limit; for the moment we give numerical evidence only.

\begin{table}[!htbp]
\centering
\caption{Numerical verification of the additive terms $\kappa$ and $\kappa_{JS}$ ($n=2\times10^{4}$, 4000 independent replications, $\alpha=-1$, $\beta=1$).}
\label{tab:kappa}
\small
\begin{tabular}{cccccccc}
\toprule
$K$ & $\tau$ & $c(K,\tau)$ & $E[\KLs]$ & $\kappa$ & $c_{JS}(K,\tau)$ & $E[JS]$ & $\kappa_{JS}$ \\
\midrule
2  & 0.55 & 0.010 & 0.980 & 0.970 & 0.003 & 0.247 & 0.245 \\
2  & 0.70 & 0.190 & 1.406 & 1.215 & 0.052 & 0.404 & 0.353 \\
2  & 0.80 & 0.563 & 2.068 & 1.506 & 0.170 & 0.682 & 0.512 \\
2  & 0.90 & 1.778 & 4.507 & 2.730 & 0.633 & 1.753 & 1.120 \\
2  & 0.95 & 4.263 & 9.394 & 5.137 & 1.714 & 4.039 & 2.325 \\
\midrule
5  & 0.55 & 0.040 & 4.083 & 4.043 & 0.010 & 1.031 & 1.021 \\
5  & 0.70 & 0.762 & 5.525 & 4.764 & 0.206 & 1.588 & 1.381 \\
5  & 0.80 & 2.250 & 8.487 & 6.240 & 0.678 & 2.800 & 2.122 \\
5  & 0.90 & 7.111 & 18.024 & 10.927 & 2.528 & 7.009 & 4.481 \\
5  & 0.95 & 17.053 & 38.038 & 21.050 & 6.836 & 16.364 & 9.527 \\
\midrule
10 & 0.55 & 0.091 & 9.159 & 9.068 & 0.023 & 2.314 & 2.291 \\
10 & 0.70 & 1.714 & 12.526 & 10.815 & 0.464 & 3.602 & 3.138 \\
10 & 0.80 & 5.063 & 19.191 & 14.140 & 1.523 & 6.333 & 4.810 \\
10 & 0.90 & 16.000 & 40.962 & 25.024 & 5.676 & 15.939 & 10.264 \\
10 & 0.95 & 38.368 & 85.452 & 47.365 & 15.320 & 36.761 & 21.441 \\
\midrule
51 & 0.55 & 0.505 & 50.961 & 50.459 & 0.126 & 12.906 & 12.780 \\
51 & 0.70 & 9.524 & 68.579 & 59.125 & 2.562 & 19.754 & 17.192 \\
51 & 0.80 & 28.125 & 105.698 & 77.841 & 8.393 & 34.930 & 26.537 \\
51 & 0.90 & 88.889 & 225.056 & 137.659 & 31.064 & 87.622 & 56.558 \\
51 & 0.95 & 213.158 & 465.539 & 258.984 & 82.839 & 200.289 & 117.450 \\
\bottomrule
\end{tabular}
\end{table}

\section{Design of the block-regularized cross-validation scheme for text data}

\subsection{Block-regularized $m\times 2$ cross-validation ($m{\times}2$ BCV)}
\label{sec:m2bcv}

The terminology must first be fixed: by a ``block'' we mean an indivisible \textbf{splitting unit} (a sentence or a document), which differs from the usage of \citet{Wang2017}, where the training and validation sets are called data blocks; in this paper the constraints are imposed at two levels, within a group (between the training and validation sets) and between groups (between different splits), hence the name block-regularized cross-validation.

Let $P_j$ be the set of annotation units contained in the $j$-th splitting unit, with $P_j\cap P_{j'}=\varnothing\ (j\neq j')$ and $\bigcup_{j=1}^{n'}P_j=D_n$; here $n'$ is the number of splitting units and $n=\sum_{j=1}^{n'}|P_j|$ is the number of annotation units ($n'\le n$). The training and validation sets are assembled from whole blocks, that is, $D_i^{(t)}=\bigcup_{j\in I_i^{(t)}}P_j$ and $D_i^{(v)}=\bigcup_{j\in I_i^{(v)}}P_j$, while the counts underlying the accuracy, precision, recall and $F_1$ are taken over annotation units.

\begin{definition}[$m\times2$ block-regularized cross-validation, $m{\times}2$ BCV]
The collection of splits is denoted by
\begin{align}
\mathbb{S}=\{\langle S_i,S_i^{\mathrm T}\rangle:S_i=(I_i^{(t)},I_i^{(v)}),\ S_i^{\mathrm T}=(I_i^{(v)},I_i^{(t)}),\ i=1,2,\dots,m\},
\end{align}
where $\langle S_i,S_i^{\mathrm T}\rangle$ is one of the $m$ two-fold splits, and $S_i^{\mathrm T}$ denotes the exchange of the roles of the training and validation sets, so that every splitting unit serves once as validation set in the two sub-model fits; this is the origin of ``$m\times2$''. Each $S_i$ must satisfy
\begin{align}
I_i^{(t)}\cap I_i^{(v)}=\varnothing,\qquad I_i^{(t)}\cup I_i^{(v)}=I=\{1,2,\dots,n'\},
\end{align}
that is, $(I_i^{(t)},I_i^{(v)})$ is a partition of the index set $I$ of splitting units. In the basic form the parts are equal, $|I_i^{(t)}|=\lceil n'/2\rceil$ and $|I_i^{(v)}|=\lfloor n'/2\rfloor$, so that the two differ in size by at most 1; for even $n'$ this gives $|I_i^{(t)}|=|I_i^{(v)}|=n'/2$. If another proportion is used (e.g.\ $8{:}2$ or $8{:}1$), $m\times2$ specifies only the number of folds and the number of repetitions, while the proportion enters as an independent design parameter, written $|I_i^{(t)}|:n'$; the distributional-consistency analysis of Section~3 and the experiments of Section~8 both use $m{\times}2$ BCV in this sense.
\end{definition}

(1) \textbf{Intragroup constraint.} The intragroup constraint concerns the training and validation sets within a single two-fold split. ``Distributional consistency'' does not mean that the two empirical distributions are identical, but that both come from the same population label distribution: the distribution of text data is itself a complex problem, and here only the distribution of class labels is considered, assumed to follow a power law with population distribution $\pi=(\pi_1,\dots,\pi_K)$ (see Section~3, with parameter $\alpha$). The empirical frequencies $\hat\pi^{(t)},\hat\pi^{(v)}$ of the training and validation sets are both consistent estimators of $\pi$, so ``consistency'' describes the absence of a systematic offset relative to a common population, a random split producing only realized-level fluctuations.

Two finite subsamples from the same distribution nevertheless have a non-zero KL divergence: by Theorem~\ref{thm:KL} of Section~3, at a given splitting proportion the expectation of the symmetric KL divergence $\KLs(D_i^{(t)},D_i^{(v)})$ tends to a finite constant $c^{*}_{\pi}$ (which can be estimated by Monte Carlo from the Dirichlet--multinomial posterior). Hence consistency cannot be described by $\KL=0$; the role of the intragroup constraint is to keep the deviation of every split from this normal level within $c_1$:
\begin{align}
\big|\KLs(D_i^{(t)},D_i^{(v)})-c^{*}_{\pi}\big|<c_1,\qquad i=1,2,\dots,m,
\end{align}
that is, no one of the $m$ splits may be exceptionally unbalanced, which suppresses the fluctuation caused by random splitting. Here $c_1$ is the upper bound of the intragroup constraint: the smaller $c_1$, the closer every split must be to the normal level $c^{*}_{\pi}$. In the construction of Section~\ref{sec:algorithm} it is not prescribed in advance but is given by the deviation actually attained by the selected splits (denoted $c_1^{*}$). Following the way \citet{Wang2017} choose the intergroup regularization parameter (their Note 3), $c_1$ should not exceed the natural magnitude $E|\KLs-c^{*}_{\pi}|$ of the deviation under the same distribution, for otherwise the constraint is vacuous; this magnitude can be obtained from the simulations of Section~3.

(2) \textbf{Intergroup constraint.} The intergroup constraint concerns the relation between different splits and requires that the number of overlapping units between the training sets of any two two-fold splits stay around $n'/4$:
\begin{align}
\big|\phi_{ij}^{(0)}-n'/4\big|<c_0,\quad i,j=1,2,\dots,m;\ i<j,\qquad \phi_{ij}^{(0)}=|I_i^{(t)}\cap I_j^{(t)}|.
\end{align}
The target value $n'/4$ is chosen because, if the $m$ splits were independent, the overlap of two training sets would follow a hypergeometric distribution with expectation exactly $n'/4$ \citep{Markatou2005}; moreover, the simulation and analytic results of \citet{Wang2017} show that the covariance between cross-validation estimators is smallest when the overlap equals $n'/4$, the details being given by the description of $\phi^{(0)}$ and $\phi^{(1)}$ below.

A more general description of the block-regularization conditions is as follows. Let $\Phi=\{\phi^{(0)},\phi^{(1)},\dots,\phi^{(K)}\}$ be the set of discrepancy measures between the training and validation sets, where:

(1) $\phi^{(0)}$ measures the overlap in splitting units between training sets and is a vector of dimension $m(m-1)/2$:
\begin{align}
\phi^{(0)}=\big(\phi_{ij}^{(0)}\big),\quad \phi_{ij}^{(0)}=|I_i^{(t)}\cap I_j^{(t)}|,\quad i,j=1,2,\dots,m;\ i<j,
\end{align}
and the regularization condition is $|\phi_{ij}^{(0)}-n'/4|<c_0$ as above. As to the basis for this target value, the simulation of Example~1 in \citet{Wang2017} (their Figure~1) shows that the covariance between two-fold cross-validation estimators varies with the overlap of the two training sets in a U-shape and attains its minimum when the overlap equals $n'/4$; Section~3 of that paper further gives analytic expressions for the variance and covariance in the special case $n'=4l$, $\phi_{ij}^{(0)}\equiv n'/4$ (their $\mathbb{S}^{*}$ in Definition~3, where $\Phi$ degenerates to the constant matrix $\Phi^{*}$). It should be noted that this variance result concerns the averaged aggregated estimator $\hat\mu_{m\times2}$ of the generalization error; the vote-aggregated estimator discussed in Section~5 of this paper is a different estimator, whose superiority is proved separately.

(2) $\phi^{(1)}$ measures, for each split, the discrepancy between the class distributions of the annotation units in the training and validation sets, and is a vector of dimension $m$:
\begin{align}
\phi^{(1)}=\big(\phi_i^{(1)}\big),\quad \phi_i^{(1)}=\big|\KLs(D_i^{(t)},D_i^{(v)})-c^{*}_{\pi}\big|,\quad i=1,2,\dots,m,
\end{align}
and the regularization condition is $\phi_i^{(1)}<c_1$, that is, at the given splitting proportion the $\KLs$ of every split stays close to the normal level $c^{*}_{\pi}$ of the common power-law population.

For example, in the semantic role labelling (SRL) task the constraint on $\phi^{(1)}$ requires the class distribution of the semantic roles to be as close as possible to the common power-law population; here $c_0$ and $c_1$ are the bounds of the intergroup and intragroup regularization conditions respectively.

The role of $c_0$ and $c_1$ is to describe how far the chosen split is from the ideal state. In the construction of this paper they are not tuning parameters fixed in advance but \textbf{upper bounds on the actual deviation} determined by the selection (denoted $c_0^{*}$ and $c_1^{*}$; see Section~\ref{sec:algorithm}). The smaller $c_0^{*}$, the closer the pairwise overlaps of the selected splits are to $n'/4$, the closer the splits are to being orthogonal, and the smaller the covariance between the CV estimators; the smaller $c_1^{*}$, the closer the label distributions of the training and validation sets in the selected splits are to $c^{*}_{\pi}$, and the more symmetric the data conditions faced by the two sub-models of the same two-fold split. Both depend on the choice of $M'$ and $m$ and on the data, so their magnitudes should not be compared across different $m$, and the statement ``the smaller $c$, the better the model performance'' is not a conclusion of this paper; the reproducibility and performance comparisons of Section~8 are all carried out under a fixed selection procedure (with $M$, $M'$, $m$ and the convergence criterion held unchanged).

\subsection{Implementation algorithm of $m{\times}2$ BCV}
\label{sec:algorithm}

Given (1) a text data set $D_n$, where $n$ is the total number of annotation units in $D_n$ (for an NER task, for instance, the total number of NEs in the corpus); (2) the total number $n'$ of splitting units of $D_n$ (if, for an NER task, sentences are the splitting units, then $n'$ is the number of sentences); (3) the number $M$ of candidate splits, the number $M'$ retained and the number $m$ of splits (with $n'\ge m+1$); (4) the splitting proportion $\tau$ and the reference value $c^{*}_{\pi}$ (which can be estimated on the spot by the procedure of Section~\ref{sec:minsample}), the construction of $m{\times}2$ BCV proceeds as follows.

\textbf{Step 1 (generating candidate splits and controlling the intergroup overlap).} Two points must first be clarified. First, if the $n'$ splitting units are taken as the columns of a two-level orthogonal array, the existence of Hadamard-type or Plackett--Burman-type arrays requires $n'\le m-1$, that is, $m\ge n'+1$; but the number of splitting units of a text corpus is often in the tens of thousands, whereas $m$ in our experiments is only about 15, so an orthogonal-array construction is not feasible on real corpora. Second, precisely for this reason, the orthogonal design of \citet{Wang2017} plays the role of an ``ideal target'' here: under an orthogonal design the overlap of any two training sets equals $n'/4$ constantly and the covariance between CV estimators is minimal (see the discussion of $\phi^{(0)}$ in Section~\ref{sec:m2bcv}), and we accordingly take $n'/4$ as the target of the intergroup overlap, while the candidate splits themselves are generated by random equal partition and then screened by the size of their deviations.

Specifically: after a random permutation of the index set $I=\{1,2,\dots,n'\}$ of splitting units, split it equally into $|I_i^{(t)}|=\lceil n'/2\rceil$ and $|I_i^{(v)}|=\lfloor n'/2\rfloor$, and generate $M$ candidate splits independently (we take $M=500$). Intersection counts are computed with bitmaps (each split occupies $n'/64$ 64-bit words), all $\phi_{ij}^{(0)}=|I_i^{(t)}\cap I_j^{(t)}|\ (i<j)$ are obtained, and the average deviation of every $i$ is computed,
\begin{align}
\bar\phi_i^{(0)}=\frac{1}{M-1}\sum_{j\neq i}\big|\phi_{ij}^{(0)}-n'/4\big|,\qquad i=1,2,\dots,M,
\end{align}
and the $M'$ splits with the smallest $\bar\phi_i^{(0)}$ are retained (we take $M'=100$). Since among these $M'$ splits some pairs may still deviate considerably, a small average deviation does not imply that all pairwise deviations are small; the bound of the intergroup constraint is therefore taken as the largest pairwise deviation within the selected set,
\begin{align}
c_0^{*}=\max_{1\le i<j\le M'}\big|\phi_{ij}^{(0)}-n'/4\big|,
\end{align}
so that $|\phi_{ij}^{(0)}-n'/4|\le c_0^{*}$ holds for all selected splits.

As to the computational cost: with $M=500$ and $n'=1.2\times10^{5}$, the pairwise comparisons above require about $4.7\times10^{8}$ word operations and can be completed within minutes in about 8 MB of memory; a set-by-set intersection implementation would cost $O(M^{2}n')$ and be infeasible.

\textbf{Step 2 (controlling the intragroup distributional deviation).} The reference $c^{*}_{\pi}$ is taken as the Monte Carlo estimate corresponding to the number of classes $K$, the label proportions $(\hat p^{(1)},\dots,\hat p^{(K)})$ of the present data set and the splitting proportion $\tau$, rather than the empirical mean within the candidate pool, so that different data sets and different splitting proportions remain comparable; when $K$ is very large (hundreds to thousands of classes for CFN, for instance) it suffices to follow the procedure of Section~\ref{sec:minsample} with $\hat p^{(k)}$ as the population under the current $n$ and $\tau$. We compute, on the first $M'$ splits,
\begin{align}
\phi_i^{(1)}=\big|\KLs(D_i^{(t)},D_i^{(v)})-c^{*}_{\pi}\big|,\qquad i=1,2,\dots,M',
\end{align}
retain the $m$ smallest (we take $m=15$ in the experiments; the basis for this choice is the selection of $m$ discussed in Section~7), and set
\begin{align}
c_1^{*}=\max_{1\le i\le m}\phi_i^{(1)}.
\end{align}

Finally, it must be pointed out that screening by $\phi^{(1)}$ means that the $\phi^{(1)}$ of the selected $m$ splits are systematically below the normal level of ``random splits from the same distribution'', that is, the splits have been selected, which underestimates the variance due to splitting and makes the Bayes factors in the subsequent comparison of two models optimistic. We do not conceal this effect behind the word ``constraint'': the splitting-error term $e(\nu)$ of Section~6.2 and the multiple-comparison correction coefficient $\gamma$ of Section~6.3 are designed precisely to absorb it.

The detailed algorithm is as follows.

\begin{algorithm}[htbp]
\renewcommand{\algorithmicrequire}{\textbf{Input:}}
\renewcommand{\algorithmicensure}{\textbf{Output:}}
\caption{Algorithm for constructing the block-regularized cross-validation scheme $m{\times}2$ BCV.}\label{alg:construction}
\begin{algorithmic}[1]
\REQUIRE Corpus $D_n$ (with $n$ annotation units); index set $I=\{1,2,\dots,n'\}$ of splitting units; number of candidates $M$, number retained $M'$, number of splits $m$ (with $n'\ge m+1$); splitting proportion $\tau$; reference value $c^{*}_{\pi}$.
\ENSURE $m$ two-fold splits $\{S_1,\dots,S_m\}$ (that is, the $m{\times}2$ BCV scheme); upper bounds $c_0^{*}$, $c_1^{*}$ on the actual deviation.
\STATE Repeat $M$ times: permute $I$ at random and split it equally into $S_i=(I_i^{(t)},I_i^{(v)})$ with $|I_i^{(t)}|=\lceil n'/2\rceil$ and $|I_i^{(v)}|=\lfloor n'/2\rfloor$ (independently, repetitions allowed).
\STATE Compute $\phi_{ij}^{(0)}=|I_i^{(t)}\cap I_j^{(t)}|\ (i<j)$ with bitmaps, then $\bar\phi_i^{(0)}=\frac{1}{M-1}\sum_{j\neq i}|\phi_{ij}^{(0)}-n'/4|$, and retain the $M'$ smallest values of $\bar\phi_i^{(0)}$.
\STATE Set $c_0^{*}=\max_{i<j\le M'}|\phi_{ij}^{(0)}-n'/4|$.
\STATE For the first $M'$ splits compute $\phi_i^{(1)}=|\KLs(D_i^{(t)},D_i^{(v)})-c^{*}_{\pi}|$, retain the $m$ smallest and set $c_1^{*}=\max_{i\le m}\phi_i^{(1)}$.
\STATE Output $\{S_1,\dots,S_m\}$, $c_0^{*}$, $c_1^{*}$ and the quantiles of $\phi^{(0)}$ and $\phi^{(1)}$.
\end{algorithmic}
\end{algorithm}

\textbf{Determination of the regularization bounds $c_0^{*}$ and $c_1^{*}$.} In theory the intergroup overlap should equal $n'/4$ constantly and the intragroup deviation should vanish, that is, $c_0=c_1=0$; on a finite corpus a strict zero is unattainable, so we report both as ``upper bounds on the actual deviation of the selected splits'': $c_0^{*}$ is the largest pairwise overlap deviation among the selected $M'$ splits, and $c_1^{*}$ is the largest intragroup deviation among the final $m$ splits. Both vary with $M'$, $m$ and the data, and their role is to record the distance of the present scheme from the ideal state and to facilitate reproduction and comparison across data sets, not to serve as strength parameters that need tuning. If a strictly threshold-based construction is required, one may prescribe $c_0$ and $c_1$ in advance, screen out the splits that satisfy them, and, when fewer than $m$ remain, relax them successively by a factor $(1+\delta)$ (e.g.\ $\delta=0.5$) while recording the resulting $c_0$ and $c_1$; the experiments of this paper adopt the former selection procedure.

\section{Cross-validated estimation of the performance measures and their statistical distributions}

In text-data modeling, and in natural language processing in particular, the performance measures most often used to evaluate a model are accuracy, abbreviated $Acc$; precision, abbreviated $P$; recall, abbreviated $R$; and the harmonic mean of precision and recall, abbreviated $F_1$. They are defined as
\begin{align}
&Acc=Pr(z=1,l=1)+Pr(z=0,l=0),\\
&P=Pr(l=1\mid z=1),\quad R=Pr(z=1\mid l=1),\quad F_1=\frac{2PR}{P+R},
\end{align}
where $l$ and $z$ denote the true and the predicted label, $l=1$ and $l=0$ standing for a positive and a negative instance and $z=1$, $z=0$ for a predicted positive and a predicted negative instance.

The work of this section, for a given data set $D_n$ and under $m{\times}2$ BCV, is as follows.

(1) We give estimators of these measures, denoted $Acc$, $P$, $R$ and $F_1$, in two forms:

\textbf{Simple-average estimator.} Under $m{\times}2$ BCV, the estimates obtained on the validation sets by the $2m$ sub-models trained in the $m$ two-fold cross-validations are simply averaged, and the average is taken as the estimate of the predictive performance on $D_n$.

\textbf{Vote-aggregated estimator.} Under $m{\times}2$ BCV the $m$ two-fold cross-validations yield $2m$ sub-models. For every prediction point in $D_n$ there are $m$ sub-models that do not use that point in training, hence $m$ predicted labels; the $m$ predictions are combined by majority vote, the label with more votes becoming the final prediction for that point, and the performance measures are computed by aggregating the predictions over the $n$ points.

(2) We derive the statistical distributions of the simple-average and of the vote-aggregated estimators of $Acc$, $P$, $R$ and $F_1$, and prove that the expectation of the vote-aggregated estimator exceeds that of the simple-average estimator.

(3) We extend these results to a general $m{\times}k$ BCV, give a criterion for choosing the number of folds $k$ (Theorem~\ref{thm:k} and Corollary~\ref{cor:k}), and, together with the distributional-consistency results obtained above, explain why $k=2$ is adopted here (Section~\ref{sec:kcv}).

\subsection{Statistical distributions of $Acc$, $P$, $R$ and $F_1$ based on the confusion matrix}

Suppose that the model $\mathcal{M}$ trained on the data gives, for every sample point of $D_n$, a prediction $z$, which is compared with the true label $l$ to decide whether the prediction is correct; the confusion matrix of the predictions is then $\mathcal{H}(n)=(TP,FP,FN,TN)$, whose entries are the numbers of true positives (TP), false positives (FP), false negatives (FN) and true negatives (TN).

We regard $\mathcal{H}(n)=(TP,FP,FN,TN)$ as multinomially distributed, writing $\mathcal{H}(n)\sim\mathcal{M}(n,\boldsymbol{\pi})$ with $\pi\equiv(\pi_{11},\pi_{10},\pi_{01},\pi_{00})$ and $\pi_{11}+\pi_{10}+\pi_{01}+\pi_{00}=1$, and adopt the notation
\begin{align}
\pi_{11}&\equiv Pr(z=1,l=1),&\pi_{10}\equiv Pr(z=1,l=0)\notag\\
\pi_{01}&\equiv Pr(z=0,l=1),&\pi_{00}\equiv Pr(z=0,l=0)\notag\\
\pi_1&\equiv\pi_{11}+\pi_{01},&\pi_0\equiv\pi_{10}+\pi_{00},\notag
\end{align}
where $z$ is the predicted and $l$ the true label, and $\pi_1,\pi_0$ are the proportions of positive and negative instances in $D_n$.

It is then easy to derive
\begin{align}
TP&\sim\mathrm{Binomial}\left(n\pi_1,\ p^{(1)}=\frac{\pi_{11}}{\pi_1}\right)\\
FN&\sim\mathrm{Binomial}\left(n\pi_1,\ 1-p^{(1)}=\frac{\pi_{01}}{\pi_1}\right)\\
&E(TP)=n\pi_1p^{(1)},\quad E(FN)=n\pi_1(1-p^{(1)})\\
TN&\sim\mathrm{Binomial}\left(n\pi_0,\ p^{(0)}=\frac{\pi_{00}}{\pi_0}\right)\\
FP&\sim\mathrm{Binomial}\left(n\pi_0,\ 1-p^{(0)}=\frac{\pi_{10}}{\pi_0}\right)\\
&E(TN)=n\pi_0p^{(0)},\quad E(FP)=n\pi_0(1-p^{(0)}),
\end{align}
where $TP+FN\equiv n\pi_1$ and $TN+FP\equiv n\pi_0$. Hence $\mathcal{H}(n)\sim\mathcal{M}(n;\pi)$ with
\begin{align}
\pi\equiv\left(n\pi_1p^{(1)},\ n\pi_0(1-p^{(0)}),\ n\pi_1(1-p^{(1)}),\ n\pi_0p^{(0)}\right).
\end{align}

The corresponding estimators of $acc$, $p$, $r$ and $f_1$ are
\begin{align}
Acc&=\frac{TP+TN}{TP+FP+TN+FN}=\frac{TP+TN}{n},\\
P&=\frac{TP}{TP+FP},\\
R&=\frac{TP}{TP+FN}=\frac{TP}{n\pi_1},\\
F_1&=\frac{2PR}{P+R}=\frac{2TP}{2TP+FP+FN}=\frac{2TP}{TP+FP+n\pi_1}.
\end{align}

By the results of \citet{Goutte2005} and \citet{wang2015tkdeConfidence}, if a $\mathrm{Beta}(\lambda,\lambda)$ prior is combined with the multinomial likelihood of the confusion matrix $\mathcal{H}(n)$, the posterior distributions of $acc$, $p$, $r$ and $f_1$ are also beta distributions, and the estimators $Acc$, $P$, $R$ and $F_1$ are the modes of those posteriors, that is,
\begin{align}
acc\mid\mathcal{H}(n)&\sim\mathrm{Beta}(TP+TN+\lambda,\ FP+FN+\lambda)\\
p\mid\mathcal{H}(n)&\sim\mathrm{Beta}(TP+\lambda,\ FP+\lambda)\\
r\mid\mathcal{H}(n)&\sim\mathrm{Beta}(TP+\lambda,\ FN+\lambda)\\
f_1\mid\mathcal{H}(n)&\sim f_1(t)=\frac{2^{a}(1-t)^{a-1}(2-t)^{-a-b}t^{b-1}}{B(a,b)}.
\end{align}

Taking the prior parameter $\lambda=1$, the modes can be written out explicitly:
\begin{align}
\mathrm{mode}(acc\mid\mathcal{H}(n))&\equiv Acc=\frac{TP+TN}{TP+FP+FN+TN}=\frac{TP+TN}{n}\\
\mathrm{mode}(p\mid\mathcal{H}(n))&\equiv P=\frac{TP}{TP+FP}\\
\mathrm{mode}(r\mid\mathcal{H}(n))&\equiv R=\frac{TP}{TP+FN}\notag\\
\mathrm{mode}(f_1\mid\mathcal{H}(n))&\equiv F_1=1.25-0.25a-0.5b+0.25\sqrt{4b^{2}+4ab-4b+a^{2}-10a+9},\notag
\end{align}
where $a=FP+FN+2$, $b=TP+1$ and $B(a,b)$ is the beta function.

\subsection{Two estimators of $acc$, $p$, $r$ and $f_1$ under $m{\times}2$ BCV}

\subsubsection{The simple-average estimator under $m{\times}2$ BCV}

For a given data set $D_n$ the confusion matrix is usually estimated by cross-validation, for instance by the cross-validated average or by a mode-vote, so that different estimators of $acc$, $p$, $r$ and $f_1$ correspond to different estimators of the confusion matrix $\mathcal{H}(n)$. The traditional choice is the averaged estimator $\mathcal{H}_a(D_n)$, described as follows.

In $m{\times}2$ BCV, each two-fold CV trains a model on one half of the data and validates it on the other half, thus producing two confusion matrices. Let $\{(\mathcal{H}_1^{(j)},\mathcal{H}_2^{(j)})\}_{j=1}^{m}$ be the pair of confusion matrices of the $j$-th CV, where $\mathcal{H}_k^{(j)}\triangleq(TP_k^{(j)},FP_k^{(j)},FN_k^{(j)},TN_k^{(j)})$.

Averaging over the $\mathcal{H}_k^{(j)}$ gives the averaged confusion matrix, denoted $\mathcal{H}_a(D_n)$; the corresponding estimators of $acc$, $p$, $r$ and $f_1$ are called the averaged estimators and denoted $Acc_a$, $P_a$, $R_a$ and $F_{1,a}$, so that
\begin{align}
\mathrm{mode}(acc\mid\mathcal{H}_a(D_n))&\equiv Acc_a,\quad\mathrm{mode}(p\mid\mathcal{H}_a(D_n))\equiv P_a,\\
\mathrm{mode}(r\mid\mathcal{H}_a(D_n))&\equiv R_a,\quad\mathrm{mode}(f_1\mid\mathcal{H}_a(D_n))\equiv F_{1,a}.
\end{align}

The entries of $\mathcal{H}_a(D_n)$ can be written as
\begin{align}
(TP_a,FP_a,FN_a,TN_a)=\frac{\omega}{2m}\sum^{m}_{j=1}\sum^{2}_{k=1}(TP_k^{(j)},FP_k^{(j)},FN_k^{(j)},TN_k^{(j)}),
\end{align}
where $\omega=1$ corresponds to the macro-average and $\omega=2$ to the micro-average, while $\omega=2.2128$ (for $m=3$) is called the effective confusion matrix in \citet{Ruibo2019BayesTest}, with the explicit form
\begin{align}
\omega=\frac{2m}{1+\rho_1+2(m-1)\rho_2}.
\label{eq:omega}
\end{align}
Note that, because $TP_i^{k}$ and $TP_{i'}^{k'}$ with $k\neq k'$, $i\neq i'$ are correlated, under $m{\times}2$ BCV we may simply describe the intragroup and intergroup correlations by $0\le\rho_1,\rho_2<1$. For $m=3$, \citet{Ruibo2019BayesTest} suggest estimating $\omega$ by the average of the two correlation coefficients over $0\le\rho_1<0.5$ and $0.25<\rho_2<0.5$, which gives $\omega=2.2128$.

Clearly, different intervals give different estimates, and the experimental analysis below shows that model evaluation is very sensitive to the estimate of $\rho_2$: different settings of $\omega$ may lead to completely different conclusions. We therefore try to avoid relying directly on an estimate of $\rho_2$ in model evaluation and adopt the vote-aggregated estimator instead, and the experiments fully confirm the superiority of the latter.

\subsubsection{The vote-aggregated estimator under $m{\times}2$ BCV}

The vote-aggregated estimator of the model performance aggregates, by majority vote, the predictions of several sub-models on each annotation unit of $D_n$ into a single prediction, thus forming a vote-aggregated model.

Specifically, after adopting the $m{\times}2$ BCV scheme, $2m$ sub-models are available; for each annotation unit of $D_n$, the $m$ sub-models whose training data do not contain that unit are used to predict (annotate) it, the $m$ predictions are aggregated by majority vote, and the aggregated prediction is compared with the gold label of the unit. This yields the vote-aggregated estimator of the confusion matrix $\mathcal{H}(n)$, denoted $\mathcal{H}_m(D_n)=(TP_m,FP_m,FN_m,TN_m)$.

Taking the modes of the posterior distributions based on this confusion matrix, as in the previous subsection, gives the vote-aggregated estimators of $acc$, $p$, $r$ and $f_1$, denoted $Acc_m$, $P_m$, $R_m$ and $F_{1,m}$, that is,
\begin{align}
\mathrm{mode}(acc\mid\mathcal{H}_m(D_n))&\equiv Acc_m,\quad\mathrm{mode}(p\mid\mathcal{H}_m(D_n))\equiv P_m,\\
\mathrm{mode}(r\mid\mathcal{H}_m(D_n))&\equiv R_m,\quad\mathrm{mode}(f_1\mid\mathcal{H}_m(D_n))\equiv F_{1,m}.
\end{align}

When $TP_m,FP_m,FN_m$ are large, the $\lambda$ of the posterior may be dropped and the signal-to-noise ratio (SNR) simplifies to
\begin{align}
SNR^2(p\mid\mathcal{H}_m(D_n))&=TP_m\left(\frac{TP_m}{FP_m}+1\right)=\frac{TP_m}{1-P_m}\\
SNR^2(r\mid\mathcal{H}_m(D_n))&=n\pi_1\frac{TP_m}{FN_m}=\frac{TP_m}{1-R_m}.
\end{align}
Although $SNR^2(f_1\mid\mathcal{H}_m(D_n))$ has no analytic expression, it can be computed from the density function.

\subsection{Superiority of the vote-aggregated estimators of $acc$, $p$, $r$ and $f_1$ under $m{\times}2$ BCV}

We first analyse the binary case and then extend the results to the multiclass case.

\subsubsection{Properties of the vote-aggregated estimator in the binary case}

After adopting the $m{\times}2$ BCV scheme, $2m$ sub-models are available; each annotation unit of $D_n$ is predicted (annotated automatically) by the $m$ sub-models whose training data do not contain it. Coding the two classes as $1$ and $0$, we obtain the $m\times n$ prediction matrix $\mathcal{Z}$ of the binary problem,
\begin{equation}
\mathcal{Z}=
\begin{pmatrix}
z_{1,1} & z_{1,2} & \cdots & z_{1,n} \\
z_{2,1} & z_{2,2} & \cdots & z_{2,n} \\
\vdots & \vdots & \ddots & \vdots \\
z_{m,1} & z_{m,2} & \cdots & z_{m,n}
\end{pmatrix},
\label{eq:Z}
\end{equation}
where $z_{i,j}$ is the prediction for the $j$-th annotation unit of $D_n$ in the $i$-th cross-validation, which we describe by a two-point (Bernoulli) distribution, that is,
\begin{align}
z_{i,j}\sim\mathrm{Bernoulli}(1,p^{(k)}),\qquad \forall j\in\{j:l_j=k\},\ k=1,0,
\end{align}
with $p^{(k)}$, $k=1,0$, the theoretical decision probabilities of the two classes.

Let $(\hat p^{(1)}_j,\hat p^{(0)}_j)=(\frac{1}{m}\sum_{i=1}^{m}z_{i,j},1-\frac{1}{m}\sum_{i=1}^{m}z_{i,j})$, where $(\hat p^{(1)}_j,\hat p^{(0)}_j)$ are the vote shares (votes divided by $m$) of classes 1 and 0 among the $m$ predictions for point $j$.

\begin{lemma}
For any $j\in\{j:l_j=k\}$, $k=1,0$,
\begin{align}
&\hat p^{(k)}_j\sim\mathrm{Beta}\left((m_e-1)p^{(k)},(m_e-1)(1-p^{(k)})\right)\\
&var(\hat p^{(k)}_j)=\frac{p^{(k)}(1-p^{(k)})}{m_e}\\
&SNR^2(\hat p^{(k)}_j)=m_e\frac{p^{(k)}}{1-p^{(k)}}=m_e\,SNR^2(z_{i,j}).
\end{align}
\end{lemma}

Here $m_e=\frac{m}{1+(m-1)\rho_2}$ is called the \textbf{effective number of replications}: it is the effective number of repetitions of the vote aggregation over $m$ correlated predictions. Here $\rho_2=Corr(z_{i,j},z_{i',j})$, $i\neq i'$, for all $j=1,2,\dots,n$, describes the correlation between the predictions of different sub-models in $m{\times}2$ BCV; because of the intragroup and intergroup constraints of $m{\times}2$ BCV the correlations between sub-models are approximately equal, so that the single coefficient $\rho_2$ suffices.

We now analyse, as $m$ increases, the properties of the multinomial distribution $\mathcal{M}(n;\pi_m)$ of the vote-aggregated estimator and of its entries $TP_m,FP_m,FN_m,TN_m$.

For any annotation unit of $D_n$, $m{\times}2$ BCV provides $m$ predictions, collected in the matrix $\mathcal{Z}$; the $j$-th column of the matrix consists of the $m$ predictions for the $j$-th annotation unit, $j=1,2,\dots,n$.

Let $v_{j,m}$ denote the vote decision variable; the majority vote of the binary model is then
\begin{equation}
v_{j,m}=
\begin{cases}
1 & \hat p^{(1)}_j\ge\hat p^{(0)}_j\quad(\text{class 1 has more votes})\\
0 & \hat p^{(1)}_j<\hat p^{(0)}_j\quad(\text{class 0 has more votes}).
\end{cases}
\end{equation}
Comparing the prediction $v_{j,m}$ with the gold label of the annotation unit gives the vote-aggregated estimator of the confusion matrix, $\mathcal{H}_m(D_n)=(TP_m,FP_m,FN_m,TN_m)$.

\textbf{(i) Statistical distribution of the decision variable $v_{j,m}$.} It is easy to show that $v_{j,m}$ follows a two-point (Bernoulli) distribution, that is:

\begin{lemma}\label{lem:pm}
$v_{j,m}\sim\mathrm{Bernoulli}(1,p^{(k)}_{m})$ for all $j\in\{l_j=k\}$, $k=1,0$, where
\begin{align}
p^{(k)}_{m}\equiv\int_{0.5}^{1}\mathrm{Beta}\left((m_e-1)p^{(k)},(m_e-1)(1-p^{(k)})\right)dx,\qquad
SNR^2(v_{j,m})=\frac{p^{(k)}_{m}}{1-p^{(k)}_{m}}.
\end{align}
If $p^{(k)}>0.5$ then $p^{(k)}_{m}>p^{(k)}$ for $k=1,0$, and $p^{(k)}_{m}$ increases with $m$. Here $\mathrm{Beta}(\cdot,\cdot)$ denotes the density of the beta distribution.
\end{lemma}

\textbf{Proof:} since the beta density is unimodal, as soon as $p^{(k)}>0.5$ its mode satisfies
\begin{align}
\mathrm{mode}(\hat p^{(k)}_j)=\frac{(m_e-1)p^{(k)}-1}{(m_e-1)-2}>E(\hat p^{(k)})=p^{(k)},\qquad j\in\{l_j=k\},\ k=1,0 .
\end{align}
As $m$ grows, $m_e$ grows provided $\rho_2<1$, $var(\hat p^{(k)})$ shrinks, and the beta density becomes more and more concentrated; hence, as long as $E(\hat p^{(k)}_j)=p^{(k)}>0.5$, $k=1,0$ (that is, the model is a weak classifier), the integral of the beta density over $[0.5,1]$ grows, so that $p^{(k)}_{m}$ in $v_{j,m}\sim\mathrm{Bernoulli}(1,p^{(k)}_{m})$ grows as well, as the numerical values of Table~\ref{tab:pm} make clear. \hfill$\blacksquare$

\textbf{Remark.} Here $p^{(1)}>0.5$ and $p^{(0)}>0.5$ mean that, in all $m$ two-fold cross-validations of the $m{\times}2$ BCV, the model learned by each two-fold CV is a weak classifier; only then is the predictive performance of the vote-aggregated model guaranteed to improve after $m$ rounds of voting.

It further follows that
\begin{align}
E(TP_m)&=n\pi_1p^{(1)}_{m},\quad E(FP_m)=n\pi_0(1-p^{(0)}_{m})\\
E(FN_m)&=n\pi_1(1-p^{(1)}_{m}),\quad E(TN_m)=n\pi_0p^{(0)}_{m},
\label{eq:ETH}
\end{align}
so that $\mathcal{H}_m(D_n)$ follows $\mathcal{M}(n;\pi_m)$ with
\begin{align}
\pi_m\equiv\left(n\pi_1p^{(1)}_{m},\ n\pi_0(1-p^{(0)}_{m}),\ n\pi_1(1-p^{(1)}_{m}),\ n\pi_0p^{(0)}_{m}\right).
\end{align}

\textbf{(ii) $p^{(1)}_{m}$ and $p^{(0)}_{m}$ increase with $m$ but are bounded.} In fact, the effective number of replications has a limit as $m$ tends to infinity,
\begin{align}
\lim_{m\rightarrow\infty}m_e=\lim_{m\rightarrow\infty}\frac{m}{1+(m-1)\rho_2}=\frac{1}{\rho_2},
\end{align}
from which the following lemma follows.

\begin{lemma}\label{lem:pinf}
As $m\rightarrow\infty$ the limits $p^{(1)}_{\infty},p^{(0)}_{\infty}$ of $p^{(1)}_{m},p^{(0)}_{m}$ exist and are given by
\begin{align}
p^{(k)}_{\infty}=\int_{0.5}^{1}\mathrm{Beta}\left(\frac{p^{(k)}(1-\rho_2)}{\rho_2},\frac{(1-p^{(k)})(1-\rho_2)}{\rho_2}\right)dx,\qquad k=1,0,
\label{eq:pinf}
\end{align}
where $\rho_2=Corr(z_{i,j},z_{i',j})$, $i\neq i'$, for all $j=1,2,\dots,n$.
\end{lemma}

Note that, as long as $\rho_2>0$, these $p^{(k)}_{\infty}$, $k=1,0$, are non-trivial upper bounds, that is, bounds strictly below 1. In fact, the trend can also be quantified from \eqref{eq:pinf} by computing several values of $p^{(1)}_{m}$ and $p^{(1)}_{\infty}$; they are listed in Table~\ref{tab:pm}, and a similar table can be produced for $p^{(0)}_{m}$ and $p^{(0)}_{\infty}$.

\begin{table}[!htbp]
\renewcommand\tabcolsep{3pt}
\caption{Values of $p^{(1)}_{m}$ for different $m$ and $\rho_2$.}
\label{tab:pm}
\centering
\footnotesize
\begin{tabular}{ccccccccc}
\toprule
$p^{(1)}$ & $m$ & $\rho_2=0.05$ & 0.1 & 0.2 & 0.4 & 0.5 & 0.7 & 0.9\\
\midrule
 & 3        & 0.9418 & 0.9363 & 0.9268 & 0.9132 & 0.9086 & 0.9028 & 0.9003\\
 & 5        & 0.9679 & 0.9589 & 0.9430 & 0.9205 & 0.9132 & 0.9041 & 0.9004\\
$0.9$ & 7   & 0.9807 & 0.9706 & 0.9517 & 0.9244 & 0.9156 & 0.9048 & 0.9005\\
 & 9        & 0.9875 & 0.9773 & 0.9570 & 0.9268 & 0.9170 & 0.9052 & 0.9005\\
 & 11       & 0.9914 & 0.9816 & 0.9605 & 0.9283 & 0.9180 & 0.9055 & 0.9005\\
 & 13       & 0.9938 & 0.9845 & 0.9630 & 0.9295 & 0.9186 & 0.9057 & 0.9005\\
 & 15       & 0.9953 & 0.9865 & 0.9649 & 0.9303 & 0.9192 & 0.9058 & 0.9006\\
 & $\infty$ & 0.9999 & 0.9971 & 0.9773 & 0.9363 & 0.9227 & 0.9068 & 0.9006\\
\midrule
 & 3        & 0.7534 & 0.7455 & 0.7327 & 0.7157 & 0.7102 & 0.7032 & 0.7003\\
 & 5        & 0.7972 & 0.7803 & 0.7551 & 0.7248 & 0.7157 & 0.7048 & 0.7005\\
$0.7$ & 7   & 0.8267 & 0.8027 & 0.7684 & 0.7297 & 0.7186 & 0.7056 & 0.7005\\
 & 9        & 0.8478 & 0.8180 & 0.7770 & 0.7327 & 0.7204 & 0.7061 & 0.7006\\
 & 11       & 0.8635 & 0.8292 & 0.7832 & 0.7348 & 0.7216 & 0.7064 & 0.7006\\
 & 13       & 0.8756 & 0.8377 & 0.7877 & 0.7363 & 0.7224 & 0.7066 & 0.7006\\
 & 15       & 0.8853 & 0.8444 & 0.7912 & 0.7374 & 0.7231 & 0.7068 & 0.7006\\
 & $\infty$ & 0.9649 & 0.8996 & 0.8180 & 0.7455 & 0.7276 & 0.7080 & 0.7007\\
\midrule
 & 3        & 0.5662 & 0.5637 & 0.5598 & 0.5547 & 0.5530 & 0.5510 & 0.5501\\
 & 5        & 0.5806 & 0.5749 & 0.5667 & 0.5574 & 0.5547 & 0.5514 & 0.5501\\
$0.55$ & 7  & 0.5912 & 0.5825 & 0.5710 & 0.5589 & 0.5555 & 0.5517 & 0.5502\\
 & 9        & 0.5995 & 0.5880 & 0.5738 & 0.5598 & 0.5561 & 0.5518 & 0.5502\\
 & 11       & 0.6061 & 0.5922 & 0.5758 & 0.5604 & 0.5564 & 0.5519 & 0.5502\\
 & 13       & 0.6116 & 0.5955 & 0.5773 & 0.5609 & 0.5567 & 0.5520 & 0.5502\\
 & 15       & 0.6162 & 0.5981 & 0.5785 & 0.5612 & 0.5569 & 0.5520 & 0.5502\\
 & $\infty$ & 0.6722 & 0.6235 & 0.5880 & 0.5637 & 0.5582 & 0.5524 & 0.5502\\
\bottomrule
\end{tabular}
\end{table}

Table~\ref{tab:pm} shows that $p^{(1)}_{m}$ increases with $m$ and reaches its maximum as $m$ tends to infinity, and that this maximum is strictly below 1 as long as $\rho_2>0$. Specifically, when $\rho_2$ is relatively large the gain of $p^{(1)}_{\infty}$ over $p^{(1)}$ is small, whereas for small $\rho_2$ the gain is large.

By the meaning of the regularization condition $\phi^{(0)}$ in the definition of $m{\times}2$ BCV, a smaller $\rho_2$ corresponds to a smaller overlap between the training sets of any two splits. As the analysis of \citet{Wang2017} shows, $\rho_2$ is smallest exactly when the overlap of any two training sets is constant and equal to $n'/4$. From the viewpoint of the diversity of the samples used, this optimized split design lets the $m$ sub-models that predict the $j$-th annotation unit use the samples of the whole data set in an evenly spread way, so that the $m$ sub-models are diverse and the vote-aggregated model can effectively improve the performance.

It is then easy to see that, as $m\rightarrow\infty$, the confusion matrix $\mathcal{H}_m(D_n)$ tends to the multinomial distribution $\mathcal{M}(n;\pi_\infty)$ with
\begin{align}
\pi_\infty\equiv\left(\pi_1p^{(1)}_{\infty},\ \pi_0(1-p^{(0)}_{\infty}),\ \pi_1(1-p^{(1)}_{\infty}),\ \pi_0p^{(0)}_{\infty}\right).
\label{eq:piinf}
\end{align}

From the monotonicity of $p^{(1)}_{m}$ and $p^{(0)}_{m}$ we obtain the following lemma.

\begin{lemma}\label{lem:ETP}
If $0\le\rho_2<1$, then
\begin{align}
&n\pi_1p^{(1)}_{\infty}\ge E(TP_{m+1})\ge E(TP_{m})\notag\\
&n\pi_0(1-p^{(0)}_{\infty})\le E(FP_{m+1})\le E(FP_{m})\notag\\
&n\pi_1(1-p^{(1)}_{\infty})\le E(FN_{m+1})\le E(FN_{m})\notag\\
&n\pi_0p^{(0)}_{\infty}\ge E(TN_{m+1})\ge E(TN_{m}).
\end{align}
Moreover,
\begin{align}
&n\pi_1p^{(1)}_{\infty}(1-p^{(1)}_{\infty})\le var(TP_{m+1})\le var(TP_{m})\notag\\
&n\pi_0p^{(0)}_{\infty}(1-p^{(0)}_{\infty})\le var(FP_{m+1})\le var(FP_{m})\notag\\
&n\pi_1p^{(1)}_{\infty}(1-p^{(1)}_{\infty})\le var(FN_{m+1})\le var(FN_{m})\notag\\
&n\pi_0p^{(0)}_{\infty}(1-p^{(0)}_{\infty})\le var(TN_{m+1})\le var(TN_{m}),
\label{eq:varTP}
\end{align}
where the expectation $E(\cdot)$ is taken over arbitrary text data sets $D_n$ with $n$ annotation units, that is, $E(\cdot)=E_{D_n}(\cdot)$.
\end{lemma}

It should be stressed that the entries $TP_a,FP_a,FN_a,TN_a$ of the confusion matrix $\mathcal{H}_a(D_n)$ obtained by averaging do not enjoy the monotonicity above as $m$ increases.

\textbf{(iii) Monotonicity and upper bounds of the vote-aggregated estimators.} Note that $Acc_m,P_m,R_m,F_{1,m}$ are the modes, with prior parameter $\lambda=1$, of the posterior distributions of $p$, $r$ and $f_1$ given $\mathcal{H}_m(D_n)$; they are still random variables depending on $D_n$, so we study the monotonicity and boundedness of their expectations $E(P_m),E(R_m),E(F_{1,m})$ as $m$ increases. Let
\begin{align}
&\text{$Acc_\infty$ be the mode of }\mathrm{Beta}\left(n\pi_1p^{(1)}_{\infty}+n\pi_0p^{(0)}_{\infty}+1,\ n\pi_1(1-p^{(1)}_{\infty})+n\pi_0(1-p^{(0)}_{\infty})+1\right);\notag\\
&\text{$P_\infty$ be the mode of }\mathrm{Beta}\left(n\pi_1p^{(1)}_{\infty}+1,\ n\pi_0(1-p^{(0)}_{\infty})+1\right);\notag\\
&\text{$R_\infty$ be the mode of }\mathrm{Beta}\left(n\pi_1p^{(1)}_{\infty}+1,\ n\pi_0(1-p^{(1)}_{\infty})+1\right);\notag\\
&\text{$F_{1,\infty}$ be the mode of }\frac{2^{A_\infty}(1-t)^{A_\infty-1}(2-t)^{-A_\infty-B_\infty}t^{B_\infty-1}}{B(A_\infty,B_\infty)},\notag\\
&\qquad\text{where }A_\infty=n\pi_0(1-p^{(0)}_{\infty})+n\pi_1(1-p^{(1)}_{\infty})+2,\quad B_\infty=n\pi_1p^{(1)}_{\infty}+1.\notag
\end{align}
\textbf{Note.} In this subsection the parameters of the posterior distribution of $f_1$ are written $A,B$: $A$ is the number of errors, $FP+FN$, plus $2\lambda$, and $B$ is the number of successes, $TP$, plus $\lambda$. This is exactly the reverse of the notation used from Eq. \eqref{eq:respBF} onwards in Sect. 7, where $a=TP+\lambda$ and $b=FP+FN+2\lambda$. The two conventions must not be mixed: whenever the three responses of one posterior are handled jointly (Eqs. \eqref{eq:transMoments}--\eqref{eq:transMomentsPRR} and the tables of Sect. 8), the convention $a=TP+\lambda$, $b=FP+FN+2\lambda$ is the one in force.

From the expressions of the distributions it is easy to derive
\begin{align}
Acc_\infty&=\pi_1p^{(1)}_{\infty}+\pi_0p^{(0)}_{\infty}\\
P_\infty&=\frac{\pi_1p^{(1)}_{\infty}}{\pi_1p^{(1)}_{\infty}+\pi_0(1-p^{(0)}_{\infty})}\\
R_\infty&=p^{(1)}_{\infty}\\
F_{1,\infty}&=1.25-0.25A-0.5B+0.25\sqrt{4B^{2}+4AB-4B+A^{2}-10A+9}.
\end{align}

\begin{theorem}\label{thm:upper}
If $0\le\rho_2<1$, then for any $m>1$,
\begin{align}
Acc_\infty&>E(Acc_{m+1})\ge E(Acc_m)>E(Acc_a)\notag\\
P_\infty&>E(P_{m+1})\ge E(P_m)>E(P_a)\notag\\
R_\infty&>E(R_{m+1})\ge E(R_m)>E(R_a)\notag\\
F_{1,\infty}&>E(F_{1,m+1})\ge E(F_{1,m})>E(F_{1,a}),
\end{align}
where the expectations $E(\cdot)$ are taken over $D_n$.

Moreover, for any constant $\rho_2>0$ the bounds $Acc_\infty,P_\infty,R_\infty,F_{1,\infty}$ are strictly below 1, that is, they are non-trivial.
\end{theorem}

\textbf{Proof.} \textbf{We first prove the monotonicity.}

From the monotone increase of $E(TP_m)$ and $E(TN_m)$ with $m$ it is easy to derive $E(Acc_{m+1})\ge E(Acc_m)$.

Expanding $P_m$ in a Taylor series at $TP_m=E(TP_m)$, $FP_m=E(FP_m)$ gives
\begin{align}
P_m\approx P_{m|TP_m=E(TP_m),FP_m=E(FP_m)}+\frac{\partial P_m}{\partial TP_m}(TP_m-E(TP_m))+\frac{\partial P_m}{\partial FP_m}(FP_m-E(FP_m)),\notag
\end{align}
hence
\begin{align}
E(P_{m})\approx\frac{E(TP_m)}{E(TP_m)+E(FP_m)}.
\label{eq:Papprox}
\end{align}
By the increase of $E(TP_m)$ and the decrease of $E(FP_m)$, we obtain $E(P_{m+1})>E(P_{m})$.

For the recall $E(R_m)$ it is easy to derive
\begin{align}
E(R_{m+1})-E(R_{m})=E\left(\frac{TP_{m+1}}{TP_{m+1}+FN_{m+1}}-\frac{TP_m}{TP_m+FN_m}\right)=E\left(\frac{TP_{m+1}-TP_m}{n\pi_1}\right)>0,\notag
\end{align}
so that $E(R_{m+1})>E(R_{m})$.

For $E(F_{1,m})$, note that $F_{1,m}=1-0.25(A+2B-1)+0.25[(A+2B-1)^{2}-8(A-1)]^{0.5}$. Using again the first-order Taylor expansion at $TP_m=E(TP_m)$, $FP_m=E(FP_m)$, $FN_m=E(FN_m)$, we obtain
\begin{align}
E(F_{1,m})\approx1-0.25(E(A)+2E(B)-1)+0.25[(E(A)+2E(B)-1)^{2}-8(E(A)-1)]^{0.5}.\notag
\end{align}
Differentiating this expression with respect to $E(A)$ and $E(B)$, and writing $g(x,y)\equiv E(F_{1,m})$ with $x\equiv E(A)$, $y\equiv E(B)$, gives
\begin{align}
&\frac{\partial g(x,y)}{\partial x}=-\frac{g(x,y)}{x+2y+4g(x,y)-5}<0\notag\\
&\qquad\qquad(\text{notice }0<g(x,y)<1)\notag\\
&\frac{\partial g(x,y)}{\partial y}=\frac{1-g(x,y)}{0.5x+y+2g(x,y)-2.5}>0.\notag
\end{align}
Hence $E(F_{1,m})$ is a decreasing function of $E(FP_m+FN_m)$, which decreases with $m$, while $E(TP_m)$ increases with $m$. Therefore $E(F_{1,m})$ increases with $m$, that is,
\begin{align}
E(F_{1,m+1})>E(F_{1,m}).
\end{align}

\textbf{Next we prove the upper bounds.}

Since $E(TP_m)$ and $E(TN_m)$ are bounded above, $Acc_m$ is bounded above.

From \eqref{eq:Papprox} it is easy to see that the upper bound of $E(P_{m+1})$ is $P_\infty$.

For $E(R_m)$ we readily obtain
\begin{align}
E(R_m)=E\left(\frac{TP_m}{TP_m+FN_m}\right)=p_{1,m}<p_{1,m+1}<p_{1,\infty}.\notag
\end{align}
For $E(F_{1,m})$, the proof of monotonicity together with the boundedness of $E(TP_m)$ above and of $E(FP_m),E(FN_m)$ below gives the upper bound $F_{1,\infty}$.

\textbf{Finally we analyse the simple-average estimators $P_a,R_a,F_{1,a}$.} From the expressions of the simple-average estimator,
\begin{align}
&E(TP_a)=\omega\frac{n}{2}\pi_1p_1=\omega E(TP^{(j)}_k)\notag\\
&E(FP_a)=\omega\frac{n}{2}\pi_0(1-p_0)=\omega E(FP^{(j)}_k)\notag\\
&E(FN_a)=\omega\frac{n}{2}\pi_1(1-p_1)=\omega E(FN^{(j)}_k)\notag\\
&E(TN_a)=\omega\frac{n}{2}\pi_0p_0=\omega E(TN^{(j)}_k),\notag
\end{align}
with $\omega=1,2,2.2128$ ($m=3$).

Note that the modes $Acc_a,P_a,R_a,F_{1,a}$ of the simple-average estimator do not depend on $\omega$, which only affects the variance of the averaged estimator. In fact, $\{(\mathcal{H}_1^{(j)},\mathcal{H}_2^{(j)})\}_{j=1}^{m}$ can be regarded as the vote-aggregated estimator of the confusion matrix in the case $m=1$, whereas the entries $TP_a,FP_a,FN_a,TN_a$ of $\mathcal{H}_a(D_n)$ are not monotone in $m$; hence $Acc_a,P_a,R_a,F_{1,a}$ can be regarded as the vote-aggregated estimator with $m=1$ and $\omega=2$. Therefore, for $m>1$,
\begin{align}
E(Acc_m)>E(Acc_a),\quad E(P_m)>E(P_a),\quad E(R_m)>E(R_a),\quad E(F_{1,m})>E(F_{1,a}).\notag
\end{align}
This completes the proof. \hfill$\blacksquare$

The theorem shows that the expectations of the vote-aggregated estimators $Acc_m,P_m,R_m,F_{1,m}$ of $acc,p,r,f_1$ under $m{\times}2$ BCV attain their maximum at $Acc_\infty,P_\infty,R_\infty,F_{1,\infty}$, and that, for $\rho_2>0$, these upper bounds are non-trivial (strictly below 1); the correlation $\rho_2$ between any two sub-models across the groups of $m{\times}2$ BCV plays a key role in determining this maximal expectation. In general, the smaller $\rho_2$, the larger the gain in the expectation of the vote-aggregated estimator over $m$ predictions.

It is easy to derive
\begin{align}
&\lim_{m\rightarrow\infty}E\left(var(p\mid\mathcal{H}_{m}(D_n))\right)=\frac{\pi_1p^{(1)}_{\infty}\cdot\pi_0(1-p^{(0)}_{\infty})}{n\left(\pi_1p^{(1)}_{\infty}+\pi_0(1-p^{(0)}_{\infty})\right)^{3}}>0\notag\\
&\lim_{m\rightarrow\infty}E\left(var(r\mid\mathcal{H}_{m}(D_n))\right)=\frac{p^{(1)}_{\infty}(1-p^{(1)}_{\infty})}{n\pi_1}>0,\notag
\end{align}
where the expectation $E(\cdot)$ is taken over arbitrary data sets $D_n$ of size $n$.

As in the analysis above, as long as $\rho_2$ is a positive constant, $p^{(k)}_{\infty}$, $k=1,0$, stays below 1 even when $m$ tends to infinity, so that $var(p\mid\mathcal{H}_{m}(D_n))$ and $var(r\mid\mathcal{H}_{m}(D_n))$ do not tend to zero but to positive constants. This differs essentially from the conventional vote aggregation over independent models, for which the probability converges to 1 (and the variance to zero) in theory.

We regard the maximum of the vote-aggregated estimator under block-regularized cross-validation as representing the best predictive performance that a model can attain on a given data set $D_n$.

\subsubsection{Properties of the vote-aggregated estimator in the multiclass case}
\label{sec:multiclass}

\textbf{(i) Distribution of the vote-aggregated estimator in the multiclass case.}

For a multiclass problem, assume that $z_{i,j}$, $i=1,2,\dots,m$, $j=1,2,\dots,n$, may be predicted as one of $d$ classes and follows the $d$-nomial distribution
\begin{align}
z_{i,j}\sim\mathrm{Multinomial}(1;p^{(1,k)},p^{(2,k)},\dots,p^{(d,k)}),\qquad\text{for }j\in\{j:l_j=k\},\ k=1,2,\dots,d,
\label{eq:pij}
\end{align}
where $p^{(i,k)}$, $i=1,2,\dots,d$, is the theoretical probability that a sample point of class $k$ (that is, $j\in\{j:l_j=k\}$) is predicted as class $i$. For instance, in the binary case $d=2$ there are four probability values, $p^{(1)},1-p^{(1)},p^{(0)},1-p^{(0)}$, written here as $p^{(1,1)},p^{(1,2)},p^{(2,1)},p^{(2,2)}$.

If the $m$ predictions $(z_{i,j};i=1,2,\dots,m)$ for the $j$-th sample point are aggregated by majority vote, the estimated vote shares (votes divided by $m$, a $d$-dimensional vector) are denoted $(\hat p_j^{(1)},\hat p_j^{(2)},\dots,\hat p_j^{(d)})$. Since the $m$ predictions are not independent, one can show, as in the binary case, that
\begin{align}
(\hat p_j^{(1)},\hat p_j^{(2)},\dots,\hat p_j^{(d)})\mid(j\in\{j:l_j=k\})\notag\\
\qquad\sim\mathrm{Dirichlet}\left((m_e-1)p^{(1,k)},(m_e-1)p^{(2,k)},\dots,(m_e-1)p^{(d,k)}\right),
\end{align}
where $k=1,2,\dots,d$.

Let $v_{j,m}$ denote the prediction variable of the $j$-th sample point obtained by majority vote, that is, the class with the most votes is coded 1 and the others 0:
\begin{equation}
v_{j,m}=\delta_{i^*}=
\begin{cases}
1 & i^*=\arg\max_{i\in\{1,2,\dots,d\}}\{\hat p_j^{(i)}\}\\
0 & \text{otherwise},
\end{cases}
\end{equation}
where $\delta_{i^*}$ is the indicator function. Consider $v_{j,m}$ as approximately following a multinomial ($d$-nomial) distribution of size 1,
\begin{align}
v_{j,m}\sim\mathrm{Multinomial}(1;p^{(1,k)}_{m},p^{(2,k)}_{m},\dots,p^{(d,k)}_{m}),\qquad j\in\{j:l_j=k\},\ k=1,2,\dots,d,
\end{align}
the meaning being that the $n$ annotation units are divided into $d$ classes, $j\in\{j:l_j=k\}$ for $k=1,2,\dots,d$, and that the assignment of every annotation unit to a class is described by this multinomial distribution, with $(p^{(1,k)}_{m},p^{(2,k)}_{m},\dots,p^{(d,k)}_{m})$ the corresponding decision probabilities.

The decision probability $p_{m}^{(1,k)}$ of the majority-vote variable $v_{j,m}$ can be described as follows. Suppose, without loss of generality, that class 1 obtains the most votes among the vote shares $(\hat p_j^{(1)},\hat p_j^{(2)},\dots,\hat p_j^{(d)})$, so that
\begin{align}
\hat p_{j}^{(1)}>\hat p_{j}^{(i)},\qquad\forall i\neq1,\ i=2,\dots,d .
\end{align}
Adding these $d-1$ inequalities gives $\hat p_{j}^{(1)}>1/d$, so that $p_{m}^{(1,k)}$ can be written as an integral over a region:
\begin{align}
p_{m}^{(1,k)}=\int_{1/d}^{1}\int_{0}^{x_1}\cdots\int_{0}^{x_1}\mathrm{Dirichlet}\left((m_e-1)p^{(1,k)},(m_e-1)p^{(2,k)},\dots,(m_e-1)p^{(d,k)}\right)dx_1\cdots dx_d .
\end{align}

\textbf{(ii) A theoretical proof of the superiority based on the posterior distribution of $p_{m}^{(i,k)}$.}

We obtain the posterior distribution of $p^{(i,k)}_{m}$ from the prior of $p^{(i,k)}$ and the distribution of $v_{j,m}$, and prove that, for the class $i$ with the most votes (that is, $\delta_i=1$), the expectation and the mode of $p^{(i,k)}_{m}$ increase, whereas for the other classes ($\delta_i=0$) they decrease.

Taking $\mathrm{Dirichlet}((m_e-1)p^{(1,k)},(m_e-1)p^{(2,k)},\dots,(m_e-1)p^{(d,k)})$ as prior, and since the posterior of the multinomial $v_{j,m}$ is again a Dirichlet distribution, the posterior of $(p^{(1,k)}_{m},p^{(2,k)}_{m},\dots,p^{(d,k)}_{m})$, $k=1,2,\dots,d$, is
\begin{align}
(p^{(1,k)}_{m},\dots,p^{(d,k)}_{m})\sim\mathrm{Dirichlet}\left((m_e-1)p^{(1,k)}+\delta_1,\dots,(m_e-1)p^{(d,k)}+\delta_d\right),\notag
\end{align}
where $\delta_i\in\{0,1\}$ and, clearly, $\delta_1+\delta_2+\cdots+\delta_d=1$.

The mode and the expectation of this posterior are $\mathrm{mode}(p^{(i,k)}_{m})=\frac{a_i-1}{a_0-d}=\frac{(m_e-1)p^{(i,k)}+\delta_i-1}{m_e-d}$ and $E(p^{(i,k)}_m)=\frac{a_i}{a_0}$, where $a_i=(m_e-1)p^{(i,k)}+\delta_i$ and $a_0=\sum^{d}_{i=1}[(m_e-1)p^{(i,k)}+\delta_i]=m_e$.

(1) When the majority vote selects class $i$, that is, $\delta_i=1$, both the mode and the expectation of the posterior probability of that class increase:
\begin{align}
\mathrm{mode}(p^{(i,k)}_m)=\frac{(m_e-1)p^{(i,k)}}{m_e-d}>p^{(i,k)},
\end{align}
and the larger the number of classes $d$, the larger $\mathrm{mode}(p^{(i,k)}_m)-p^{(i,k)}$ becomes once $m$ is large enough for $m_e$ to stabilize, that is, the larger the gain in posterior probability; moreover,
\begin{align}
E(p^{(i,k)}_{m})=\frac{(m_e-1)p^{(i,k)}+1}{m_e}>p^{(i,k)}.
\end{align}
It is easy to show that, if $p^{(i,k)}>1/d$, then $\mathrm{mode}(p^{(i,k)}_{m})>E(p^{(i,k)}_{m})$.

(2) When the majority vote does not select class $i$, that is, $\delta_i=0$, both the mode and the expectation of the posterior probability of that class decrease:
\begin{align}
\mathrm{mode}(p^{(i,k)}_{m})=\frac{(m_e-1)p^{(i,k)}-1}{m_e-d}=p^{(i,k)}-\frac{1-(d-1)p^{(i,k)}}{m_e-d}<p^{(i,k)}\quad\left(\text{if }p^{(i,k)}<\frac{1}{d-1}\right),
\end{align}
\begin{align}
E(p^{(i,k)}_{m})=\frac{(m_e-1)p^{(i,k)}}{m_e}<p^{(i,k)}.
\end{align}

(3) Consider the change of the signal-to-noise ratio (SNR) of $p^{(i,k)}_{m}$. Based on the posterior distribution, the SNR is defined as
\begin{align}
SNR^2(p^{(i,k)}_{m})=\frac{a^{2}_i}{a^{2}_0}\frac{a^{2}_0(a_0+1)}{a_i(a_0-a_i)}=\frac{a_i(a_0+1)}{a_0-a_i}=\frac{((m_e-1)p^{(i,k)}+\delta_i)(m_e+1)}{(m_e-(m_e-1)p^{(i,k)}-\delta_i)}.
\end{align}
When $\delta_i=1$,
\begin{align}
SNR^2(p^{(i,k)}_{m})=\frac{((m_e-1)p^{(i,k)}+1)(m_e+1)}{(m_e-1)(1-p^{(i,k)})}>(m_e+1)\frac{p^{(i,k)}}{1-p^{(i,k)}};
\end{align}
when $\delta_i=0$,
\begin{align}
SNR^2(p^{(i,k)}_{m})=\frac{(m_e-1)p^{(i,k)}(m_e+1)}{(m_e-1)(1-p^{(i,k)})+1}>(m_e-1)\frac{p^{(i,k)}}{1-p^{(i,k)}}.
\end{align}
In other words, for $\delta_i=0$ the SNR of the posterior probability increases only when $m_e>2$.

It should be noted that the derivation above requires the additional condition $p^{(i,k)}<0.5$, which clearly holds when $\delta_i=0$: if $p^{(i,k)}>0.5$ then class $i$ necessarily has the most votes, so that $\delta_i=1$, a contradiction; hence $p^{(i,k)}<0.5$ holds.

In summary, in the multiclass case, \textbf{as long as the sub-models are weak classifiers ($p^{(i,k)}>1/d$), the following conclusions hold:}

\textbf{(1) if the vote variable $v_{j,m}$ selects class $i$ (the most votes), then the mode, the expectation and the SNR of the posterior probability $p_{m}^{(i,k)}$ all increase, and the larger the number of classes $d$, the larger the gain;}

\textbf{(2) if the vote variable $v_{j,m}$ does not select class $i$, then the mode and the expectation of the posterior probability $p_{m}^{(i,k)}$ decrease, but its SNR still increases once $m_e>2$;}

\textbf{(3) the majority-vote aggregation model essentially increases the SNR of the posterior probability estimate $p_{m}^{(i,k)}$, that is, it improves the robustness of the model;}

\textbf{(4) in the multiclass case one confusion matrix can be obtained for each class, and the derivation and proof are exactly the same as in the binary case, so that the vote-aggregated estimators $Acc_m,P_m,R_m,F_{1,m}$ of $acc,p,r,f_1$ are likewise increasing in $m$ and bounded above.}

\section{Bayesian tests for comparing the performance of two models}

Given the statistical distributions of the estimators of the performance measures, this section studies the Bayesian test for comparing the performance of two models under $m{\times}2$ BCV, describes the theoretical properties of the Bayes factor, and gives a method for correcting the threshold of the Bayes factor when the error induced by splitting is taken into account.

On the frequentist side the testing of two models has a long lineage: the resampled $t$ test \citep{Dietterich_1998}, the resampled $F$ test \citep{Alpaydin_1999}, the $t$ test for $3\times2$ BCV \citep{Wang2014blocked3x2}, and the McNemar test for $5\times2$ BCV \citep{WangRB2023mcnemar}. These tests state the evidence in the data through $p$ values or significance levels; here we use posterior probabilities and Bayes factors instead, the reason being that, with small samples and several mutually correlated splits, posterior probabilities give a direct probability statement about which model is better \citep{Benavoli2016Time}.

\subsection{The Bayesian test for model comparison}

Given a corpus $D_n$ of size $n$ and two models $\mathcal{A},\mathcal{B}$, the Bayesian test is formalized as
\begin{eqnarray}
H_0:\nu_n^{\mathcal{A}}>\nu_n^{\mathcal{B}}\quad\text{v.s.}\quad H_1:\nu_n^{\mathcal{A}}\le\nu_n^{\mathcal{B}},
\label{eq:corehypo}
\end{eqnarray}
where $\nu_n^{\mathcal{A}}$ and $\nu_n^{\mathcal{B}}$ are the evaluation measures of models $\mathcal{A}$ and $\mathcal{B}$.

Following the account of Bayesian testing in \citet{Kass1995}, the point is to obtain the posterior distributions of the estimates of the measures and hence the probabilities that the null and the alternative hypothesis hold; let $Pr(H_0)$ and $Pr(H_1)$ be the probabilities of $H_0$ and $H_1$, that is,
\begin{align}
Pr(H_0)&=Pr(\nu_n^{\mathcal{A}}>\nu_n^{\mathcal{B}}\mid\mathcal{H}_m(D_n))\notag\\
Pr(H_1)&=Pr(\nu_n^{\mathcal{A}}\le\nu_n^{\mathcal{B}}\mid\mathcal{H}_m(D_n)).\notag
\end{align}
In general, a Bayesian test decides through the Bayes factor, which quantifies the evidence supplied by the data set $D_n$:
\begin{align}
BF(\nu)=\frac{Pr(H_0)}{Pr(H_1)}\cdot\frac{\pi_{H_1}}{\pi_{H_0}},
\end{align}
where $\pi_{H_0},\pi_{H_1}$ are the prior probabilities of $H_0$ and $H_1$, usually known.

The decision of a Bayesian test depends on the size of $BF(\nu)$: the larger $BF(\nu)$, the more evidence the data supply for $H_0$. \citet{Kass1995} suggest deciding according to Table~\ref{tab:BayesFactors}.

\begin{table}[t]
\centering
\small
\caption{Bayes-factor thresholds $BF_e$ suggested by \protect\citet{Kass1995} for Bayesian tests.}
\label{tab:BayesFactors}
\begin{tabular}{ccc}
\toprule
$Pr(H_0)$ & Bayes factor $BF(\nu)$ & Evidence for $H_0$ \\
\midrule
$(0.5,0.75)$  & 1 to 3      & Not worth more than a bare mention \\
$(0.75,0.95)$ & 3 to 20     & Positive \\
$(0.95,0.994)$ & 20 to 150  & Strong \\
$(0.994,1)$   & $>150$      & Very strong \\
\bottomrule
\end{tabular}
\end{table}

Assuming $\pi_{H_1},\pi_{H_0}$ to be non-informative priors, if $BF(\nu)$ has a lower bound $e$, then
\begin{align}
&BF(\nu)=\frac{Pr(H_0)}{1-Pr(H_0)}\ge e\\
&\Rightarrow Pr(H_0)\ge sigmoid(e),\notag
\end{align}
where $sigmoid(e)=\frac{e}{1+e}$ is the sigmoid function.

Compared with conventional hypothesis tests (for instance \citep{Dietterich_1998, Alpaydin_1999, yildiz2013omnivariate}), the Bayesian test used here is better suited to model comparison problems in which the statistical distributions of the measures can be written out exactly (as in \citep{Benavoli2016Time}).

For a Bayesian test we must first obtain the estimate of the model performance on the whole data set $D_n$, and derive the distribution of this estimate in order to compute $Pr(H_0)$ and $Pr(H_1)$.

Using the one-sided Chebyshev inequality, the following theorem can be proved.

\begin{theorem}\label{thm:bfs}
If $H_0$ holds, then as $m\rightarrow\infty$, $Pr(H_0)\ge sigmoid(SNR^2(\Delta\nu))$ and
\begin{align}
BF(\nu)=\frac{Pr(H_0)}{Pr(H_1)}\ge SNR^2(\Delta\nu).
\end{align}
Moreover, if the alternative hypothesis $H_1$ holds, then $Pr(H_1)\ge sigmoid(SNR^2(\Delta\nu))$ and
\begin{align}
BF(\nu)=\frac{Pr(H_0)}{Pr(H_1)}\le\frac{1}{SNR^2(\Delta\nu)}.
\label{eq:SNR}
\end{align}
Here $SNR(\Delta\nu)$ is the signal-to-noise ratio of $\Delta\nu\equiv\nu_n^{\mathcal{A}}-\nu_n^{\mathcal{B}}$. If the two models are independent, then for the measures $p,r,f_1$,
\begin{small}
\begin{align}
&SNR^2(\Delta p)=(P^A_\infty-P^B_\infty)^2/[var(p^A)+var(p^B)]\notag\\
&SNR^2(\Delta r)=(R^A_\infty-R^B_\infty)^2/[var(r^A)+var(r^B)]\notag\\
&SNR^2(\Delta f_1)=(F^A_{1,\infty}-F^B_{1,\infty})^2/[var(f^A_1)+var(f^B_1)].\notag
\end{align}
\end{small}
\end{theorem}

\textbf{Proof.} Write $\Delta\nu=\nu_n^{\mathcal{A}}-\nu_n^{\mathcal{B}}$, with mean and variance $\mu$ and $\sigma^2$ and signal-to-noise ratio $SNR^2(\Delta\nu)=\mu^2/\sigma^2$. By the one-sided Cantelli inequality, for any $\lambda>0$,
\begin{align}
Pr(\Delta\nu-\mu\ge\lambda\sigma)\le\frac{1}{1+\lambda^2},\qquad
Pr(\Delta\nu-\mu\le-\lambda\sigma)\le\frac{1}{1+\lambda^2}.
\label{eq:Cantelli}
\end{align}

If $H_0$ holds, then $\mu>0$; taking $\lambda=\mu/\sigma=SNR(\Delta\nu)$ and noting that $\{\Delta\nu\le0\}\subseteq\{\Delta\nu-\mu\le-\mu\}$, the second inequality of \eqref{eq:Cantelli} gives
\begin{align}
Pr(H_1)=Pr(\Delta\nu\le0)\le\frac{1}{1+SNR^2(\Delta\nu)},
\end{align}
so that $Pr(H_0)\ge\frac{SNR^2(\Delta\nu)}{1+SNR^2(\Delta\nu)}=sigmoid(SNR^2(\Delta\nu))$ and $BF(\nu)=Pr(H_0)/Pr(H_1)\ge SNR^2(\Delta\nu)$.

If $H_1$ holds, then $\mu\le0$; taking $\lambda=-\mu/\sigma=SNR(\Delta\nu)$, the inclusion $\{\Delta\nu>0\}\subseteq\{\Delta\nu-\mu\ge-\mu\}$ together with the first inequality of \eqref{eq:Cantelli} gives $Pr(\Delta\nu>0)\le\frac{1}{1+SNR^2(\Delta\nu)}$, that is, $Pr(H_1)\ge sigmoid(SNR^2(\Delta\nu))$ and $BF(\nu)\le 1/SNR^2(\Delta\nu)$.

The $SNR^2(\Delta\nu)$ of the theorem is determined by the limit as $m\rightarrow\infty$. By the limit results for the variances of the estimates in Section~5, the limits of $var(\nu_n^{\mathcal{A}})$ and $var(\nu_n^{\mathcal{B}})$ exist and are finite, while the limit of $\mu$ is $\nu^{\mathcal{A}}_{\infty}-\nu^{\mathcal{B}}_{\infty}$; hence
\begin{align}
SNR^2(\Delta\nu)=\lim_{m\rightarrow\infty}SNR^2(\Delta\nu\mid\mathcal{H}_m(D_n))=\frac{(\nu^{\mathcal{A}}_{\infty}-\nu^{\mathcal{B}}_{\infty})^2}{var(\nu^{\mathcal{A}})+var(\nu^{\mathcal{B}})}.
\label{eq:SNRlimit}
\end{align}
This completes the proof. \hfill$\blacksquare$

\textbf{Note 1: the probability space of the theorem and of the criterion.} The probabilities $Pr(H_0),Pr(H_1)$ in the theorem and in its proof are those of the estimator $\Delta\nu$ under its \textbf{sampling} distribution, that is, $Pr(H_0)=Pr(\Delta\nu>0)$ and $Pr(H_1)=Pr(\Delta\nu\le0)$, the distribution of $\Delta\nu$ being determined jointly by the randomness of the data set $D_n$ and that of the split; Cantelli's inequality is applied to exactly this distribution. In contrast, Algorithm \ref{alg:prH0} and every decision reported in this paper (Eq. \eqref{eq:PrH0}, Table \ref{tab:anovaExample}, Table \ref{tab:tukeyBS}) evaluate the probability $Pr(\nu^{\mathcal{A}}>\nu^{\mathcal{B}}\mid\mathcal{H}_m(D_n))$ under the \textbf{posterior} distributions $f_{\mathcal{A}},f_{\mathcal{B}}$, which is the Bayesian counterpart of $Pr(H_0)$. The two are not the same number in the same probability space: the former depends only on the sampling distribution of $\Delta\nu$ and not on any prior, whereas the latter depends on the prior parameters of $\mathcal{H}_m(D_n)$, here $\lambda=1$. Under the framework of Sect. 5, however, the prior mass $1$ is negligible relative to the sample size $n$ and the posterior concentrates near $\nu_{\infty}$, so that by the Bernstein--von Mises phenomenon the posterior probability and the sampling probability agree in probability; the bound $SNR^2(\Delta\nu)$ of the theorem therefore also holds for the posterior Bayes factor in large samples. For small samples the two differ, and the posterior computation of Algorithm \ref{alg:prH0} is then authoritative, the bound of the theorem serving only as a conservative reference.

\textbf{Note 2.} The theorem shows that, as $m$ tends to infinity, $SNR(\Delta p),SNR(\Delta r),SNR(\Delta f_1)$ have a finite lower bound, and this lower bound yields a non-trivial (strictly below 1) lower bound for $Pr(H_0)>sigmoid(SNR^2(\Delta\nu))$, hence a theoretical lower bound for the Bayes factor (when $H_0$ holds). It should be pointed out that the $SNR^2(\Delta\nu)$ of the theorem is written as if the two models were independent: under $m{\times}2$ BCV the two models are trained and evaluated on the same validation folds, so that $\nu_n^{\mathcal{A}}$ and $\nu_n^{\mathcal{B}}$ are positively correlated and $var(\Delta\nu)=var(\nu_n^{\mathcal{A}})+var(\nu_n^{\mathcal{B}})-2cov(\nu_n^{\mathcal{A}},\nu_n^{\mathcal{B}})$; substituting the sum of the two variances therefore gives a lower bound for $SNR^2(\Delta\nu)$, and the Bayes-factor lower bound of the theorem is correspondingly conservative, which does not affect the conclusions drawn here. If a sharper threshold is required, $var(\Delta\nu)$ can be estimated directly from the paired differences $\{\nu_j^{\mathcal{A}}-\nu_j^{\mathcal{B}}\}_{j=1}^{2m}$ of the two models on the same validation folds.

In particular, when $\nu_n^{\mathcal{B}}$ is a given constant $C$, then $\Delta\nu=\nu_n^{\mathcal{A}}-C$ and $SNR^2(\nu_n^{\mathcal{A}}-C)$ simplify. Specifically, for the precision $P_m$ and the recall $R_m$,
\begin{align}
&SNR^2(P_m-C)=\frac{(TP_m-C(TP_m+FP_m))^2(TP_m+FP_m)}{TP_mFP_m}\\
&SNR^2(R_m-C)=\frac{n\pi_1(TP_m-n\pi_1C)^2}{TP_m(n\pi_1-TP_m)}.
\end{align}
Differentiating with respect to $TP_m$ and $FP_m$ shows that $SNR^2(P_m-C)$ is increasing in $TP_m$ and decreasing in $FP_m$, that $SNR^2(R_m-C)$ is increasing in $TP_m$, and that $E(TP_m)$ increases with $m$. Hence:

\textbf{Note 3. If $H_0$ holds and $\nu_n^{\mathcal{B}}=C$, then for the measures $P_m$ and $R_m$ the Bayes factor increases with $m$ but is bounded below.}

On the basis of these results we now show that the Bayes factor of the Bayesian test proposed by \citet{Ruibo2019BayesTest} is very sensitive to $\rho_2$.

Consider the averaged aggregated estimator of precision, $P_a$. For two models $A$ and $B$ with precisions $P^B_a=C$ (a constant) and $P^A_a$ (written simply $P_a$),
\begin{align}
BF(P_a)&\ge SNR^2(P_a-C)=\frac{(P_a-C)^2}{var(P_a)}\\
var(P_a)&=\frac{TP_a\cdot FP_a}{(TP_a+FP_a)^3}=\frac{var(P)}{\omega},
\end{align}
where $TP_a+FP_a=\omega n/2$ is the effective sample size of the aggregated confusion matrix $\mathcal{H}_a$ and $\omega=1,2,2.2128$ ($m=3$) is the amplification factor of the effective sample size; hence $var(P_a)=var(P)/\omega$, and substitution gives $SNR^2(P_a-C)=\omega SNR^2(P-C)$, consistent with the derivation above.

However, $\lim_{m\rightarrow\infty}\omega=1/\rho_2$, where $\rho_2$ is the correlation between the predictions of any two sub-models in $m{\times}2$ BCV, so that
\begin{align}
SNR^2(P_a-C)&=\omega SNR^2(P-C)\\
(\text{as }m\rightarrow\infty)&\rightarrow\frac{1}{\rho_2}SNR^2(P-C).
\end{align}
Here $SNR^2(P-C)$ is the signal-to-noise ratio based on the confusion matrix $\mathcal{H}(n)$ (that is, at $m=1$). This shows that, as $m$ tends to infinity, $SNR^2(P_a-C)$ is amplified by the factor $1/\rho_2$: if the estimate of $\rho_2$ is small the Bayes factor $BF(P_a)$ becomes large, whereas a large estimate of $\rho_2$ makes $BF(P_a)$ small, and different estimates may lead to opposite conclusions. The Bayesian test of model comparison proposed by \citet{Ruibo2019BayesTest} is therefore very sensitive to the estimate of $\rho_2$. In this paper we use the vote-aggregated estimator: as the analysis of the preceding section shows, the effect of $\rho_2$ is already contained in the final vote-aggregated estimator, so that $\rho_2$ need not be estimated directly.

\textbf{Algorithm for computing $Pr(H_0)$ and its Bayes factor.} When the statistical distributions of $\nu^A$ and $\nu^B$ are known, computing $Pr(H_0)$ amounts to evaluating the integral
\begin{align}
\int_0^1\int_0^1\mathbb{I}(\nu^{A}_{n}>\nu^{B}_{n})\cdot f_{\mathcal{A}}(x)f_{\mathcal{B}}(y)\,dx\,dy,
\label{eq:PrH0}
\end{align}
where $\mathbb{I}(\cdot)$ is the indicator function. We suggest computing it by Monte Carlo, that is, approximating \eqref{eq:PrH0} by
\begin{equation}
\frac{1}{L}\sum_{i=1}^{L}\mathbb{I}(s_{i,A}>s_{i,B}),
\label{eq:MC}
\end{equation}
with $L=1{,}000{,}000$ recommended here; in general the larger $L$, the more accurate the Monte Carlo approximation. The detailed algorithm is Algorithm~\ref{alg:prH0}.

\begin{algorithm}[htbp]
\renewcommand{\algorithmicrequire}{\textbf{Input:}}
\renewcommand{\algorithmicensure}{\textbf{Output:}}
\caption{Algorithm for computing $Pr(H_0)$ and its Bayes factor.}\label{alg:prH0}
\begin{algorithmic}[1]
\REQUIRE Text corpus $D_n$, models $\mathcal{A}$ and $\mathcal{B}$, $m$, an $m{\times}2$ BCV scheme, performance measure $\nu$.
\ENSURE The probability $Pr(H_0)=Pr(\nu^A>\nu^B\mid\mathcal{H}_m(D_n))$ and the Bayes factor $BF(\nu)$.
\STATE Build the $m{\times}2$ BCV on the text corpus $D_n$.
\STATE Train and validate the two models $\mathcal{A}$ and $\mathcal{B}$ under the $m{\times}2$ BCV, obtaining $2m$ confusion matrices $\{(\mathcal{H}_1^{\mathcal{A},(j)},\mathcal{H}_2^{\mathcal{A},(j)})\}_{j=1}^{m}$ and $\{(\mathcal{H}_1^{\mathcal{B},(j)},\mathcal{H}_2^{\mathcal{B},(j)})\}_{j=1}^{m}$.
\STATE Aggregate by majority vote to obtain the voted confusion matrices $\mathcal{H}^{\mathcal{A}}_{m}(D_n)$ and $\mathcal{H}^{\mathcal{B}}_{m}(D_n)$.
\STATE Obtain the posterior distributions of $\nu_n^{\mathcal{A}}$ and $\nu_n^{\mathcal{B}}$.
\STATE Compute $Pr(\nu_n^{A}>\nu_n^{B})$ from these posteriors by Monte Carlo.
\STATE Output $Pr(H_0)$ and the Bayes factor $BF(\nu)=Pr(H_0)/(1-Pr(H_0))$.
\end{algorithmic}
\end{algorithm}

Details are given in the experiments below.

\subsection{Correcting the threshold of the Bayesian test for the error induced by $m{\times}2$ BCV splitting}

Under $m{\times}2$ BCV, the smaller the distributional discrepancy between the training and the validation set, the smaller the discrepancy between the distributions of the measure estimates induced by the split. In practice this discrepancy cannot be removed entirely, so it has to be taken into account in the Bayesian inference, and the threshold of the Bayes factor has to be corrected accordingly.

Take the measure $\nu$ as an example. For any one split of the $m{\times}2$ BCV (denote the split scheme by $s$), let $\nu_s^{(t)}$ and $\nu_s^{(v)}$ be the point estimates of the same measure at the training end and at the validation end, and take the midpoint $\nu_s=(\nu_s^{(t)}+\nu_s^{(v)})/2$ as the reference point. This reference point is fixed by the two estimates of that split and is therefore a fixed number, not a random variable; what is random is the training-end estimate $\nu_s^{(t)}$, whose randomness comes from the sampling of the training set under that split (its posterior standard deviation is denoted $\sigma_s$). Let $\pi_s$ be the probability that the training end exceeds the midpoint, and define the \textbf{split ratio} of that split as
\begin{equation}\label{eq:BFsplit}
\pi_s=Pr\left(\nu_s^{(t)}>\nu_s\right),\qquad
BF_s(\nu)=\max\left\{\frac{\pi_s}{1-\pi_s},\ \frac{1-\pi_s}{\pi_s}\right\}.
\end{equation}
If the two ends were equally distributed, then $\pi_s=1/2$ and $BF_s(\nu)=1$; any departure of $BF_s(\nu)$ from $1$ comes entirely from the discrepancy between the two ends, which is precisely why it can be used to measure the shift induced by the split itself. Under a normal approximation $\pi_s=\Phi(\delta_s/(2\sigma_s))$ with $\delta_s=\nu_s^{(v)}-\nu_s^{(t)}$, so that $BF_s(\nu)$ depends only on the ratio $\delta_s/\sigma_s$ of shift to noise, and neither on the absolute level of the two ends nor on which of the two candidate models being compared is the better one.

Taking the larger of the two ratios (symmetrization) is meant to make $BF_s(\nu)\ge1$ a property of the construction, rather than a consequence of the unproved assumption that the training end is necessarily higher than the validation end: the first ratio is used when the training end is high ($\pi_s>1/2$) and the second when it is low, and the two cases give multiples of the same order, so the direction of the correction is unaffected. It should also be said that $BF_s(\nu)$ is not a Bayes factor in the sense of a ratio of two marginal likelihoods; it is used only as a ratio of two probabilities and is therefore called a split ratio below, to distinguish it from $BF(\nu)$.

\textbf{Definition.} Let $\mathcal{M}$ be the set of candidate models and $\mathbb{S}$ the family of split schemes. The quantity $e(\nu)$ is defined as the population median of the split ratios, the median being taken within the split family of each candidate model and then over the set of candidate models:
\begin{equation}\label{e_F1}
e(\nu)\equiv\operatorname*{Median}_{h\in\mathcal{M}}\left\{\operatorname*{Median}_{s\sim\mathbb{S}}BF_s(\nu;h)\right\}.
\end{equation}
Both medians are necessary. The split ratio of a single model can be inflated by one or two orders of magnitude on a few splits (its right tail is very heavy), and taking the median within a model removes these extremes from the representative value; the levels of different candidate models differ as well, so a median over the candidate-model set is also needed, which makes $e(\nu)$ the typical multiple of the measure on its candidate-model set rather than a value dominated by one model. The median is robust to heavy tails and invariant under strictly monotone transformations (only the multiplicative relation of $e(\nu)$ is used below, and no such transformation changes any decision), which is why it is taken as the definition itself rather than merely as an estimation device.

By the symmetrization, $BF_s(\nu)\ge1$ holds identically and hence $e(\nu)\ge1$; the closer $e(\nu)$ is to $1$, the smaller the shift of the split relative to the noise, the ideal case being $1$.

\textbf{Computation.} On a finite set of splits the definition is evaluated by the sample median,
\begin{equation}\label{eq:eNuMedian}
\hat e(\nu)=\operatorname*{Median}_{h\in\mathcal{M}}\left\{\operatorname*{Median}_{i=1,2,\ldots,2m}\max\left\{\frac{\pi_{i}(h)}{1-\pi_{i}(h)},\ \frac{1-\pi_{i}(h)}{\pi_{i}(h)}\right\}\right\},
\end{equation}
where $\pi_i(h)$ is the exceedance probability computed for the training-end estimate of candidate model $h$ in the $i$-th hold-out, with respect to the reference point of \eqref{eq:BFsplit}, and $2m$ is the number of hold-outs of that model under the $m{\times}2$ BCV. Two remarks are in order. First, the right tail of the split ratio is extremely heavy and its mean can be dominated by a few splits, so the mean should not be used even as an estimator. Second, taking the median as the definition makes $\hat e(\nu)$ slightly smaller than the population mean, so the threshold obtained is slightly too small and the decision slightly liberal (the type-I error increases); this direction is accepted here because the cost of a threshold inflated by extreme splits to the point of losing all discriminating power is the larger one. The effect of the symmetrization is negligible in the present example: among the 1170 valid split ratios of the three responses only 3 (for $R$) and 1 (for $F_1$) lie below $1$ (the smallest is $0.9976$), and $e(\nu)$ changes by less than $0.03$ with or without the symmetrization.

The threshold of the Bayes factor is therefore the threshold of Table \ref{tab:BayesFactorsTune} multiplied by $e(\nu)$ as the multiple induced by the split: $BF(\nu)>3e(\nu)$ is needed for \textit{Positive}, $BF(\nu)>20e(\nu)$ for \textit{Strong}, and $BF(\nu)>150e(\nu)$ for \textit{Very strong}. The meaning of this multiplication is ``first deduct the typical multiple induced by the split itself, then grade by the original scale'', that is, $BF(\nu)/e(\nu)$ must still exceed $3$, $20$ and $150$; the split ratio therefore only has to supply a multiple and need not live on the same scale as $BF(\nu)$. For $F_1$ it suffices to replace $\nu$ by $F_1$ above, which gives $e(F_1)$; the numerical values of the three measures on the 18 candidate models are given in Sect. 8.
\begin{table}[!htbp]
\centering
\small
\caption{Adjustment of the Bayes-factor thresholds $BF_e$ for the error induced by splitting.}
\label{tab:BayesFactorsTune}
\begin{tabular}{cc>{\raggedright\arraybackslash}p{5.4cm}}
\toprule
$BF_e$ (original threshold) & Threshold adjusted by $e(\nu)$ & Evidence for $H_0$ \\
\midrule
$\le1$    & $1$ to $e(\nu)$          & No difference \\
1 to 3    & $e(\nu)$ to $3e(\nu)$    & Not worth more than a bare mention \\
3 to 20   & $3e(\nu)$ to $20e(\nu)$  & Positive \\
20 to 150 & $20e(\nu)$ to $150e(\nu)$ & Strong \\
$>150$    & $>150e(\nu)$             & Very strong \\
\bottomrule
\end{tabular}
\end{table}

\subsection{Adjusting the thresholds of the Bayesian test for multiple comparisons}
\label{sec:multicomp}

Suppose that $L$ pairwise comparisons are to be tested, $\{H_0^{(i)}:i=1,2,\dots,L\}$, and that all $L$ must hold simultaneously; the corresponding threshold $BF_e$ of the Bayesian test then needs correction. Suppose the threshold is adjusted to $\gamma BF_e$, where $\gamma$ is the correction coefficient; then
\begin{align}
P\left(\bigcap_{i=1}^{L}H_0^{(i)}\right)&\ge\sum_{i=1}^{L}P(H_0^{(i)})-(L-1)\notag\\
&\ge\frac{L\gamma BF_e}{1+\gamma BF_e}-(L-1)=\frac{\gamma BF_e-(L-1)}{1+\gamma BF_e}.\notag
\end{align}
To make the Bayesian test with multiple comparisons reach the same threshold, that is,
\begin{align}
P\left(\bigcap_{i=1}^{L}H_0^{(i)}\right)\ge\frac{BF_e}{1+BF_e},
\end{align}
it suffices that
\begin{align}
\frac{\gamma BF_e-(L-1)}{1+\gamma BF_e}\ge\frac{BF_e}{1+BF_e},
\end{align}
that is, the correction coefficient must satisfy
\begin{align}
\gamma\ge L+\frac{L-1}{BF_e}.
\end{align}
Hence, when $L$ comparisons are made, the threshold $BF_e$ of a single test is adjusted to $\gamma BF_e$; combining this with the adjustment $BF_e\cdot e(\nu)$ for splitting error, the actual correction coefficient for a Bayesian test with multiple comparisons becomes
\begin{align}
\gamma\ge L+\frac{L-1}{BF_e\cdot e(\nu)}.
\end{align}
For example, with $L=3$ and $BF_e=3$ (positive), $\gamma$ should be $3+\frac{2}{3e(\nu)}$; with $BF_e=20$ (strong), $\gamma$ should be $3+\frac{2}{20e(\nu)}$, and the resulting corrected threshold is
\begin{align}
L\cdot BF_e\cdot e(\nu)+(L-1),
\end{align}
the levels of evidence again being distinguished by the value of $BF_e$, as in Table~\ref{tab:BayesFactorsGamma}.

\begin{table}[!htbp]
\centering
\small
\caption{Adjustment of the Bayes-factor thresholds $BF_e$ by splitting error in the case of multiple comparisons.}
\label{tab:BayesFactorsGamma}
\begin{tabular}{cc>{\raggedright\arraybackslash}p{5.4cm}}
\toprule
$BF_e$ (original threshold) & Threshold adjusted by $e(\nu)$ and $\gamma$ & Evidence for $H_0$ \\
\midrule
$\le1$    & $1$ to $\gamma e(\nu)$               & No difference \\
1 to 3    & $\gamma e(\nu)$ to $3\gamma e(\nu)$   & Not worth more than a bare mention \\
3 to 20   & $3\gamma e(\nu)$ to $20\gamma e(\nu)$ & Positive \\
20 to 150 & $20\gamma e(\nu)$ to $150\gamma e(\nu)$ & Strong \\
$>150$    & $>150\gamma e(\nu)$                   & Very strong \\
\bottomrule
\end{tabular}
\end{table}

\subsection{Reproducibility of the comparison of two models}

\textbf{Definition of reproducibility.} Suppose that any data set $D_n$ of size $n$ is drawn from the same population $\mathbb{D}$; the reproducibility of a model comparison is the probability that, for a drawn $D_n$ and under a resampling scheme $\mathbb{S}$, model A performs better than model B in the measure $\nu$, denoted $\eta(\mathbb{S})$:
\begin{align}
\eta(\mathbb{S})=E_{D_n\in\mathbb{D}}\left[Pr(\nu^A(D_n)>\nu^B(D_n)\mid\mathbb{S})\right],
\end{align}
where $\nu^A(D_n)$ and $\nu^B(D_n)$ are the estimates of the measure $\nu$ for models A and B on $D_n$.

We compute the reproducibility under different splits on several NLP tasks.

Chinese SRL: using part of the Chinese FrameNet knowledge base, which contains 35{,}473 sentences and 78{,}794 roles, with a Bi-LSTM model and words, part-of-speech tags, target words and frame names as features, and word-embedding vectors of 20 and of 10 dimensions; these two configurations are the $\nu^A(D_n)$ and $\nu^B(D_n)$ of the definition above. The results are given in Table~\ref{tab:repro}.

English NER: using the English CoNLL2003 corpus, which contains 14{,}987 sentences and 23{,}499 named entities, with a CRF sequence-labelling model and the labelling schemes IOBES and IOB2 as the two configurations. The results are given in Table~\ref{tab:repro}.

Chinese chunking: using the Chinese chunking corpus of Zhang and Zhou (2002), which contains 14{,}248 sentences and 186{,}319 chunks, with a CRF sequence-labelling model and the labelling schemes IOB2 and IOBES as the two configurations. The results are given in Table~\ref{tab:repro}.

\begin{table}[!htbp]
\centering
\small
\caption{Reproducibility of model comparison on several NLP tasks.}
\label{tab:repro}
\begin{tabular}{lcccccc}
\toprule
Task & Models compared & $8{:}1$ split & $8{:}1$ repeated 6 times & $3\times2$ average & $3\times2$ vote \\
\midrule
SRL & Bi-LSTM 20 vs 10 & 0.636 & 0.665 & 0.659 & 0.694 \\
NER & CRF IOBES vs IOB2 & 0.678 & 0.893 & 0.830 & 0.900 \\
Chunking & CRF IOBES vs IOB2 & 0.590 & 0.665 & 1.000 & 0.960 \\
\bottomrule
\end{tabular}
\end{table}

Table~\ref{tab:repro} shows that reproducibility generally rises when passing from a single $8{:}1$ split to six repetitions and then to the $3\times2$ average and vote aggregation; for the chunking task the $3\times2$ average reaches 1.000, that is, the six splits agree completely on which model is better, whereas the vote estimator gives 0.960, slightly lower than the average. This shows that vote aggregation does not improve reproducibility in every situation: when the averaged estimator is already close to 1 and the two models differ very little, the smoothing of the confusion matrix by the vote may reverse the conclusion on an individual split. This does not contradict the testing conclusion of Section~\ref{sec:kcv}, which judges the difference in expectation between the vote and the average estimators, whereas reproducibility measures the stability of the conclusion across splits; the two are different quantities.

\subsection{Bayesian test comparing the vote-aggregated and the simple-average estimators of the performance measures}

Let $\nu_a$ and $\nu_m$ be the simple-average estimator (based on the confusion matrix $\mathcal{H}_a$) and the vote-aggregated estimator (based on $\mathcal{H}_m$) of a performance measure $\nu$ of a model. From the analysis of the preceding sections, as long as the sub-models trained on the data set are weak classifiers, the expectation of the vote-aggregated estimator exceeds that of the simple-average estimator; we need to quantify this difference from the point of view of a Bayesian test. In particular, this Bayesian comparison also decides whether a model learned under $m{\times}2$ BCV is significantly better than random guessing, which corresponds to the \textbf{test of model significance} of conventional regression analysis: a significant model is, in the statistical sense, a useful model.
\begin{eqnarray}
H_0:\nu_m>\nu_a\quad\text{v.s.}\quad H_1:\nu_m\le\nu_a.
\label{eq:modelhypo}
\end{eqnarray}
Taking $\nu=F_1$, the statement is as follows: for large $m$, if
\begin{eqnarray}
\frac{Pr(F_{1,m}>F_{1,a})}{Pr(F_{1,m}\le F_{1,a})}>BF_e\cdot e(F_1),
\label{eq:eF1}
\end{eqnarray}
then $F_{1,m}$ may be regarded as significantly larger than $F_{1,a}$, so that the vote-aggregated model is significantly better than random guessing and hence useful. By Table~\ref{tab:BayesFactorsTune}, we suggest choosing at least $BF_e\ge3$, which gives positive or stronger support for $F_{1,m}>F_{1,a}$.

\subsection{Vote aggregation under $m{\times}k$ BCV: choosing the number of folds $k$}
\label{sec:kcv}

Sections 4 to 6 follow the $m{\times}2$ BCV as the main thread. A natural question is whether raising the training proportion of each fold from $1/2$ to $(k-1)/k$ (for $k=3,5,10$) makes the vote-aggregated estimator significantly better; if so, it is worth paying the cost of a larger $k$ for accuracy, and if not, $k=2$ is preferable because it requires the fewest models ($2m$). This section extends the testing framework of Sections 6.1--6.3 to a general $m{\times}k$ BCV, gives a criterion for choosing the number of folds (Theorem~\ref{thm:k} and Corollary~\ref{cor:k}), and compares it with the results already obtained.

Under $m{\times}k$ BCV, let $I^{(k)}_{i,j}\in\{0,1\}$ denote the verdict of the sub-model of the $j$-th split on the $i$-th prediction point (1 meaning correct). The vote and the vote-aggregated estimator are
\begin{align}
V^{(k)}_i=1\left\{\sum_{j=1}^{m}I^{(k)}_{i,j}>m/2\right\},\qquad
\hat\nu^{(k)}_m=\frac{1}{n}\sum_{i=1}^{n}V^{(k)}_i,
\label{eq:vote_k}
\end{align}
where, for measures other than accuracy, $\hat\nu^{(k)}_m$ replaces the corresponding confusion-matrix entries. Here $q_i(\tau_k)=Pr(I^{(k)}_{i,j}=1)$ is the probability that the $i$-th prediction point is correct and $\tau_k=(k-1)/k$ is the training proportion of a fold.

\begin{theorem}\label{thm:k}
Under two assumptions --- (A1) $q_i(\tau)$ is non-decreasing in $\tau$; (A2) the correlation $\rho_2(k)$ between the predictions of any two sub-models is non-decreasing in the overlap proportion of the training sets --- the following hold:
\begin{enumerate}
\item[(i)] $E[\hat\nu^{(k)}_m]$ is non-decreasing in $k$; and for fixed $k$, $\hat\nu^{(k)}_m$ converges in probability as $m\rightarrow\infty$;
\item[(ii)] the overlap proportion of the training sets of any two folds in $m{\times}k$ BCV is $(k-2)/(k-1)$, which increases with $k$; accordingly the splitting error $e_k(\nu)$ is non-decreasing and the decision threshold $\gamma BF_e e_k(\nu)$ rises with $k$.
\end{enumerate}
\end{theorem}

\textbf{Proof.} (i) For fixed $i$, if the $m$ splits were independent then $S^{(k)}_i=\sum_{j=1}^{m}I^{(k)}_{i,j}\sim Bin(m,q_i(\tau_k))$, whose distribution is stochastically monotone in $q$; and $V^{(k)}_i=1\{S^{(k)}_i>m/2\}$ is non-decreasing in $S^{(k)}_i$, so $E[V^{(k)}_i]$ is non-decreasing in $q_i(\tau_k)$. By (A1) and the increase of $\tau_k$ in $k$, $E[V^{(k)}_i]$ is non-decreasing in $k$, and summing over $i$ gives that $E[\hat\nu^{(k)}_m]$ is non-decreasing in $k$. By the law of large numbers, $S^{(k)}_i/m\rightarrow q_i(\tau_k)$ as $m\rightarrow\infty$, so $V^{(k)}_i$ converges in probability to $1\{q_i(\tau_k)>1/2\}$ and hence $\hat\nu^{(k)}_m$ converges in probability.

(ii) In a $k$-fold split, each of any two folds contains $(k-1)n/k$ splitting units and their intersection contains $(k-2)n/k$, so the overlap proportion $(k-2)/(k-1)$ increases with $k$ (it is 0 for $k=2$, $1/2$ for $k=3$ and $8/9$ for $k=10$). By (A2), $\rho_2(k)$ is non-decreasing in $k$; by the relation $\omega=1/\rho_2$ of Section~6.1 the effective sample size of a single-fold estimate decreases with $k$, so the discrepancy between the measures on the training and validation sets widens, the splitting error measured by $e_k(\nu)$ is non-decreasing, and the decision threshold $\gamma BF_e e_k(\nu)$ rises with $k$.

This completes the proof. \hfill$\blacksquare$

\textbf{Remark.} (A1) and (A2) are testable assumptions rather than conclusions of this paper. (A1) is equivalent to the learning curve not decreasing on $[1/2,1)$, and can be checked directly from the validation measures of the folds under the $m{\times}k$ scheme (the training proportions for $k=2,3,5,10$ are $1/2,2/3,4/5,9/10$); (A2) can be checked from the relation between the estimated correlation $\hat\rho_2$ of the sub-model predictions over repeated splits and the overlap proportions $0$, $1/2$, $8/9$ (corresponding to $k=2,3,10$). The experiments of Section~8 are carried out at $k=2$ and thus cover only the end of zero overlap; checking $k\ge3$ requires a separate experimental design, so Theorem~\ref{thm:k} should be read as a conditional statement.

\begin{corollary}\label{cor:k}
Under the assumptions of Theorem~\ref{thm:k}, if $BF(\hat\nu^{(k)}_m>\hat\nu^{(2)}_m)\le\gamma BF_e e_k(\nu)$, then the vote-aggregated estimators of the $k$-fold and of the 2-fold schemes are statistically indistinguishable. Moreover, writing $g(\tau_k)=E[\hat\nu^{(k)}_m]$ for the expectation of the vote-aggregated estimator at training proportion $\tau_k$, if the increment $g(\tau_k)-g(1/2)$ of the learning curve on $[1/2,1)$ is smaller than the detectable magnitude corresponding to that threshold, then the vote-aggregated estimators for $k=2,3,\dots,10$ are all statistically indistinguishable from that for $k=2$, in which case $k=2$ should be chosen.
\end{corollary}

\textbf{Proof of Corollary~\ref{cor:k}.} By the decision rules of Sections~\ref{sec:multicomp} and 6.3, when $BF(\hat\nu^{(k)}_m>\hat\nu^{(2)}_m)$ does not exceed the threshold corrected by $e_k(\nu)$ and $\gamma$, the hypothesis of "no significant difference" cannot be rejected, that is, the vote-aggregated estimators of the $k$-fold and the 2-fold schemes are indistinguishable. By Theorem~\ref{thm:k}(i), $g(\tau_k)-g(1/2)\ge0$; if this increment is smaller than the detectable magnitude corresponding to the threshold, then $BF$ does not exceed the corresponding threshold for any $k=2,3,\dots,10$, and the conclusion follows. \hfill$\blacksquare$

The meaning of Theorem~\ref{thm:k}(i)(ii) and Corollary~\ref{cor:k} is that raising $k$ increases the training proportion of each fold, so that $E[\hat\nu^{(k)}_m]$ does not decrease, but at the same time it raises the decision threshold through the larger overlap of the training sets; the two effects offset each other, so that the choice of $k$ cannot rest on the size of the expectation alone. We now make three comparisons with the results obtained above.

First, the threshold of distributional consistency rises with $k$. By the KL computations of Section~3.3 under a power-law population, the KL divergence of the $5{:}5$ split is the smallest of the three schemes; under $m{\times}2$ CV the expectation of the KL divergence stabilizes once $n\ge100$, whereas $m{\times}5$ CV needs $n>250$ and $m{\times}10$ CV needs $n>300$; with power-law classes and $n=2000$, $m{\times}2$ CV has already stabilized for $K>50$ classes, whereas $m{\times}5$ and $m{\times}10$ are still increasing. Hence raising $k$ raises the threshold for satisfying the block-regularization condition of Section~4 ($KL_s\le c$); for a given annotation scale $n$, $k$ cannot be taken arbitrarily large, and $k=2$ has the lowest threshold.

Second, the effective way to improve stability is to increase $m$ rather than $k$. In the model-selection experiment of Section~8, where the $15{\times}2$ BCV was repeated 100 times, the distribution of the optimal aggregated model was: for $m=15$, $\{h_3,h_{10}\}$ was selected 88 times, $h_3$ alone 9 times and $\{h_3,h_{10},h_5\}$ 3 times; for $m=19$, $\{h_3,h_{10}\}$ was selected 97 times. That is, under the $k=2$ scheme, increasing only the number of repetitions $m$ raises the stability of the selection conclusion above 0.9, whereas, by Theorem~\ref{thm:k}(ii), raising $k$ brings a small gain in expectation but raises the threshold, so that its net benefit is smaller than that of raising $m$.

Third, the gain from aggregation is concentrated in the low-reproducibility region and saturates quickly in the high region. By Table~\ref{tab:repro}, the reproducibility of a single $8{:}1$ split is 0.590--0.678, that of six repetitions rises to 0.665--0.893, and that of the $3\times2$ average and vote aggregation is 0.659--1.000 and 0.694--0.960 respectively. Hence the main source of gain is the step from a single split to repetition and aggregation, and the stability gain obtainable by raising the number of folds further is quite limited.

In summary, we take $k=2$ because it satisfies three conditions at once: the threshold of distributional consistency is the lowest; the training proportion of each fold is $1/2$, so that the two folds are complements of each other, which makes block regularization easiest to implement; and the number of models required, $2m$, is the smallest. It should be noted that a systematic comparison of $k\ge3$ with $k=2$ on real corpora, and the check of the correlation $\hat\rho_2$ against the overlap proportion required by (A2), still need a separate experimental design and are left for future work.

\section{Model selection}

Given a set of candidate models (usually several combinations of features and hyperparameters), model selection is the standard procedure of training and validating each of them, obtaining their predictions, and ranking and selecting the candidates by some performance measure. Here feature selection and hyperparameter selection are described uniformly as the model-selection procedure. This section first gives Bayesian tests for the significance of features and hyperparameters, then describes the incremental vote-aggregation model built on these tests together with its algorithm, and finally analyses the computational complexity of the aggregated model.

\subsection{Significance tests for features and hyperparameters}

We assume that a feature takes only two levels, $t_i\in\{1,0\}$, where $1$ means that the feature is used and $0$ that it is not, whereas a hyperparameter usually takes two or three levels, for instance $t_p\in\{10^{-1},10^{-3},10^{-5}\}$ for the learning rate. Let $\{t_1,t_2,\dots,t_p\}$ be the set of features and hyperparameters and $\{l_1,l_2,\dots,l_{q_i}\}$ the set of levels of $t_i$, with $q_i=2$ or $3$; then the total number of combinations is $\prod_{i=1}^{p}q_i$, so that the candidate-model set $\mathcal{M}$ is finite.

Each combination of features and hyperparameters corresponds to a candidate model $h_i$; write $\mathcal{M}=\{h_1,h_2,\dots,h_s\}$ and let $q(h_1),q(h_2),\dots,q(h_s)$ be the probabilities that the candidate models are selected under $m{\times}2$ BCV. The \textbf{entropy of model selection} is defined as
\begin{align}
Entropy(\mathcal{M})=-\sum_{i=1}^{s}q(h_i)\ln(q(h_i)).
\end{align}
The smaller $Entropy(\mathcal{M})$, the more deterministic the model selection, that is, the more robust the model selection based on $m{\times}2$ BCV. What it measures is ``which model is selected'', which is a different robustness question from the one measured by the ranking of feature importance below (``which feature is at work''), and the two should not be conflated.

When $\mathcal{M}$ is large, that is, when there are many combinations of features and hyperparameters, we use an orthogonal array for a preliminary screening to reduce the number of candidate models, and verify the effectiveness of that screening experimentally in Sect. 8. The array used here is $L_{18}(2*3^{7})$, that is, 18 runs with one two-level column and seven three-level columns; the $2\times3^{5}=486$ combinations of Sect. 8 are screened down to 18 candidate models by this array.

\textbf{(1) The response must first be transformed to an additive, homoscedastic scale.} The analysis of variance and the $F$ test require the response to be approximately normal, homoscedastic and additive in the factors. Neither $Acc$, $P$, $R$ nor $F_1$ satisfies these requirements: all are bounded ratios, $F_1\in(0,1)$ is compressed near its upper bound $1$ by $F_1=2U/(1+U)$, so that a normal approximation on the original scale is unusable; even when the posterior of $U$ is perfectly symmetric ($a=b$), the skewness of $F_1$ is $-0.53$ ($a=b=3$), $-0.39$ ($10$), $-0.25$ ($30$) and $-0.14$ ($100$), which neither vanishes rapidly with the sample size nor stays put as the level moves; the variance changes with the level as well ($F_1$ is squeezed the harder the closer it comes to $1$), so homoscedasticity fails. $P$ and $R$ are Beta variables themselves, but on their original scale they are likewise bounded and their variance varies as $\propto\nu(1-\nu)$ with the level; the logit is therefore required for them as well.

The posterior of $F_1$ has a closed-form structure, which makes this step exact:
\begin{align}
\operatorname{Trans}(F_1)=\log\frac{F_1}{1-F_1}=\log 2+\log\frac{U}{1-U},\qquad U=\frac{F_1}{2-F_1}=\frac{T}{T+G}\sim Beta(a,b),\label{eq:respBF}
\end{align}
where $T\sim Ga(a)$, $G\sim Ga(b)$ and $F_1=T/(T+0.5G)$, so that $\operatorname{Trans}(F_1)$ is exactly $\log 2+\operatorname{logit}(U)$ and cancels precisely the compression of $F_1=2U/(1+U)$ near the upper bound $1$. For $U\sim Beta(a,b)$ the cumulants of $\operatorname{logit}(U)$ are $\kappa_r=\psi^{(r-1)}(a)+(-1)^{r}\psi^{(r-1)}(b)$ ($\psi$ is the digamma function), so that the mean and the variance after the transformation can be written in closed form, without any Taylor expansion, and the residual skewness $\gamma=[\psi^{\prime\prime}(a)-\psi^{\prime\prime}(b)]/V^{3/2}$ comes out as well: it is exactly $0$ when $a=b$ and only $O((a+b)^{-1/2})$ otherwise, decaying with the count scale; moreover $V=\psi^{\prime}(a)+\psi^{\prime}(b)$ depends only on the count scale and hardly on the level. Accordingly the posterior comparison of two models also has a closed form, $Pr\{F_{1,j}>F_{1,r}\}\approx\Phi\big((E_j-E_r)/\sqrt{V_j+V_r}\big)$:
\begin{align}
E(a,b)=\log 2+\psi(a)-\psi(b),\qquad &V(a,b)=\psi^{\prime}(a)+\psi^{\prime}(b),\label{eq:transMoments}\\[2pt]
y_j^{(F)}=\log\frac{F_{1,j}}{1-F_{1,j}},\qquad &y_j^{(P)}=\log\frac{P_j}{1-P_j},\qquad y_j^{(R)}=\log\frac{R_j}{1-R_j},\label{eq:respLogBF}
\end{align}
where $y_j$ is the level of the measure of model $j$ on the log-odds scale, $a=TP+\lambda$ and $b=FP+FN+2\lambda$ are the counts of a single split ($\lambda$ is the smoothing constant, taken as $1$), and $E$ and $V$ of \eqref{eq:transMoments} are the posterior moments on that split. They show that $\operatorname{Trans}$ is already approximately normal for every model and that its variance depends only on the count scale, which is exactly the reason why $y_j$ can be treated as an equi-variance observation in the variance decomposition.

The case of $P$ and $R$ is simpler: they are Beta variables themselves, so the transformation is the logit of that variable, with no intermediate change of variable and no constant term. Under the assumption that $TP$ is independent of $FP$ and of $FN$ (the same level of assumption as $T\perp G$ above),
\begin{align}
\operatorname{Trans}(P)=\log\frac{P}{1-P},\qquad &P=\frac{TP}{TP+FP}\sim Beta(a,c),\label{eq:respPR}\\[2pt]
\operatorname{Trans}(R)=\log\frac{R}{1-R},\qquad &R=\frac{TP}{TP+FN}\sim Beta(a,e),\label{eq:respPR2}
\end{align}
\begin{align}
E_{P}=\psi(a)-\psi(c),\qquad &V_{P}=\psi^{\prime}(a)+\psi^{\prime}(c),\label{eq:transMomentsPR}\\[2pt]
E_{R}=\psi(a)-\psi(e),\qquad &V_{R}=\psi^{\prime}(a)+\psi^{\prime}(e),\label{eq:transMomentsPRR}
\end{align}
with $a=TP+\lambda$, $c=FP+\lambda$ and $e=FN+\lambda$, the same $a$ as in \eqref{eq:respLogBF}; the three responses share the same $\psi$ and $\psi^{\prime}$, so that the computational cost hardly increases.

\textbf{Relations and correlations among the three transforms.} The three transforms belong to one family (the logit of a Beta variable) but are not, strictly speaking, the same: for $P$ and $R$ the logit is an identity rewrite of the variable of the same name, whereas $F_1=2U/(1+U)$ is a rational image of a Beta variable, so one must first return to $U=F_1/(2-F_1)$ before taking the logit, and the shift $\log 2$ that appears is the trace of the $2:1$ ratio between $F_1$ and $U$. The three are linked by
\begin{align}
\frac{1}{U}=\frac{1}{P}+\frac{1}{R}-1\quad\Longleftrightarrow\quad \operatorname{Trans}(F_1)=\log 2+\operatorname{logit}\Big(\frac{PR}{P+R-PR}\Big),\label{eq:relPRF}
\end{align}
so that $F_1=P$ and $\operatorname{Trans}(F_1)=\operatorname{Trans}(P)$ only when $P=R$; in general $F_1\le\min\{P,R\}$, hence the transform of $F_1$ cannot be written as a linear combination of the transforms of $P$ and $R$, and its variance $V=\psi^{\prime}(a)+\psi^{\prime}(b)$ is not $V_{P}+V_{R}$ either, because $b=FP+FN+2\lambda$ is a shape of ``sums of counts'' and does not live on the same level as $c$ and $e$. All three, however, share $a=TP+\lambda$: on the logit scale $\operatorname{Cov}\{\operatorname{Trans}(P),\operatorname{Trans}(R)\}=\psi^{\prime}(a)$, so that the correlation coefficient has the closed form
\begin{align}
\rho=\frac{\psi^{\prime}(a)}{\sqrt{\big(\psi^{\prime}(a)+\psi^{\prime}(c)\big)\big(\psi^{\prime}(a)+\psi^{\prime}(e)\big)}},\label{eq:rhoPR}
\end{align}
whose value is fixed by the count structure: the larger $TP$ relative to $FP$ and $FN$, the smaller $\rho$, because $\psi^{\prime}(a)$ is the smallest of the three variance components, that is, the shared numerator contributes little to the fluctuation of the logit and the noise is governed mainly by the denominator counts. This $\rho$ must be kept apart from the $\rho$ used below: the former is the \textbf{sampling correlation between $P$ and $R$ within one model}, the latter the \textbf{residual correlation across candidate models}; they share the name but not the source, and must not be mixed. This also shows why the one-dimensional treatment of $F_1$ suffices: it already compresses two correlated measures into one quantity. To judge $P$ and $R$ jointly one needs the bivariate normal with $\rho$, not two one-dimensional conclusions placed side by side.

\textbf{(2) Covariance structure and error mean square under equal correlation.} The analysis of variance presumes that the $s$ runs are independent, but the $s$ candidate models share the same batch of $m{\times}2$ BCV splits and their out-of-fold errors share the same split noise, so the $y_j$ are necessarily positively correlated. If this correlation is simplified to the constant value $\rho\ge0$ (here $\rho$ is the residual correlation \emph{across} candidate models, not the within-model sampling correlation of $P$ and $R$ in \eqref{eq:rhoPR}), that is, if on the $s$-dimensional response vector $y$ we assume
\begin{equation}\label{eq:covRho}
\operatorname{Cov}(y)=\sigma^{2}\left[(1-\rho)I_{s}+\rho J_{s}\right],\qquad J_{s}=\mathbf{1}\mathbf{1}^{\top},
\end{equation}
then the columns $F_{f}$ and $2\log BF_{f}$ given by the sum-of-squares decomposition are unchanged term by term: $\rho$ changes only the standard error of the absolute level, not the variance ratio of any comparison of factors. The reason takes one step. With $V=(1-\rho)I_{s}+\rho J_{s}$,
\[
V^{-1}=\frac{1}{1-\rho}\left[I_{s}-\frac{\rho}{1+(s-1)\rho}J_{s}\right],
\]
whose whitening operator $V^{-1/2}$ is a linear combination of $I_{s}$ and $J_{s}$ and maps any vector $m$ to $a\,m+c\,\mathbf{1}$ with a constant $c$; every model contains an intercept, so its span contains $\mathbf{1}$, and $a\,m+c\,\mathbf{1}$ stays in that span whenever $m$ does. Hence $V^{-1/2}$ is a one-to-one map of every model space onto itself, and the minimizer can only be
\begin{equation}\label{eq:ssInvRho}
RSS_{\mathcal{M}}^{\mathrm{GLS}}=\frac{1}{1-\rho}\,RSS_{\mathcal{M}}^{\mathrm{OLS}},
\end{equation}
for every model, orthogonal or not, balanced or not; the determinant of the whitening operator and the dimension carried by $\mathbf{1}^{\top}y$ are the same for all nested models and cancel as well. Both $F_{f}$ and $2\log BF_{f}$ are ratios of sums of squares, and the common factor $1/(1-\rho)$ cancels between numerator and denominator: that is the whole reason for the invariance.

Three corollaries follow. (i) \textbf{The meaning of $MS_{e}$ and the two kinds of interval.} The $\sigma^{2}$ in \eqref{eq:ssInvRho} is the marginal variance, but since the $J_{s}$ component of $V$ is fully absorbed in the residual space ($\mathbf{1}^{\top}M=0$), $E[MS_{e}]=\sigma^{2}(1-\rho)$: $MS_{e}$ estimates precisely the noise $\sigma^{2}(1-\rho)$ of any contrast, not $\sigma^{2}$ itself. Hence every quantity with $MS_{e}$ in the denominator (level differences, main effects, the $F$ test, multiple comparisons) needs no change. What needs $\rho$ is the \textbf{absolute mean of a single level}: the variance of the mean of $q$ runs is $\sigma^{2}[(1-\rho)/q+\rho]=\sigma^{2}[1+(q-1)\rho]/q$, whereas $MS_{e}/q$ gives $\sigma^{2}(1-\rho)/q$, a ratio of $(1+(q-1)\rho)/(1-\rho)$, so that intervals for absolute levels must be \textbf{widened} by $\sqrt{[1+(q-1)\rho]/(1-\rho)}$ (widened, not narrowed). (ii) \textbf{The variance of the grand mean is inflated}: $\operatorname{Var}(\bar y)=\sigma^{2}(1+(s-1)\rho)/s\equiv\sigma^{2}/n_{\mathrm{eff}}$ with $n_{\mathrm{eff}}=s/(1+(s-1)\rho)$; as $\rho\to1$, $n_{\mathrm{eff}}\to1$ and the $s$ runs degenerate, on the absolute level, to the information of a single run. The comparison of factors is untouched exactly because every main effect is an equally weighted average, in which the common component cancels. (iii) \textbf{When $\rho$ must be estimated as well}: estimating $\rho$ together with $\sigma^{2}$ adds the term $\log\det V=(s-1)\log(1-\rho)+\log(1+(s-1)\rho)$, which is common to all nested models and cancels as before, leaving only a penalty for one extra parameter; hence even when $\rho$ is estimated from the data, $2\log BF_{f}$ between nested models is unchanged term by term, and only the absolute level moves.

The conditions under which the invariance fails should also be stated. The necessary and sufficient condition is that $\mathbf{1}$ be an eigenvector of $V$: equal correlation satisfies it, and so does a block structure of equal block size with the same within-block correlation (for instance, groups of folds with a common $\rho$ inside each group). As soon as the models fluctuate unequally (heteroscedasticity), or the blocks differ in size, or $\rho$ differs from block to block, $V^{-1/2}$ no longer maps the model spaces onto themselves, $\rho$ genuinely enters the ratios, and the sums of squares in \eqref{eq:BICf} must be replaced by their $V$-inner-product counterparts, that is, by the difference of the generalized least-squares residual sums of squares of the model without and with $f$,
\[
SS_{f}^{V}=r_{r}^{\top}V^{-1}r_{r}-r_{f}^{\top}V^{-1}r_{f},
\]
with $MS_{e}^{V}$ obtained in the same way from the empty columns and the residual under the $V$-inner product.

\textbf{(3) Additivity across factors rests on the column orthogonality of the orthogonal array.} Denote the true loss of run $i$ by $\lambda_i$ and use the effect parameterization
\begin{align}
\lambda_i=\mu+\sum_{f}\tau_{f,l_f(i)},\qquad \sum_{l}\tau_{f,l}=0,\label{eq:effectpara}
\end{align}
then any two columns of $L_{18}(2*3^{7})$ are balanced in their level combinations, the design matrix satisfies that $X^{\prime}X$ is block diagonal, the estimates of the factors are uncorrelated, and each is exactly a contrast of column means: $\hat\tau_{f,l}$ equals the mean loss at that level minus the grand mean. Grouping by $t_i=1$ and $t_i=0$ and comparing the two group means after vote aggregation within each group is precisely estimating $\hat\tau_{f,1}-\hat\tau_{f,0}$, that is, \textbf{the group comparison is the main-effect estimate}. With the Zellner $g$ prior $\tau_{f,l}\sim N(0,g\sigma^{2})$, the marginal likelihood of each factor is in closed form and factorizes across factors:
\begin{align}
BF_f=(1+g)^{(q_f-1)/2}\left[1+g\left(1-R_f^{2}\right)\right]^{-n/2},\label{eq:BFf}
\end{align}
where $R_f^{2}$ is the partial coefficient of determination of factor $f$ and $n$ the number of runs entering its estimation (replications included). Only with $g=n$, $\sigma^{2}$ treated as known and the likelihood evaluated at its estimate does \eqref{eq:BFf} reduce to the $BIC$-type approximation
\begin{align}
2\log BF_f\approx \frac{SS_f}{\sigma^{2}}-(q_f-1)\log n.\label{eq:BICf}
\end{align}

This, however, is a profile quantity, not a Bayes factor: $\sigma^{2}$ is a nuisance parameter to be integrated out, and taking $\hat\sigma^{2}=MS_{e}$ as known amounts to declaring that $\sigma^{2}$ carries no error (with $df_{e}=6$ the relative standard deviation of $MS_{e}$ is about $0.58$); the smaller $df_{e}$, the more optimistic the decision, and this is the root of the disagreement between \eqref{eq:BICf} and the $F$ test at small $df_{e}$. By definition $BF$ must be integrated over $\sigma^{2}$: with $\pi(\sigma^{2})\propto\sigma^{-2}$ and conditioning on the $\chi^{2}_{df_{e}}$ distribution of $MS_{e}$, \eqref{eq:BFf} has the closed form
\begin{align}
BF_f=(1+n)^{\frac{n-d_f}{2}}\left[\frac{df_{e}+d_fF_f}{(1+n)df_{e}+d_fF_f}\right]^{\frac{n}{2}},\label{eq:BFint}
\end{align}
where $d_f=q_f-1$, $F_f=MS_f/MS_e$ and $df_{e}$ is the error degrees of freedom. Taking natural logarithms,
\begin{align}
\log BF_f=\frac{n-d_f}{2}\log(1+n)+\frac{n}{2}\log\frac{df_{e}+d_fF_f}{(1+n)df_{e}+d_fF_f},\label{eq:BFintLog}
\end{align}
with $\log$ natural throughout (the tables keep the notation $2\log BF_{f}$ of the earlier sections). Hence $\log BF_{f}$ is a strictly increasing function of $F_{f}$: a single curve maps every quantile of $F$ to a unique value of $BF$, one to one. The decision threshold therefore needs no separate scale of its own, and the $\alpha$ quantile of the $F$ test can simply be inverted,
\begin{align}
\log BF_f>\log BF_f\bigl(F_{\alpha}(d_f,df_{e})\bigr)\iff F_f>F_{\alpha}(d_f,df_{e}),\label{eq:BFtest2}
\end{align}
that is, ``$BF$ crosses its threshold'' and ``the $F$ test is significant at level $\alpha$'' are two ways of writing one decision: once $\sigma^{2}$ has been integrated out, the sampling fluctuation of $MS_{e}$ is carried along automatically, and the smaller $df_{e}$, the more expensive $F_{\alpha}$ and the higher the threshold, which is exactly the term missing from \eqref{eq:BICf}. In this paper the significance of a factor is always decided by inverting the $\alpha$ quantile of $F$ (agreeing cell by cell with the $F$ test), and evidence grades are used only to express strength between levels of the same factor and in the pairwise comparisons between models; see the worked example of Sect. 8.

It should be stressed that what is additive across factors is the \textbf{logarithm} of the Bayes factor, not $BF$ itself: under column orthogonality and a factorizable prior, \eqref{eq:BFf} multiplies, and taking logarithms turns the product into a sum, which is isomorphic to the additivity of sums of squares as quadratic forms on the log scale. Both $SS_{f}/\sigma^{2}$ and the dimension penalty enter $BF$ only through $F_{f}$.

\textbf{(4) Additivity across blocks: the log marginal likelihood decomposes exactly by block.} Suppose that the validation set is divided into $K$ blocks, that observation unit $i$ lies in block $k$, that $y_i$ is the response of unit $i$, and that $p_{\vartheta}(y_i)$ is the probability (discrete response) or density (continuous response) assigned to $y_i$ by the model with parameter $\vartheta$ (model parameters and hyperparameters together). Replace the response by the blockwise sum of negative log-likelihoods,
\begin{align}
L(\vartheta)=\sum_{k=1}^{K}L_k(\vartheta),\qquad L_k(\vartheta)=-\sum_{i\in \text{block}\,k}\log p_{\vartheta}(y_i),\label{eq:blockloss}
\end{align}
where $L_k$ is the negative log-likelihood of block $k$ (the block loss) and $L$ that of the whole sample; both are sums over blocks, so $L$ is exactly additive across blocks. For the task of Sect. 8 the unit is a token position, $y_i$ the gold argument role at that position, $p_{\vartheta}(y_i)$ the probability of the corresponding class in the model output, and $L_k$ the token-level negative log-likelihood of that sentence. With $p$ the true distribution, $E[-\log p_{\vartheta}(y)]=H(p)+KL(p\|p_{\vartheta})$, so block additivity is the chain-rule decomposition of the KL divergence and agrees with the $KL_s$ of Theorem \ref{thm:KL}; if $p_{\vartheta}$ is a density, however, $\log p_{\vartheta}(y_i)$ may be positive or negative and $L$ need not be non-negative, in which case the meaning of the loss is carried by the paired differences and by the difference of Bayes ratios, and additivity is unaffected.

When the blocks are conditionally independent and the prior factorizes over blocks,
\begin{align}
\log m(D)=\sum_{k=1}^{K}\log m_k,\label{eq:blockML}
\end{align}
where a binomial block (with $c_k$ correct and $w_k$ wrong, and a $Beta(a,b)$ prior) has the closed-form marginal likelihood $m_k=B(c_k+a,\,w_k+b)/B(a,b)$, and a multinomial block takes the same form under a Dirichlet prior.

\textbf{(5) The remainder of the decomposition is the lack-of-fit term.} Define the additivity residual
\begin{align}
\Delta\equiv \log BF_{\mathrm{joint}}-\sum_{f}\log BF_f,\label{eq:Delta}
\end{align}
where $BF_{\mathrm{joint}}$ is the joint Bayes factor with all factors entered at once. Under column orthogonality, a factorizable prior, independent blocks and no interactions, $\Delta=0$ holds exactly; in general $\Delta$ consists of an interaction part and an error-correlation part, and it plays the same role as the residual sum of squares $SS_{e}$ of the classical decomposition, so that it can be graded on the log scale by the $1$, $3$, $20$ and $150$ multiples of $e(\nu)$ as a lack-of-fit diagnostic. The orthogonal array itself has no replicate runs and pure error cannot be separated; the 100 repetitions of the $m\times 2$ BCV in Sect. 8, however, serve precisely as the replicates of ``pure error'', which splits $\Delta$ into an interaction part and a pure-error part, isomorphic to the classical lack-of-fit test (the ratio of the lack-of-fit mean square to the pure-error mean square).

\textbf{(6) Where the correlation sits in the contrasts.} If the $q$ runs have the common error variance $\sigma^{2}$, the within-group correlation coefficient $\rho_w$ and the cross-group coefficient $\rho_b$, then the variance of the difference of two group means is
\begin{align}
\mathrm{var}\left(\bar y_{\mathcal{A}}-\bar y_{\mathcal{B}}\right)=\frac{2\sigma^{2}}{q}\left[1+(q-1)\rho_w-q\rho_b\right].\label{eq:vardiff}
\end{align}
If the runs are exchangeable ($\rho_w=\rho_b=\rho$) the bracket reduces to $1-\rho$: the correlation cancels in the difference and the contrast is actually the more precise, which is the basis for testing with paired differences rather than with a sum of independent variances, and which shares its mechanism with $\omega=1/\rho_2$ of Sect. 6.1 (vote aggregation shrinks the variance by the factor $\omega$). If $\rho_w>\rho_b$, that is, if models under the same level are closer to each other and the cross-level difference is genuine, the bracket exceeds $1$, the additivity model cannot absorb this part in its residual, and all of it falls into $\Delta$ of \eqref{eq:Delta}. One may therefore say: exchangeable correlation only changes the effective sample size (carried by $m_e$, $\omega$ and $e(\nu)$), and only block-structural correlation produces lack of fit.

\textbf{(7) The correspondence and its price.} Table \ref{tab:anovaBF} collects the correspondence between the classical analysis of variance and the Bayesian test of this paper; the expressions are given item by item in its third column and are not repeated here.

\begin{table}[!htbp]
    \centering
    \small
    \caption{Correspondence between the classical analysis of variance and the table of Bayes factors $BF$.}
    \label{tab:anovaBF}
    \begin{tabular*}{\textwidth}{@{\extracolsep{\fill}}>{\raggedright\arraybackslash}p{2.8cm}>{\raggedright\arraybackslash}p{3.7cm}>{\raggedright\arraybackslash}p{7.4cm}@{}}
    \toprule
     Classical ANOVA & Bayesian test of this paper & Expression (plain text) \\
    \midrule
     Sum of squares of the effect $SS_f$ & main term of the log $BF$ of factor $f$ & $SS_f/\sigma^{2}$ \\
     Error mean square $MS_e$ & sum of the estimation variances of two models & $\mathrm{var}(\nu^{\mathcal{A}})+\mathrm{var}(\nu^{\mathcal{B}})$ \\
     $F$ statistic & signal-to-noise ratio (lower bound of $BF$) & $SNR^{2}(\Delta\nu)=\Delta\nu^{2}/[\mathrm{var}(\nu^{\mathcal{A}})+\mathrm{var}(\nu^{\mathcal{B}})]$, $BF\geq SNR^{2}$ \\
     Significance level $\alpha$ & thresholds of the evidence grades & $BF_e\,e(\nu)$, $BF_e=3,\,20,\,150$ \\
     Multiple-comparison correction & inflation factor of the threshold & $\gamma BF_e\,e(\nu)$, $\gamma=L+(L-1)/BF_e$ \\
     Residual sum of squares $SS_e$ & additivity residual (lack-of-fit) & $\Delta=\log BF_{\mathrm{joint}}-\sum_{f}\log BF_f$, $SS_e=SS_T-\sum_{f}SS_f$ \\
     Pure error & split error of the repeated runs & $m\times 2$ BCV repeated 100 times, $e(\nu)$ \\
     Orthogonality of the design & column orthogonality and factorizable prior & $X^{\prime}X$ block diagonal \\
    \bottomrule
    \end{tabular*}
    \par\smallskip
    {\footnotesize Note: the left column lists the classical quantities under a normal response and quadratic loss, the middle column the corresponding quantities in the framework of this paper; $\Delta$ vanishes exactly under column orthogonality, a factorizable prior, independent blocks and no interactions, and can therefore be used as a lack-of-fit diagnostic.}
\end{table}

\textbf{(8) Ranking the importance of features and hyperparameters.} Once the decomposition is done, importance can be ranked on two scales, whose meanings differ and which are best reported together. First, rank by the share of effect $R_{f}^{2}=SS_{f}/SS_{T}$: this is a purely geometric quantity, unaffected by $\rho$ and by any threshold, which answers directly ``which factor explains most of the variation of the response'', and from whose level means one reads ``which level is the best''. Second, rank by the strength of evidence $2\log BF_{f}$: this is graded by the $Kass$--$Raftery$ thresholds $2\log(BF_{e}\,e(\nu))$ and answers ``for which factors can the effect be judged genuinely present''. When the two disagree, read magnitude from $R_{f}^{2}$ and evidence from $2\log BF_{f}$: a factor ranked high by $R_{f}^{2}$ that fails the weakest threshold only shows that it cannot be resolved in a saturated design with very small $df_{e}$, not that it has no effect; conversely, a factor whose $2\log BF_{f}$ crosses the strong threshold while $R_{f}^{2}$ is small has a concentrated effect that the error mean square presses firm.

The ranking must also report its sensitivity to the response. The same factor can have different $R_{f}^{2}$ and $2\log BF_{f}$ for $P$, $R$ and $F_1$: if the orderings of the three responses agree and the same factor crosses the thresholds under all three, the factor may be judged \textbf{robust}; if a factor moves a long way between responses, its mechanism (whether it acts mainly on precision or on recall) should be invoked in the explanation, and the conclusion of a single response should not be taken alone. Both layers (magnitude and strength of evidence) rest on $MS_{e}$ and the degrees of freedom, hence neither involves $\rho$; $\rho$ enters only the interval that says how accurate the absolute value of a level is, widened by the multiple of (2).

\textbf{(9) Multiple comparisons among the levels of a significant feature.} The decomposition and the ranking answer only ``which factor is important'', not ``which levels differ from each other''; the latter is the multiple comparison of pairwise differences of means. A natural question is whether, since (2) has shown that the responses are correlated with $\rho$, $\rho$ must be estimated before comparing. The answer is no. From (2) it follows directly that any contrast has variance $\sigma^{2}(1-\rho)c^{\prime}(X^{\prime}X)^{-1}c$, while $MS_{e}$ estimates precisely $\sigma^{2}(1-\rho)$; both carry the factor $1-\rho$, hence
\begin{equation}\label{eq:tRhoFree}
t=\frac{c^{\prime}\hat\beta}{\sqrt{MS_{e}\,c^{\prime}(X^{\prime}X)^{-1}c}}
\end{equation}
is identical term by term with the $OLS$ form at $\rho=0$, and follows exactly a $t_{df_{e}}$ distribution. For the contrast of two levels, $c^{\prime}\hat\beta=\bar y_{i}-\bar y_{j}=\Delta$, and with $q$ runs per level $c^{\prime}(X^{\prime}X)^{-1}c=2/q$, so that \eqref{eq:tRhoFree} becomes $t=|\Delta|/\sqrt{2MS_{e}/q}$; the corresponding contrast sum of squares is $SS_{c}=q\Delta^{2}/2$ with $F=t^{2}=SS_{c}/MS_{e}$, and its one-degree-of-freedom Bayes factor follows from \eqref{eq:BFint} ($d_f=1$, $n$ the number of runs, $df_{e}$ the error degrees of freedom), $\log BF_{c}=\frac{n-1}{2}\log(1+n)+\frac{n}{2}\log\frac{df_{e}+F_{c}}{(1+n)df_{e}+F_{c}}$ with $F_{c}=q\Delta^{2}/(2MS_{e})$; its threshold is obtained by inverting $F_{\alpha}(1,df_{e})$ in \eqref{eq:BFtest2}, so that it is the same decision as the $t$ test of the single contrast. One pair of levels can therefore be reported under three criteria: the least significant difference ($LSD$) $t$ test, which controls the significance of a single hypothesis; the Bonferroni correction, which multiplies the $p$-value by the number of comparisons within the factor and controls significance at the level of the factor; and the Tukey simultaneous interval
\[
|\Delta|>q_{\alpha}(k,\,df_{e})\sqrt{\frac{2MS_{e}}{q}},
\]
where $k$ is the number of levels of the factor and $q_{\alpha}(k,df_{e})$ the upper $\alpha$ quantile of the studentized range ($q_{\alpha}(2,df_{e})/\sqrt{2}=t_{1-\alpha/2,df_{e}}$ for $k=2$, equivalent to the $t$ test). The exactness of Tukey is likewise unaffected by $\rho$: the common component cancels in the difference of two levels, the correlation structure of the joint distribution of the differences is the same as in the independent case, and $MS_{e}$ is independent of the differences (the whitened residual is orthogonal to the estimates), so the studentized range distribution is unchanged.

The three criteria are stringent in different directions and should be reported together rather than substituted for one another. $LSD$ and Bonferroni control the significance of a single hypothesis and of the factor; Tukey controls the family-wise error rate of any misjudgement among the $k(k-1)/2$ comparisons of that factor, at the price of very wide intervals when $df_{e}$ is small; $2\log BF_{c}$ is the same decision as the $t$ test of the single contrast (its threshold inverted from $F_{\alpha}(1,df_{e})$), and measures the strength of evidence for a single hypothesis, whereas if it is reported by evidence grades the threshold is $BF_{e}e(\nu)$ of Sect. 6, which carries the correction for split error. The correction factor $\gamma=L+(L-1)/BF_{e}$ of Sect. 6 is the realization of the same family-wise error rate on the Bayes-factor thresholds (the threshold being $\gamma BF_{e}\,e(\nu)$) and is an equivalent way of correcting as the Tukey interval, so one may choose either or report both. It is therefore sensible to settle ``which level to take'' by the Tukey simultaneous interval and ``whether there is evidence'' by $2\log BF_{c}$.

\subsection{Vote-aggregated models built on the Bayesian tests}

This subsection shows experimentally that vote aggregation under the block-regularized $m{\times}2$ BCV can be carried out not only within a single candidate model (the same features and hyperparameters) but also over several models that the Bayesian tests judge to be not significantly different; this is called \textbf{model selection by incremental vote aggregation}. Specifically:

Let $\mathcal{M}=\{h_1,h_2,\dots,h_s\}$ be the set of candidate models, ranked under $m{\times}2$ BCV by the vote-aggregated estimate of the measure $\nu$, and let the ranked result again be written $\mathcal{M}=\{h_1,h_2,\dots,h_s\}$. The best model $h_1$ is then compared one by one with the other models $\{h_2,\dots,h_s\}$ by the Bayesian test of the previous subsection, and the models not significantly different from $h_1$ are denoted $\{h_1,h_2,\dots,h_t\}$, where $t$ is determined by the test results. Note that "not significantly different" in pairwise comparisons is not transitive: $h_1$ being not significantly different from both $h_2$ and $h_3$ does not imply that $h_2$ and $h_3$ are not significantly different. The set $\{h_1,h_2,\dots,h_t\}$ is thus obtained from pairwise comparisons with $h_1$ as the reference; we denote it $\mathcal{M}^*$, consistently with the notation of Table~\ref{tab:framework}.

The $2m\times t$ sub-models obtained by training $\mathcal{M}^*=\{h_1,h_2,\dots,h_t\}$ under $m{\times}2$ BCV are aggregated by equal-weight voting: with $\nu$ as the evaluation measure, the votes of the $2mt$ sub-models are aggregated to give an estimate of $\nu$ denoted $\hat\nu(h_1,h_2,\dots,h_t)$, where each candidate model contributes $2m$ votes and each prediction point receives $mt$ votes, consistent with the definition of $m$ votes per prediction point in Section~6.

In practice, the incremental vote aggregation is recommended. Let $\mathcal{M}_j=\{h_1,h_2,\dots,h_j\}$, $j=1,2,\dots,s$; build incrementally
\begin{align}
\{h_1\},\ \{h_1,h_2\},\ \dots,\ \{h_1,h_2,\dots,h_s\},
\end{align}
obtain the corresponding vote-aggregated estimates
\begin{align}
\hat\nu(\mathcal{M}_1),\ \hat\nu(\mathcal{M}_2),\ \dots,\ \hat\nu(\mathcal{M}_s),
\end{align}
and finally take the largest $\hat\nu(\cdot)$; for $j=t$, $\hat\nu(\mathcal{M}_t)$ is the $\hat\nu(h_1,h_2,\dots,h_t)$ of the preceding paragraph.

The two steps play different roles: $\mathcal{M}^*$ is given by the Bayesian tests and identifies the models that are statistically indistinguishable from the best model $h_1$, whereas the incremental aggregation settles how many models should be aggregated, since $\hat\nu$ does not increase monotonically with the number of aggregated models (for instance, in Section~8 the vote-aggregated estimate of $\{h_3,h_{10}\}$ is higher than that of $\{h_3,h_{10},h_5\}$), so that the estimates must be computed one by one from few to many and the largest taken.

The detailed algorithm is as follows.

\begin{algorithm}[htbp]
\renewcommand{\algorithmicrequire}{\textbf{Input:}}
\renewcommand{\algorithmicensure}{\textbf{Output:}}
\caption{Algorithm for the incremental vote-aggregation model.}\label{alg:agg}
\begin{algorithmic}[1]
\REQUIRE Corpus $D_n$; a predetermined $m{\times}2$ BCV scheme; an evaluation measure $\nu$; the set of candidate models $\mathcal{M}=\{h_1,h_2,\dots,h_s\}$, the threshold $BF_e$ and the threshold-adjustment coefficient $e(\nu)$.
\ENSURE The optimal vote-aggregated model $h^*$ and the vote-aggregated estimate $\hat\nu(h^*)$ of the measure $\nu$.
\STATE On the corpus $D_n$ and under the $m{\times}2$ BCV, train and validate each model of $\mathcal{M}=\{h_1,h_2,\dots,h_s\}$ to obtain $2m$ sub-models, and vote-aggregate the $2m$ sub-models to obtain the estimates $\hat\nu(h_i)$, $i=1,2,\dots,s$ of the measure $\nu$; sort them in decreasing order of $\hat\nu(h_i)$ and let the sorted models again be denoted $h_i$, $i=1,2,\dots,s$.
\STATE With $h_1$ as reference, compute for $j=2,3,\dots,s$ the Bayes factor between $h_1$ and $h_j$ from $Pr(H_0)$ of \eqref{eq:PrH0} one by one and decide with the threshold $BF_e\cdot e(\nu)$ (enlarging the threshold by the method of Section~\ref{sec:multicomp} if the multiplicity of the $s-1$ comparisons is to be controlled); let $\mathcal{M}^*=\{h_1,h_2,\dots,h_t\}$ be the set of models not significantly different from $h_1$.
\STATE Using incremental vote aggregation, for $j=1,2,\dots,s$ aggregate the votes of the $2mj$ sub-models of the first $j$ models ($\mathcal{M}_j=\{h_1,h_2,\dots,h_j\}$) to obtain $\hat\nu(\mathcal{M}_j)$.
\STATE Select the largest $\hat\nu(\cdot)$ among the incremental vote-aggregated models and let $h^*$ be the corresponding model.
\STATE Output the optimal vote-aggregated model $h^*$ and $\hat\nu(h^*)$.
\end{algorithmic}
\end{algorithm}

\subsection{Computational complexity of constructing a vote-aggregated model}

Let $q$ be the computational complexity of training one sub-model in $m{\times}2$ BCV; then the $s$ candidate models require $2ms$ sub-models, the training stage has complexity $2msq$, and the $2ms$ sub-models must be stored.

Vote aggregation itself involves no retraining: under $m{\times}2$ BCV each prediction point is predicted out-of-fold by exactly one sub-model of each split, so the $t$ aggregated models together cast $mt$ votes, and for each point to be predicted these $mt$ predictions must be collected and voted on. Letting $\tilde q$ be the complexity of a single prediction by a sub-model ($\tilde q\ll q$), the complexity of predicting the whole test set ($n'$ points) by aggregation is $O(mtn'\tilde q)$; deciding whether $h_1$ differs significantly from the remaining models requires $s-1$ Bayesian tests, each involving only confusion-matrix operations of constant size, with complexity $O(s)$. Since $mt\tilde q\ll 2msq$, the cost of aggregation and testing is negligible relative to the training stage.

If $m{\times}2$ BCV is generalized to $m{\times}k$ BCV, the training cost becomes $mkq$ and the storage $msk$, whereas the complexity of aggregation and testing remains $O(mtn'\tilde q)$ and $O(s)$; that is, the number of folds $k$ affects only the training and storage cost, not the cost of aggregation and testing.

\section{A worked example of Bayesian inference in text-data modeling}

This section takes the semantic role labelling (SRL) task on the English FrameNet 1.7 corpus as an example and presents the complete modeling pipeline of the Bayesian inference framework described above.

The experiments take the results of Ce Zheng et al. (2022) as the baseline model, and evaluate models and select hyperparameters by $m{\times}2$ BCV on the same corpus in order to obtain a better model; specifically, BERT with fine-tuning is used.

\textbf{(1) The FrameNet 1.7 data set and the configuration of the baseline model.}

\begin{table}[!htbp]
\centering
\small
\caption{Number of frames, roles (FEs) and example sentences in FrameNet 1.5 and 1.7, with the FE distribution over the training, development and test sets.}
\label{tab:FNdata}
\begin{tabular}{cccccccc}
\toprule
Corpus & Frames & Roles \#FE & Sentences & Train \#FE & Dev \#FE & Test \#FE \\
\midrule
FrameNet 1.5 & 1019 & 9834 & 143{,}952 & 17{,}143 & 2333 & 4458 \\
FrameNet 1.7 & 1221 & 11{,}428 & 192{,}461 & 19{,}875 & 2309 & 6722 \\
\bottomrule
\end{tabular}
\end{table}

\begin{table}[!htbp]
\centering
\small
\caption{Hyperparameter configuration of the state-of-the-art (SOTA) model.}
\label{tab:SOTA}
\begin{tabular}{cc}
\toprule
Hyperparameter & Value \\
\midrule
bert version & bert-base-uncased \\
batch size & 16, \textbf{32} \\
learning rate (train only) & 1e-5, \textbf{5e-5} \\
learning rate (pretrain) & 1e-5 \\
learning rate (fine-tune) & \textbf{1e-5}, 5e-5 \\
lr scheduler & Linear decay \\
warm-up ratio & 0.1 \\
optimizer & BertAdam \\
epoch num (train only) & 15, \textbf{20}, 25 \\
epoch num (pretrain) & 5, \textbf{10} \\
epoch num (fine-tune) & 10, \textbf{20} \\
\bottomrule
\end{tabular}
\end{table}

Table~\ref{tab:FNdata} lists the English FrameNet corpora currently available and the corpus splits used in the literature. Under the splits of Table~\ref{tab:FNdata} and the configuration of Table~\ref{tab:SOTA}, the best model obtained by BERT pretraining plus fine-tuning has the hyperparameters shown in bold; this bold configuration is the current SOTA model for English SRL and is denoted the AGED model. The two additional features are TC (whether the target-word vector is concatenated) and TW (the attention weight of the target word); both have been used in experiments on Chinese frame semantic role labelling \citep{cao2023bilstm} and are therefore included here.

This SOTA model is taken as the baseline; the $m{\times}2$ BCV modeling of this paper is used to select the best hyperparameter configuration, and its superiority over the baseline is demonstrated in terms of reproducibility, feature importance and evaluation on the test set.

\begin{table}[!htbp]
\centering
\small
\caption{Hyperparameter configurations of the $m{\times}2$ BCV modeling.}
\label{tab:mx2hy}
\begin{tabular}{cccccc}
\toprule
Feature & Hyperparameter & Baseline & $m{\times}2$ BCV \\
\midrule
 & bert version & bert-base-uncased & \\
BS & batch size & \textbf{32} & 16, 32, 64 \\
LR & learning rate (train only) & \textbf{5e-5} & 2e-5, 3e-5, 5e-5 \\
 & learning rate (pretrain) & 1e-5 & \\
 & learning rate (fine-tune) & 1e-5 & \\
 & lr scheduler & Linear decay & \\
WUR & warm-up ratio & \textbf{0.1} & 0, 0.1, 0.2 \\
 & optimizer & BertAdam & \\
ES & epoch num (train only) & \textbf{20} & 15, 20, 25 \\
 & epoch num (pretrain) & 10 & \\
 & epoch num (fine-tune) & 20 & \\
TC & concatenate target-word vector & null & 0 (no), 1 (yes) \\
TW & attention weight of target word & null & 1, 2, 3 \\
\bottomrule
\end{tabular}
\end{table}

In Table~\ref{tab:mx2hy}, blank hyperparameters in the $m{\times}2$ BCV column keep the setting of the baseline model. With all possible settings of the new hyperparameters, $3^5\times2=486$ configurations are required. As this is a large number of candidate models, the orthogonal array $L_{18}(2*3^7)$ of statistical experimental design is used to reduce it, that is, the 18 configurations listed in the array replace the 486 configurations; see Table~\ref{tab:Hyper}. The configuration $h_5$ corresponds to the hyperparameters of the baseline AGED model.

\begin{table}[!htbp]
\centering
\small
\caption{Hyperparameter configurations of the $m{\times}2$ BCV model given by the $L_{18}(2*3^7)$ array.}
\label{tab:Hyper}
\begin{tabular}{ccccccccc}
\toprule
Candidate & TC & BS & WUR & ES & LR & TW & -- & -- \\
\midrule
$h_1$  & 0 & 16 & 0   & 15 & 2e-5 & 3 & 1 & 1 \\
$h_2$  & 0 & 16 & 0.1 & 20 & 3e-5 & 2 & 2 & 2 \\
$h_3$  & 0 & 16 & 0.2 & 25 & 5e-5 & 1 & 3 & 3 \\
$h_4$  & 0 & 32 & 0   & 15 & 3e-5 & 2 & 3 & 3 \\
$h_5$ (SOTA) & 0 & 32 & 0.1 & 20 & 5e-5 & 1 & 1 & 1 \\
$h_6$  & 0 & 32 & 0.2 & 25 & 2e-5 & 3 & 2 & 2 \\
$h_7$  & 0 & 64 & 0   & 20 & 2e-5 & 1 & 2 & 3 \\
$h_8$  & 0 & 64 & 0.1 & 25 & 3e-5 & 3 & 3 & 1 \\
$h_9$  & 0 & 64 & 0.2 & 15 & 5e-5 & 2 & 1 & 2 \\
$h_{10}$ & 1 & 16 & 0   & 25 & 5e-5 & 2 & 2 & 1 \\
$h_{11}$ & 1 & 16 & 0.1 & 15 & 2e-5 & 1 & 3 & 2 \\
$h_{12}$ & 1 & 16 & 0.2 & 20 & 3e-5 & 3 & 1 & 3 \\
$h_{13}$ & 1 & 32 & 0   & 20 & 5e-5 & 3 & 3 & 2 \\
$h_{14}$ & 1 & 32 & 0.1 & 25 & 2e-5 & 2 & 1 & 3 \\
$h_{15}$ & 1 & 32 & 0.2 & 15 & 3e-5 & 1 & 2 & 1 \\
$h_{16}$ & 1 & 64 & 0   & 25 & 3e-5 & 1 & 1 & 2 \\
$h_{17}$ & 1 & 64 & 0.1 & 15 & 5e-5 & 3 & 2 & 3 \\
$h_{18}$ & 1 & 64 & 0.2 & 20 & 2e-5 & 2 & 3 & 1 \\
\bottomrule
\end{tabular}
\end{table}

Among these 18 candidate models, the best model under the vote-aggregated estimate of $F_1$ in $m{\times}2$ BCV is $h_3$, as detailed below.

Consider first the minimum sample size $n$ required by the distributional-consistency condition analysed above: a random $5{:}5$ split of the FrameNet 1.7 training set has a sufficient sample size, whereas the approximately $8{:}1$ split used by Ce Zheng et al. (2022) cannot satisfy the distributional-consistency requirement.

\textbf{(2) Construction of the $m{\times}2$ BCV.} 100 splits of the FrameNet 1.7 corpus satisfying the regularization condition $\phi_0$ were generated first, and the first 60 of them were then selected by the regularization condition $\phi_1$.

\textbf{(3) Bayesian test of model significance and determination of $m$.} On the 60 splits selected above, the simple-average and the vote-aggregated estimates of $F_1$ under $m{\times}2$ BCV are compared in order to test whether the sub-models learned under $m{\times}2$ BCV are effective, that is, not merely random predictors. The hyperparameters are essentially those of AGED, except that the warm-up ratio is changed from 0.1 to 0; see Table~\ref{tab:modelsig}.

From \eqref{eq:eF1} computed on the splits selected in this subsection, $e(F_1)\approx1.68$ (this value is estimated from the splits of the single AGED configuration of this subsection and belongs to a different batch from the median $1.98$ of the 18 candidate models of Sect. 8, the two not being interchangeable), and with $BF_e=3,20,150$:

\begin{table}[!htbp]
\centering
\small
\caption{Bayesian test of model significance.}
\label{tab:modelsig}
\begin{tabular}{cccccccccc}
\toprule
$m$ & avg.\ $P$ & avg.\ $R$ & avg.\ $F_1$ & vote $P$ & vote $R$ & vote $F_1$ & $BF$ of $F_1$ & $BF_e e(F_1)$ & Significance \\
\midrule
3  & 0.7674 & 0.7410 & 0.7539 & 0.7846 & 0.7513 & 0.7676 & $>300$ & $BF_e\cdot1.68$ & Very strong \\
7  & 0.7680 & 0.7401 & 0.7538 & 0.7993 & 0.7597 & 0.7790 & $>300$ & $BF_e\cdot1.68$ & Very strong \\
15 & 0.7676 & 0.7400 & 0.7535 & 0.8028 & 0.7624 & 0.7821 & $>300$ & $BF_e\cdot1.68$ & Very strong \\
\bottomrule
\end{tabular}
\end{table}

\begin{table}[!htbp]
\centering
\small
\caption{Bayesian test of the difference between the vote-aggregated $F_1$ estimates of adjacent $m$.}
\label{tab:Fm}
\begin{tabular}{ccccccc}
\toprule
$m$ & vote $P$ & vote $R$ & vote $F_1$ & $BF$ of $F_1(m)>F_1(m^-)$ & $BF_e e(F_1)$ & Significance \\
\midrule
3  & 0.7846 & 0.7513 & 0.7676 & --- & --- & --- \\
5  & 0.7946 & 0.7569 & 0.7753 & 481.16 & $(BF_e=150)\cdot1.68$ & Very strong \\
7  & 0.7993 & 0.7597 & 0.7790 & 10.777 & $(BF_e=3)\cdot1.68$ & Positive \\
9  & 0.7990 & 0.7595 & 0.7787 & 0.8632 & $(BF_e=1)\cdot1.68$ & No difference \\
11 & 0.8008 & 0.7614 & 0.7806 & 3.1537 & $(BF_e=1)\cdot1.68$ & Bare mention \\
13 & 0.8020 & 0.7622 & 0.7816 & 1.8517 & $(BF_e=1)\cdot1.68$ & Bare mention \\
15 & 0.8028 & 0.7624 & 0.7821 & 1.3419 & $(BF_e=1)\cdot1.68$ & No difference \\
17 & 0.8030 & 0.7634 & 0.7827 & 1.4720 & $(BF_e=1)\cdot1.68$ & No difference \\
19 & 0.8033 & 0.7633 & 0.7828 & 1.0626 & $(BF_e=1)\cdot1.68$ & No difference \\
\bottomrule
\end{tabular}
\par\smallskip
{\footnotesize \footnotesize \textbf{Conclusion:} from $m=15$ on, the increment of $F_1$ over the preceding $m$ is ``no difference'' three times in a row, hence $m=15$.}

\end{table}

\begin{figure}[!htbp]
\centering
\includegraphics[width=0.72\textwidth]{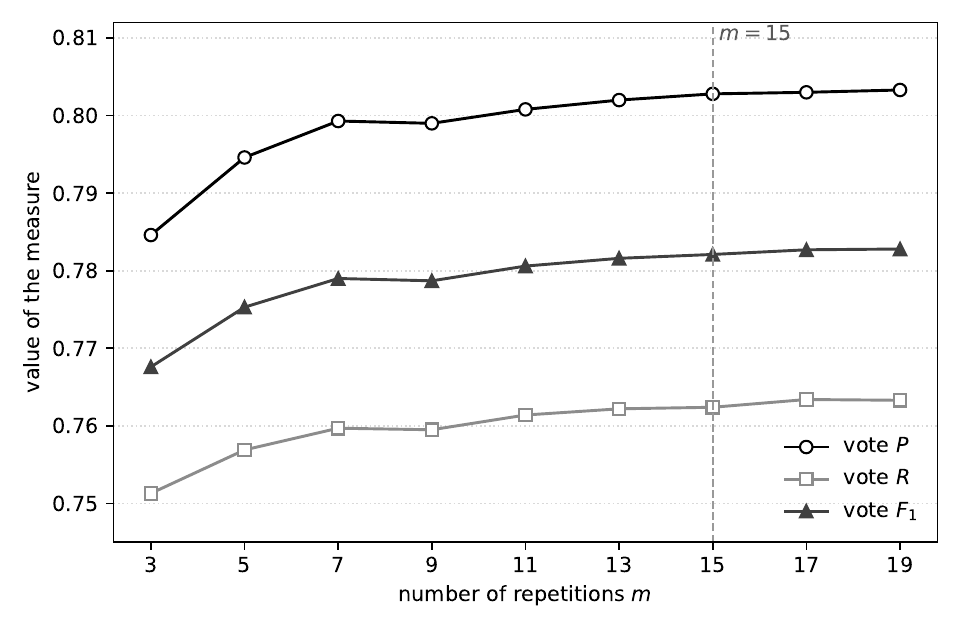}
\caption{Trend of the vote-aggregated estimates $P_m$, $R_m$ and $F_{1,m}$ as $m$ increases (the dashed line marks $m=15$).}
\label{fig:mF1}
\end{figure}

\textbf{Note on the evidence grades in the tables of this section.} $BF_e$ is not a threshold chosen arbitrarily row by row but a scale of evidence: comparing $BF$ with $1$, $3$, $20$ and $150$ times $e(\nu)$ (or $\gamma e(\nu)$ for pairwise comparisons among $L$ levels) reports, respectively, no difference, bare mention, positive, strong and very strong evidence; this is exactly the grading of \citet{Kass1995} used in Section~6, and it describes the strength of evidence only and does not change the decision of significance. The tables of this section therefore carry no column of decision thresholds: the decision itself is always made by the criterion of this paper, that is, by inverting the $\alpha$ quantile of the $F$ test through \eqref{eq:BFtest2} after $\sigma^{2}$ has been integrated out of the Bayes factor, so that ``crossing the decision threshold'' and ``significant in the $F$ test'' agree cell by cell; each value is followed only by the evidence grade of the row, which the reader can check against the dividing lines of Table~\ref{tab:BayesFactors} (adjusted by $e(\nu)$ as in Table~\ref{tab:BayesFactorsTune}). The relation between the family-wise criteria ($Tukey$ simultaneous interval, $Bonferroni$) and the criteria of this paper is explained in the text of items (4) and (6) rather than listed in the tables. Two conventions must be kept apart in reading them: $e(\nu)$ itself is the threshold that grades ``no difference'', and the decision threshold is the one inverted from $F_{\alpha}$, the two coinciding only when the evidence grade happens to be set at the $e(\nu)$ level.

The significance results of Table~\ref{tab:modelsig} show that the model learned under $m{\times}2$ BCV is already significant at $m=3$, that is, it is not a random predictor; the performance of the vote-aggregated model under $m{\times}2$ BCV therefore increases with $m$. Table~\ref{tab:Fm} shows that the increment of the vote-aggregated $F_1$ estimate is ``no difference'' three times in a row, and Figure~\ref{fig:mF1} shows that $P_m,R_m,F_{1,m}$ all increase with $m$ but level off for $m\ge15$; $m=15$ is therefore chosen for all 18 candidate models.

\textbf{(4) Model selection.} The vote-aggregated estimates of the 18 candidate models under $m{\times}2$ BCV are given in Table~\ref{tab:18models}; the best model is $h_3$, followed by $h_{10}$, and the AGED model of the literature ($h_5$) ranks only third. The best model $h_3$ differs significantly from the baseline $h_5$ under the Bayesian test, as Table~\ref{tab:h3h5} shows.

\begin{table}[!htbp]
\centering
\small
\caption{Vote-aggregated estimates of $P$, $R$ and $F_1$ for the 18 candidate models under $15{\times}2$ BCV.}
\label{tab:18models}
\begin{tabular}{cccccc}
\toprule
Candidate & $P$ & $R$ & $F_1$ & $F_1$ ($19{\times}2$) & Rank \\
\midrule
$h_1$    & 0.78445 & 0.73644 & 0.75969 & 0.76102 & 10 \\
$h_2$    & 0.79965 & 0.75302 & 0.77564 & 0.77705 & 4 \\
$\boldsymbol{h_3}$ & \textbf{0.81390} & \textbf{0.76553} & \textbf{0.78898} & \textbf{0.79040} & 1 \\
$h_4$    & 0.78990 & 0.74886 & 0.76883 & 0.76960 & 6 \\
$h_5$ (AGED) & 0.79982 & 0.75964 & 0.77921 & 0.77884 & 3 \\
$h_6$    & 0.77039 & 0.72569 & 0.74737 & 0.74933 & 13 \\
$h_7$    & 0.77828 & 0.74811 & 0.76290 & 0.76344 & 9 \\
$h_8$    & 0.75571 & 0.70603 & 0.73003 & 0.73062 & 16 \\
$h_9$    & 0.76313 & 0.72248 & 0.74225 & 0.74348 & 15 \\
$h_{10}$ & 0.81287 & 0.76288 & 0.78708 & 0.78741 & 2 \\
$h_{11}$ & 0.77993 & 0.74702 & 0.76312 & 0.76417 & 8 \\
$h_{12}$ & 0.78437 & 0.73560 & 0.75920 & 0.76002 & 11 \\
$h_{13}$ & 0.79459 & 0.74202 & 0.76741 & 0.76728 & 7 \\
$h_{14}$ & 0.76672 & 0.72961 & 0.74770 & 0.74934 & 12 \\
$h_{15}$ & 0.76432 & 0.72945 & 0.74648 & 0.74682 & 14 \\
$h_{16}$ & 0.79066 & 0.75458 & 0.77220 & 0.77398 & 5 \\
$h_{17}$ & 0.69996 & 0.62795 & 0.66200 & 0.66263 & 17 \\
$h_{18}$ & 0.67543 & 0.58500 & 0.62697 & 0.62796 & 18 \\
\bottomrule
\end{tabular}
\par\smallskip
{\footnotesize \footnotesize Note: the column $F_1$ ($19{\times}2$) gives the vote-aggregated estimate when the number of splits is raised to 19, as a reference for stability; ``Rank'' is the rank in decreasing order of $F_1$.}

\end{table}

\textbf{Determination of the thresholds $e(P),e(R),e(F_1)$.} The threshold for the error induced by the $15{\times}2$ BCV splitting is computed by \eqref{eq:eF1} for each model, and the median over the 18 candidate models gives $e(P)\approx2.17$, $e(R)\approx2.12$ and $e(F_1)\approx1.98$ (the ratios actually computed being $2.1741$, $2.1176$ and $1.9812$), with $BF_e=3,20,150$. These three are computed from the same batch of hold-outs as the responses of Tables~\ref{tab:18models} and \ref{tab:anovaExample} and are not mixed with that of any other batch, so that the four dividing lines $e$, $3e$, $20e$ and $150e$ entering the evidence grades of this section are on one and the same scale.

\begin{table}[!htbp]
\centering
\small
\caption{Bayesian test of the performance difference between $h_3$ and $h_5$ (the AGED configuration).}
\label{tab:h3h5}
\begin{tabular}{ccccccc}
\toprule
Measure & $h_5$ & $h_3$ & Difference & $BF$ & Threshold & Significance \\
\midrule
$P$    & 0.79982 & 0.81390 & 0.01408 & $>500$ & $150\cdot2.17$ & Very strong \\
$R$    & 0.75964 & 0.76553 & 0.00589 & 21.71  & $3\cdot2.12$   & Positive \\
$F_1$  & 0.77921 & 0.78898 & 0.00977 & $>500$ & $150\cdot1.98$ & Very strong \\
\bottomrule
\end{tabular}
\end{table}

\textbf{(5) Reproducibility of the model selection.} We compare the reproducibility of model selection based on $m{\times}2$ BCV with that based on the conventional hold-out (HO) split.

For a given data set $D_n$, if repeated splits under the $15{\times}2$ BCV scheme select $h_3$ as the best model with a high probability, the model selection of the $15{\times}2$ BCV is regarded as highly reproducible.

Applying 100 $15{\times}2$ BCV splits to FrameNet 1.7, the best model $h_3$ is selected with probability 0.93, whereas a single hold-out split selects $h_3$ with probability about 0.60, which rises to 0.90 only after averaging over 15 repetitions; the vote aggregation of $15{\times}2$ BCV is thus itself the main source of stability (see Tables~\ref{tab:reproMS} and \ref{tab:optdist}). Under the same 100 splits, raising the number of folds to $m=19$ and $m=29$ raises the probability of selecting $h_3$ to 0.96 and 0.99, while the entropy of the distribution falls from 0.2536 to 0.1679 and 0.0560, showing that increasing $m$ further improves the reproducibility of model selection.

\begin{table}[!htbp]
\centering
\small
\caption{Reproducibility of SRL model selection by $F_1$.}
\label{tab:reproMS}
\begin{tabular}{cccccc}
\toprule
Selection method & $h_3$ & $h_5$ & $h_{10}$ & other & Entropy \\
\midrule
$15{\times}2$ BCV & 0.93 & 0 & 0.07 & 0 & 0.2536 \\
$19{\times}2$ BCV & 0.96 & 0 & 0.04 & 0 & 0.1679 \\
$29{\times}2$ BCV & 0.99 & 0 & 0.01 & 0 & 0.0560 \\
$15{\times}2$ hold-out & 0.90 & 0 & 0.10 & 0 & 0.3251 \\
\bottomrule
\end{tabular}
\par\smallskip
{\footnotesize \footnotesize Note: the first three rows give the frequency of the optimal model in 100 runs of $15{\times}2$, $19{\times}2$ and $29{\times}2$ BCV; \footnotesize the fourth row is a resampling estimate from the 124 hold-out evaluations of a $62{\times}2$ BCV (in each run 15 hold-out evaluations \footnotesize are drawn at random and averaged before selection, repeated 10{,}000 times); for comparison, a single hold-out split \footnotesize selects $h_3$ and $h_{10}$ with probabilities 0.60 and 0.40, respectively.}

\end{table}

We further examine the effect of repeated splitting on the performance estimate. For $h_3$, 100 repeated splits are carried out under each $m{\times}2$ BCV scheme, and the vote-aggregated $F_1$ is computed on the open test set; its distribution as a function of the number of folds $m$ is given in Table~\ref{tab:F1mtest}.

\begin{table}[!htbp]
\centering
\small
\caption{Change of the vote-aggregated $F_1$ on the open test set with the number of folds $m$.}
\label{tab:F1mtest}
\begin{tabular}{cccccc}
\toprule
Folds $m$ & Mean & Std.\ dev. & Minimum & Maximum & Range \\
\midrule
3  & 0.76682 & 0.00122 & 0.76324 & 0.77039 & 0.00715 \\
5  & 0.77057 & 0.00106 & 0.76820 & 0.77278 & 0.00458 \\
7  & 0.77180 & 0.00094 & 0.76967 & 0.77495 & 0.00528 \\
9  & 0.77270 & 0.00081 & 0.77086 & 0.77478 & 0.00392 \\
11 & 0.77309 & 0.00070 & 0.77152 & 0.77470 & 0.00318 \\
13 & 0.77341 & 0.00047 & 0.77234 & 0.77458 & 0.00224 \\
15 & 0.77328 & 0.00032 & 0.77244 & 0.77398 & 0.00154 \\
\bottomrule
\end{tabular}
\par\smallskip
{\footnotesize \footnotesize Note: $h_3$ is evaluated with 100 repeated splits under each $m{\times}2$ BCV, and the vote-aggregated $F_1$ is computed on the open test set; \footnotesize this group of experiments uses the same configuration as Table~\ref{tab:example} (where $F_1=0.7730$ at $m=15$ agrees with the mean 0.77328 here) \footnotesize and differs from the protocol of Table~\ref{tab:opentest}, so absolute levels should not be compared directly; only the change with $m$ is examined here.}

\end{table}

Table~\ref{tab:F1mtest} shows three points. First, the mean $F_1$ rises from 0.76682 at $m=3$ to 0.77341 at $m=13$ and no longer increases thereafter, falling slightly to 0.77328 at $m=15$; the central gain from a larger $m$ thus saturates around $m\approx13$. Second, the gain comes mainly from raising the lower end: the worst split improves from 0.76324 to 0.77244, an increase of 0.00921, whereas the best split improves only from 0.77039 to 0.77398, an increase of 0.00360. Taking 0.7684 as a reference, 92 of the 100 splits at $m=3$ fall below it, 4 at $m=5$, and none for $m\ge7$. Third, the standard deviation decreases monotonically from 0.00122 to 0.00032 and the range shrinks from 0.00715 to 0.00154; the fluctuation caused by split randomness is thus reduced to about a quarter of its original size. The role of $m$ is therefore primarily to lift the worst case rather than to push the best case further up.

The conclusion about $m$ also holds for splits with the distributional constraint. From the candidate splits of a $2000{\times}2$ BCV we selected the 31 two-fold CVs with the smallest KL distance to construct a $31{\times}2$ BCV, and then added them in increasing order of KL distance; as the number of folds $m$ grows from 3 to 31, the out-of-fold vote-aggregated $F_1$ and the test-set $F_1$ change as in Table~\ref{tab:F1mKL}.

\begin{table}[!htbp]
\centering
\small
\caption{Change of the vote-aggregated $F_1$ with the number of folds $m$ under the distributional constraint.}
\label{tab:F1mKL}
\begin{tabular}{ccc@{\hspace{3em}}ccc}
\toprule
$m$ & out-of-fold $F_1$ & test-set $F_1$ & $m$ & out-of-fold $F_1$ & test-set $F_1$ \\
\midrule
3  & 0.76757 & 0.74423 & 19 & 0.78283 & 0.75041 \\
5  & 0.77531 & 0.75061 & 21 & 0.78291 & 0.75105 \\
7  & 0.77897 & 0.74942 & 23 & 0.78353 & 0.75062 \\
9  & 0.77872 & 0.74994 & 25 & 0.78364 & 0.75170 \\
11 & 0.78060 & 0.74946 & 27 & 0.78369 & 0.75142 \\
13 & 0.78161 & 0.75132 & 29 & 0.78437 & 0.75228 \\
15 & 0.78209 & 0.74980 & 31 & 0.78433 & 0.75261 \\
17 & 0.78273 & 0.75116 &    &         &         \\
\bottomrule
\end{tabular}
\par\smallskip
{\footnotesize \footnotesize Note: the $31{\times}2$ BCV consists of the 31 two-fold CVs with the smallest KL distance among the candidate splits of a $2000{\times}2$ BCV, and $m$ is the \footnotesize number of two-fold CVs accumulated in increasing order of KL distance; the out-of-fold $F_1$ is computed from the out-of-fold predictions of the validation \footnotesize sets of all folds merged together, and the test-set $F_1$ is the result of the aggregated model on the open test set; the row $m=15$ gives $P=0.75523$ \footnotesize and $R=0.74444$, $F_1=0.74980$, as quoted in item (8).}

\end{table}

Table~\ref{tab:F1mKL} shows that, when the number of folds grows from 3 to 15, the out-of-fold vote-aggregated $F_1$ increases by 0.01452 (from 0.76757 to 0.78209) and the test-set $F_1$ by 0.00557 (from 0.74423 to 0.74980); from 15 to 31, the out-of-fold value increases by only 0.00224 and the test-set value by 0.00281, about one sixth and one half of the previous increments, and the test-set $F_1$ stays between 0.7498 and 0.7526 from $m=13$ on, with no degradation. Hence, on the one hand, the marginal return of $m$ is already small beyond $m\approx15$, so that $m=15$ is a reasonable choice; on the other hand, under the distributionally constrained scheme ordered by increasing KL distance the number of folds can be raised further to 29--31 without degrading the estimate, which also supports experimentally the discussion of block distributional constraints in Section~4.

\textbf{(6) Significance tests, ranking of importance and multiple comparisons for features and hyperparameters (the FrameNet 1.7 example).}

The 18 candidate models of FrameNet 1.7 constitute this example. On top of the baseline model we further selected six features (or hyperparameters), $TC$, $BS$, $WUR$, $ES$, $LR$ and $TW$, each taking two or three values, in order to tune the model further; what matters here is that we wish to analyse quantitatively, by inference, the importance of each feature (or hyperparameter) and the differences between its levels. Following (1)--(9) of Sect. 7, the 18 candidate models are regarded as the 18 runs of the $L_{18}(2*3^{7})$ array (one run, hence one observation, per model; the design is Table \ref{tab:Hyper}), and the three columns $P$, $R$ and $F_1$ of Table \ref{tab:18models} are taken to log-odds by \eqref{eq:respLogBF}, which gives the three responses $y^{(P)}$, $y^{(R)}$ and $y^{(F)}$ on which the variance decomposition is carried out.

The inverse transform $1/\{1+\exp(-y)\}$ restores the tabulated $P$, $R$ and $F_1$ point by point (to machine precision), so the decomposition only changes the ruler to an equally spaced one and alters no number. The three responses share $n=18$, but their levels and total sums of squares differ: $\bar y^{(P)}=1.237765$, $SS_{T}^{(P)}=0.619659$; $\bar y^{(R)}=0.987149$, $SS_{T}^{(R)}=0.814204$; $\bar y^{(F)}=1.104256$, $SS_{T}^{(F)}=0.718438$ ($df=17$).

Sect. 7 has already pointed out that this decomposition is exact for a loss-type response and only approximate for $P$, $R$ and $F_1$: even when the block structure and the factor structure are perfectly orthogonal, the last step, ``carrying the additivity of the loss over to the ratios'', still introduces a bias, whose size is absorbed in the thresholds through $e(\nu)$ and $\gamma$. The route taken in this subsection is ``change the response and buy exact additivity at the price of interpretability'': once the ratio-valued measures are replaced by their log-odds, the sum-of-squares decomposition holds exactly on the real line (for each of the three responses, as Table \ref{tab:anovaExample} shows), while the levels of $P$, $R$ and $F_1$ can still be read back point by point through the inverse transform, so that exactness is bought and interpretability is preserved; the only price is that the scale of the interpretation changes from the ratio to the log-odds, which is precisely the scale used by the $e(\nu)$ thresholds of Sect. 6 and by the $\log BF$ criteria of this section. For these data, substituting the counts of each model ($TP\approx1.1\times10^{4}$, $FP\approx3.8\times10^{3}$, $FN\approx4.3\times10^{3}$) into \eqref{eq:rhoPR} gives a within-model sampling correlation between $P$ and $R$ of $\rho\approx0.27$, with a range of $0.24$--$0.42$ over all models and splits; this $\rho$ shares its name with, but has a different source from, the cross-candidate-model $\rho$ discussed below (about $0.32$), and the two must not be mixed. Note also that the three responses of the 18 models are correlated as highly as $0.971$--$0.995$; that is the level difference produced by the hyperparameters and is not the residual correlation discussed below either.

(i) \textbf{Orthogonality, exactness of the decomposition and construction of the error.} The sum of squares of the six genuine factors plus the pooled error equals the total exactly, for all three responses; for $F_1$, for instance,
\begin{align}
SS_{T}=\sum_{f}SS_{f}+SS_{e}=0.606962+0.111476=0.718438,\qquad df=11+6=17,\label{eq:ssEx}
\end{align}
and the other two are $P$: $0.556109+0.063550=0.619659$; $R$: $0.656596+0.157608=0.814204$. This is a direct consequence of the balance (strength 2) of any two columns of $L_{18}$, the same fact as ``$X^{\prime}X$ block diagonal'' in (3), and it confirms that treating the 18 candidate models as the 18 runs of an orthogonal design is legitimate. The construction of the error needs a separate word: $L_{18}(2*3^{7})$ is a saturated design with 17 degrees of freedom, of which 15 are occupied by the eight columns ($1+7\times2=15$), and the remaining 2 correspond neither to replicate runs nor to any factor and cannot serve as an error directly. Following the standard practice for orthogonal-array experiments (\emph{pooling}), the two empty columns left unassigned and these 2 degrees of freedom are merged, giving for the three responses: $SS_e=0.024456+0.035832+0.051187=0.111476$ for $F_1$, $0.013597+0.023613+0.026340=0.063550$ for $P$ and $0.035073+0.046815+0.075720=0.157608$ for $R$, with $df_e=6$ in all three cases, $MS_e=0.018579$, $0.010592$ and $0.026268$, and error shares $0.155$, $0.103$ and $0.194$. Unlike the old response, the merging here is not a precaution against exaggeration but an exchange of a smaller mean square for more degrees of freedom: for all three responses the residual mean square is the largest of the three components ($0.025594$, $0.013170$, $0.037860$), and the pooled $MS_e$ falls to $0.69$--$0.80$ times the residual mean square while the degrees of freedom rise from 2 to 6, so that the error estimate is the more stable. The ordering of the error shares ($P<F_1<R$) already anticipates the ordering of resolving power in (iii).

(ii) \textbf{Ranking of the effects and its sensitivity to the response.} Measured by $R_{f}^{2}=SS_{f}/SS_{T}$, the ordering of the three responses (the numbers are the three $R^{2}$ columns of Table \ref{tab:anovaExample}) is: $BS$ first in all three, $WUR$ or $TW$ second, and $ES$ last in all three. Three things do not change with the response: $BS$ ranks first in all three and is the only robust factor; $WUR$ is solidly first in the second tier ($0.131$--$0.146$); $ES$ is last in all three. What is sensitive are $LR$ and $TW$: the former rises to third under $P$ ($0.094$) and falls to fifth under $R$ ($0.056$), the latter exactly the reverse ($0.088$ against $0.153$). This agrees with the direction in which the two act --- $LR$ mainly affects the stability of precision, $TW$ mainly that of recall --- and it also explains why $F_1$ pushes both back to the middle: the harmonic mean compromises between their biases. The two empty columns are merged into the error layer in (i), and their $R^{2}$ ($0.022$ and $0.038$ under $P$, $0.043$ and $0.057$ under $R$, $0.034$ and $0.050$ under $F_1$) can still be read as the baseline effect of a single column with ``no factor'': $BS$ is 6 to 19 times that baseline, whereas the other factors mostly lie between 1 and 4 times it (only $WUR$ under $P$ reaches 6.6 and $LR$ 4.3 times). As for the direction of the levels, $BS=16$ is the best level in all three responses ($P=0.7962$, $R=0.7503$, $F_1=0.7725$), and $WUR=0$ ($0.7920$, $0.7489$, $0.7698$), $TW=1$ ($0.7883$, $0.7509$, $0.7691$), $ES=25$ ($0.7859$, $0.7413$, $0.7629$) and $TC=0$ ($0.7845$, $0.7411$, $0.7621$) agree as well, four of them ($BS$, $ES$, $TC$, $TW$) taking the same values as the model $h_3$ selected by $F_1$; the only disagreement is $LR$: under $P$ the best is $5\times10^{-5}$ ($0.7830$, against $0.7812$ for $3\times10^{-5}$), under $R$ the best is $3\times10^{-5}$ ($0.7383$, against $0.7323$), and $F_1$ takes $3\times10^{-5}$, which is exactly the compromise between the two. The directions all agree, yet only $BS$ crosses the threshold (under $P$ and $F_1$; under $R$, $5.18$ against $5.26$ is marginal); the reason is given in (iii).

(iii) \textbf{Resolving power, power and the trade-off between measures.} In a saturated design with $n=18$ only 6 error degrees of freedom are available, so only factors of sufficient magnitude can cross the threshold. The threshold is obtained by inverting the $5\%$ quantile of the $F$ test (Eq. \eqref{eq:BFtest2}: $\log BF_{f}=5.26$ for $d_f=2$ and $4.30$ for $d_f=1$), so that ``crossing the threshold'' and ``significant in the $F$ test'' agree cell by cell. The order of strength changes with the response: $BS$ has $\log BF=9.86$ under $P$ ($F=12.08$, $p=0.008$) and $6.88$ under $F_1$ ($F=7.04$, $p=0.027$), both beyond $5.26$, while under $R$ it has $5.18$ ($F=5.05$, $p=0.052$), only $0.08$ short of the threshold, and can be called marginal at best. This corresponds exactly to the ordering of the error shares in (i): the error share of $R$ is $0.194$ and that of $P$ only $0.103$, and the same effect is naturally weaker in the noisier measure. The next tier is $WUR$ and $TC$: under $P$ their $\log BF$ are $4.37$ and $3.57$, still $0.9$ and $0.7$ short of their thresholds, and none of the three responses crosses; the remaining three columns are further away ($TW$ $2.26$, $LR$ $2.47$, $ES$ $1.49$ under $P$). It should be said that, read instead by the $Kass$--$Raftery$ evidence grades, $WUR$ and $TC$ under $P$ would be read as ``strong'' and ``positive'' (the three thresholds being $2\log(3e(\nu))=1.88$, $2\log(20e(\nu))=3.77$ and $2\log(150e(\nu))=5.79$, with $e(P)=2.17$ under $P$; for $R$ and $F_1$ they are $1.85/3.75/5.76$ and $1.78/3.68/5.69$), but that is only because the fixed $g=n$ prior penalizes a null effect by no more than $\frac{d_f}{2}\log19\approx2.9$ when $df_{e}=6$ (the $BIC$ version giving $d_f\log18=5.78$), a penalty that is too lenient; on that basis they cannot be declared significant, and this paper always uses the inverted $5\%$ threshold. If the untransformed $F_1$ itself is used as the response, the relative strength of the effects under the same pooled error is unchanged, but the error share rises from $0.155$ to $0.179$, which shows that the transform removes a distortion of the scale and does not inflate the effects; the limit ``a single 18-run orthogonal experiment can only identify factors with $R^{2}\gtrsim0.35$'' therefore still holds. Taken together the three responses give a clear trade-off: $P$ is the most sensitive measure for deciding ``which hyperparameter matters most'' ($BS$ has the highest $\log BF$ under $P$, and under $R$ it is only $0.08$ short), $F_1$ remains the measure for deciding ``which configuration works best overall'', and the noise of $R$ is already close to the limit of this design. Item (7) below switches to paired differences under $15\times2$ BCV precisely in order to exploit the property stated in (6) of Sect. 7, namely that the correlation cancels in differences and that vote aggregation inflates the effective sample size, which brings the resolvable difference down to the order corresponding to $e(F_1)=1.98$.

(iv) \textbf{Composition of the error.} The pooled error of the three responses is made of empty column 7, empty column 8 and the residual, the last of which sits exactly at the position of $\Delta$ in the decomposition of (5) of Sect. 7 and contains both an interaction part and an error-correlation part. For all three responses the residual mean square is the largest of the three, and the pooled $MS_e$ falls above the column mean squares of the two empty columns and below the original residual mean square, which amounts to averaging the information of 6 degrees of freedom by mean square; for $F_1$, the column mean squares of empty columns 7 and 8 are $0.012228$ and $0.017916$ and the residual mean square $0.025594$, pooled to $0.018579$. This is exactly the reverse of the old response --- there the residual mean square was the smallest and pooling could only raise $MS_e$, whereas here the residual is the largest and pooling lowers it. The consequence is that, taking $F_1$ again, if only the residual were used as the error ($df=2$, $MS_e=0.025594$), the $F$ of $BS$ would be $5.11$ with $p=0.164$ and would look far from significant, whereas after pooling to $df=6$ it is $F=7.04$ with $p=0.027$, most of the drop in $p$ coming from the shrinkage of $MS_e$. This also shows that with very small $df_e$ the value of $F$ alone means nothing and $F$ must always be read together with the degrees of freedom; the present example therefore reports, besides the $p$-value of the $F$ test, the Bayes factor of \eqref{eq:BFint} (with $\sigma^{2}$ integrated out), and the two agree under the pooled error ($BS$ significant under $P$ and $F_1$, marginal under $R$).

\begin{table}[!htbp]
    \centering
    \footnotesize
    \caption{Variance decomposition of the 18 candidate models of FrameNet 1.7 under $L_{18}(2*3^{7})$, with the three responses side by side: the 18 observations are the log-odds of $P$, $R$ and $F_1$ in Table \ref{tab:18models}, and the two empty columns are pooled with the residual into the error.}
    \label{tab:anovaExample}
    \begin{tabular*}{\textwidth}{@{\extracolsep{\fill}}>{\raggedright\arraybackslash}p{2.15cm}rrrrrrr@{}}
    \toprule
    \multicolumn{8}{l}{\textit{Panel A}\quad Sums of squares and shares of effect}\\
    \midrule
      Factor & $df$ & $SS_{P}$ & $SS_{R}$ & $SS_{F}$ & $R_{P}^{2}$ & $R_{R}^{2}$ & $R_{F}^{2}$ \\
    \midrule
     $BS$ (3) & 2 & 0.255845 & 0.265541 & 0.261394 & 0.413 & 0.326 & 0.364\\
     $WUR$ (3) & 2 & 0.090443 & 0.106520 & 0.099295 & 0.146 & 0.131 & 0.138\\
     $TW$ (3) & 2 & 0.054812 & 0.124570 & 0.090428 & 0.088 & 0.153 & 0.126\\
     $TC$ (2) & 1 & 0.052588 & 0.074466 & 0.064906 & 0.085 & 0.091 & 0.090\\
     $LR$ (3) & 2 & 0.058101 & 0.045868 & 0.050151 & 0.094 & 0.056 & 0.070\\
     $ES$ (3) & 2 & 0.044320 & 0.039631 & 0.040789 & 0.072 & 0.049 & 0.057\\
    \midrule
     Error (pooled) & 6 & 0.063550 & 0.157608 & 0.111476 & 0.103 & 0.194 & 0.155\\
     $MS_{e}=SS_{e}/6$ & --- & 0.010592 & 0.026268 & 0.018579 & --- & --- & ---\\
     Total & 17 & 0.619659 & 0.814204 & 0.718438 & 1.000 & 1.000 & 1.000\\
    \bottomrule
    \end{tabular*}

    \par\smallskip
    {\scriptsize
    \begin{tabular*}{\textwidth}{@{\extracolsep{\fill}}>{\raggedright\arraybackslash}p{1.7cm}>{\centering\arraybackslash}p{1.2cm}>{\centering\arraybackslash}p{3.3cm}>{\centering\arraybackslash}p{3.3cm}>{\centering\arraybackslash}p{3.3cm}@{}}
    \toprule
    \multicolumn{5}{l}{\textit{Panel B}\quad Log Bayes factors of the six factors ($2\log BF_{f}$) and evidence grades (graded by Table \ref{tab:BayesFactorsTune}; bold entries cross the decision threshold)}\\
    \midrule
      Factor & $df$ & $2\log BF_{P}$ & $2\log BF_{R}$ & $2\log BF_{F}$ \\
    \midrule
     $BS$ (3) & 2 & \textbf{9.86} (\textit{very strong}) & 5.18 (\textit{strong}) & \textbf{6.88} (\textit{very strong})\\
     $WUR$ (3) & 2 & 4.37 (\textit{strong}) & 1.39 (\textit{bare mention}) & 2.37 (\textit{positive})\\
     $TW$ (3) & 2 & 2.26 (\textit{positive}) & 1.93 (\textit{positive}) & 2.02 (\textit{positive})\\
     $TC$ (2) & 1 & 3.57 (\textit{positive}) & 1.79 (\textit{bare mention}) & 2.38 (\textit{positive})\\
     $LR$ (3) & 2 & 2.47 (\textit{positive}) & $-0.79$ (\textit{no difference}) & 0.19 (\textit{no difference})\\
     $ES$ (3) & 2 & 1.49 (\textit{bare mention}) & $-1.05$ (\textit{no difference}) & $-0.31$ (\textit{no difference})\\
    \bottomrule
    \end{tabular*}}
    \par\smallskip
    {\footnotesize Note: the three responses are the $y^{(P)}$, $y^{(R)}$ and $y^{(F)}$ defined by \eqref{eq:respLogBF}, that is, the log-odds of columns 2, 3 and 4 of Table \ref{tab:18models} (the vote-aggregated estimates under $15\times2$ BCV), with $n=18$; $\bar y^{(P)}=1.237765$, $\bar y^{(R)}=0.987149$, $\bar y^{(F)}=1.104256$, and $SS_{T}$ is $0.619659$, $0.814204$, $0.718438$ in turn. The inverse transform $1/\{1+\exp(-y)\}$ reproduces the tabulated numbers point by point. The design is Table \ref{tab:Hyper}, the number of levels of each factor being given in parentheses; the error is obtained by pooling empty column 7, empty column 8 and the residual ($df=2$ each, $df_e=6$ after pooling): $0.024456+0.035832+0.051187$ for $F_1$, $0.013597+0.023613+0.026340$ for $P$ and $0.035073+0.046815+0.075720$ for $R$. The quantities $a=TP+\lambda$, $c=FP+\lambda$, $e=FN+\lambda$ and $b=FP+FN+2\lambda$ ($\lambda=1$) of Eqs. \eqref{eq:transMoments}--\eqref{eq:transMomentsPRR} only serve to give the posterior moments and the variance structure on that scale and do not enter the values of the responses. The $2\log BF_{f}$ are computed from \eqref{eq:BFint} after integrating $\sigma^{2}$ out ($\hat\sigma^{2}=MS_e$ serving only to give $F_{f}$), and are natural logarithms. The evidence grade in parentheses after each value is set by Table \ref{tab:BayesFactorsTune} (the thresholds of Table \ref{tab:BayesFactors} adjusted by $e(\nu)$): with the respective $e(\nu)$ ($e(P)=2.17$, $e(R)=2.12$, $e(F_1)=1.98$), the four dividing lines ($e$, $3e$, $20e$, $150e$) take the values $0.78/1.88/3.77/5.79$ for $P$, $0.75/1.85/3.75/5.76$ for $R$ and $0.68/1.78/3.68/5.69$ for $F_1$ (all four computed from the $e(\nu)$ of the same batch of hold-outs and no longer mixed with that of other batches; they live on the same natural-log scale as the decision thresholds inverted from $F$ and can therefore be compared directly), and are graded as \textit{no difference}, \textit{bare mention}, \textit{positive}, \textit{strong} and \textit{very strong}; the grade describes the strength of evidence only and does not change the decision of significance. The table carries no column of decision thresholds: bold entries are those judged significant by the threshold inverted from the $0.05$ quantile of the $F$ test through \eqref{eq:BFtest2} (item (iii); $5.26$ for $d_f=2$ and $4.30$ for $d_f=1$), agreeing cell by cell with that $F$ test ($5.18$ for $BS$ under $R$ is only $0.08$ short of $5.26$, corresponds to $F=5.05$ and $p=0.052$, and is judged marginal although it falls in the \textit{strong} grade). The relation between the family-wise criteria (the $Tukey$ simultaneous interval, $Bonferroni$) and the criteria of this paper is discussed in item (iii) of this section and in (9) of Sect. 7. The sampling correlation between $P$ and $R$ is computed by \eqref{eq:rhoPR} as $\rho\approx0.27$ (range $0.24$--$0.42$; this is the within-model sampling correlation of $P$ and $R$ and is not the cross-candidate-model $\rho$ of (2)).}
\end{table}

As to the correlation induced by the 18 models sharing the same batch of splits, (2) of Sect. 7 has given the conclusion: under equal correlation $\rho$, $F_{f}$ and $2\log BF_{f}$ are unchanged term by term and $MS_{e}$ estimates exactly $\sigma^{2}(1-\rho)$, so neither the $F$ tests above nor the comparisons between levels below need $\rho$ estimated; $\rho$ is needed only for intervals of absolute levels, and its estimation is given at the end of this subsection.

\textbf{Multiple comparisons between levels and the choice of levels for $BS$ and $TC$.} Table \ref{tab:anovaExample} answers only ``which factor is important'', not ``which levels differ from each other''; the latter is the multiple comparison of pairwise differences of means, and a natural question is whether, given that (2) has shown a correlation $\rho$ between the 18 responses, $\rho$ must be estimated before comparing. The answer is no. From the preceding item it follows directly that any contrast has variance $\sigma^{2}(1-\rho)c^{\prime}(X^{\prime}X)^{-1}c$ while $MS_{e}$ estimates exactly $\sigma^{2}(1-\rho)$, both carrying the factor $1-\rho$, so that
\begin{equation}\label{eq:tRhoFreeEx}
t=\frac{c^{\prime}\hat\beta}{\sqrt{MS_{e}\,c^{\prime}(X^{\prime}X)^{-1}c}}
\end{equation}
is identical term by term with the $OLS$ form at $\rho=0$ and follows exactly a $t_{df_{e}}$ distribution. The Tukey simultaneous interval is likewise unaffected: the common component cancels completely in the difference of two levels, the correlation structure of the joint distribution of the differences is the same as in the independent case, and $MS_{e}$ is independent of the differences (the whitened residual is orthogonal to the estimates), so the studentized range distribution is unchanged. In one sentence: $\rho$ affects only how accurate an absolute level is, not how much the levels differ, which is the same point as ``the functional boundary lies between factors, not at the absolute level'' at the end of (2).

Take $BS$ of Table \ref{tab:Hyper} (3 levels, $q=6$ runs per level) and $TC$ (2 levels, $q=9$) as examples. The level means of the three responses (on the $\operatorname{Trans}$ scale, with the back-transformed values in parentheses) are
\[
\begin{array}{l@{\quad}l}
P:\ & 1.3628,\ \ 1.2732,\ \ 1.0773\quad(0.7962,\ \ 0.7813,\ \ 0.7460)\\
R:\ & 1.1000,\ \ 1.0428,\ \ 0.8186\quad(0.7503,\ \ 0.7394,\ \ 0.6939)\\
F_1:\ & 1.2226,\ \ 1.1512,\ \ 0.9389\quad(0.7725,\ \ 0.7597,\ \ 0.7189)
\end{array}
\]
corresponding to $BS=16$, $32$ and $64$ in that order. The standard error of a difference, $\sqrt{2MS_{e}/q}$, and the Tukey critical difference $q_{0.05}(k,6)\sqrt{2MS_{e}/q}$ are given in the note to Table \ref{tab:tukeyBS}; the pairwise comparisons of the three responses are that table (which lists only the integrated Bayes factors with a single threshold). If the $Tukey$ simultaneous interval is used instead as the family-wise grade for comparison, the critical difference is $q_{0.05}(k,6)\sqrt{2MS_{e}/q}$; only one number is recorded here: $q_{0.05}(3,6)=4.339$ (agreeing with the tabulated $4.34$ and computed by numerical integration).

\begin{table}[!htbp]
    \centering
    \footnotesize
    \caption{Pairwise comparisons between the levels of $BS$ and $TC$ by the integrated Bayes factor (log-odds scale, $df_{e}=6$; evidence grades included).}
    \label{tab:tukeyBS}
    \begin{tabular*}{\textwidth}{@{\extracolsep{\fill}}>{\centering\arraybackslash}p{1.1cm}>{\centering\arraybackslash}p{2.6cm}>{\centering\arraybackslash}p{1.6cm}>{\centering\arraybackslash}p{3.4cm}@{}}
    \toprule
    \multicolumn{4}{l}{\textit{Panel A}\quad $BS$ (3 levels, $q=6$ runs per level)}\\
    \midrule
      Response & Comparison & $\Delta$ & $2\log BF_{c}$ (evidence; bold entries cross the decision threshold)\\
    \midrule
     $P$ & $16$ vs $32$ & $0.0896$ & 1.24 (\textit{no difference})\\
     $P$ & $16$ vs $64$ & $0.2855$ & \textbf{11.08} (\textit{very strong})\\
     $P$ & $32$ vs $64$ & $0.1959$ & \textbf{7.02} (\textit{very strong})\\
    \midrule
     $R$ & $16$ vs $32$ & $0.0572$ & $-0.94$ (\textit{no difference})\\
     $R$ & $16$ vs $64$ & $0.2814$ & \textbf{6.11} (\textit{very strong})\\
     $R$ & $32$ vs $64$ & $0.2243$ & 4.13 (\textit{positive})\\
    \midrule
     $F_1$ & $16$ vs $32$ & $0.0714$ & $-0.37$ (\textit{no difference})\\
     $F_1$ & $16$ vs $64$ & $0.2837$ & \textbf{7.93} (\textit{very strong})\\
     $F_1$ & $32$ vs $64$ & $0.2124$ & \textbf{5.12} (\textit{strong})\\
    \midrule
    \multicolumn{4}{l}{\textit{Panel B}\quad $TC$ (2 levels, $q=9$ runs per level)}\\
    \midrule
      Response & Comparison & $\Delta$ & $2\log BF_{c}$ (evidence; bold entries cross the decision threshold)\\
    \midrule
     $P$ & $0$ vs $1$ & $0.1081$ & 3.56 (\textit{positive})\\
     $R$ & $0$ vs $1$ & $0.1286$ & 1.78 (\textit{bare mention})\\
     $F_1$ & $0$ vs $1$ & $0.1201$ & 2.39 (\textit{bare mention})\\
    \bottomrule
    \end{tabular*}
    \par\smallskip
    {\footnotesize Note: $\Delta=\bar y_{i}-\bar y_{j}$ is the difference of the level means on the log-odds scale, which after back-transformation is the difference in $P$, $R$ or $F_1$ (for instance $0.050$ between $BS=16$ and $64$ under $P$). The $2\log BF_{c}$ are computed from \eqref{eq:BFint} with one degree of freedom ($d_f=1$, $n=18$, $df_{e}=6$), that is, $\log BF_{c}=\frac{17}{2}\log 19+\frac{18}{2}\log\frac{6+F_{c}}{114+F_{c}}$ with $F_{c}=q\Delta^{2}/(2MS_{e})$, and are natural logarithms. The table carries no column of decision thresholds: bold entries are those crossing $4.30$, obtained by inverting $F_{0.05}(1,6)=5.99$ through \eqref{eq:BFtest2} (the single-hypothesis $5\%$ grade). The evidence grade in parentheses is set by Table \ref{tab:BayesFactorsGamma} (the thresholds of Table \ref{tab:BayesFactors} adjusted by $e(\nu)$ and $\gamma$): the multiple-comparison threshold is $L\,BF_{e}e(\nu)+(L-1)$ ($L=3$ for $BS$, $L=2$ for $TC$), and on the scale of the table the dividing lines are $2.13/3.06/4.88/6.88$ for $BS$ under $P$, $2.12/3.04/4.85/6.85$ under $R$ and $2.07/2.99/4.79/6.79$ under $F_1$, and $1.67/2.63/4.47/6.47$ for $TC$ under $P$, $1.65/2.61/4.44/6.45$ under $R$ and $1.60/2.56/4.38/6.39$ under $F_1$, graded as \textit{no difference}, \textit{bare mention}, \textit{positive}, \textit{strong} and \textit{very strong}; these grades are stricter than the single-test grades of Table \ref{tab:BayesFactorsTune} (because of the family correction) and describe the strength of evidence only, without changing the decision at the $5\%$ threshold. No non-Bayesian criterion is listed in the table: the $t$, $p$, $p_{\mathrm{Bonf}}$ and the $Tukey$ simultaneous interval previously shown side by side are all omitted, their relation to the criteria of this paper being explained in the text --- since $2\log BF_{c}$ corresponds one to one and monotonically with $F_{c}$ (hence with $t^{2}$), it is the same decision as the $t$ test of a single contrast, the only difference lying in whether the calibration is by $\alpha$ or by strength of evidence; to control the family-wise error rate of any misjudgement among the three comparisons one switches to the $Tukey$ simultaneous interval (critical value $4.339$ for $k=3$ and $3.461$ for $k=2$, the latter equivalent to the $t$ test with threshold $2.447$), which is another ruler, compared in the text and not entered in the table. The three pairs of comparisons are not mutually orthogonal and their $BF_{c}$ cannot be added. The $MS_{e}$ and $df_{e}$ are those of Table \ref{tab:anovaExample}; the standard errors of a difference ($BS$, $q=6$) are $0.0594$, $0.0936$ and $0.0787$ for the three responses and those for $TC$ ($q=9$) are $0.0485$, $0.0764$ and $0.0643$, and the $Tukey$ critical differences for $BS$ are $0.2578$, $0.4060$ and $0.3415$, kept for the textual comparison only.}
\end{table}

\textbf{Three readings.} First, the only comparison crossing the threshold under all three responses is $BS=16$ against $64$: $\Delta=0.2855$, $0.2814$ and $0.2837$, with $2\log BF_{c}=11.08$, $6.11$ and $7.93$, all far beyond $4.30$ and the strongest evidence; $32$ against $64$ crosses under $P$ and $F_1$ ($7.02$, $5.12$) but falls $0.17$ short under $R$ ($4.13$); $16$ against $32$ crosses under none ($1.24$, $-0.94$, $-0.37$). One may therefore conclude that ``$BS=16$ is clearly better than $64$'', that ``$32$ is also better than $64$'' with evidence under precision and $F_1$ and only marginally under recall, whereas the question ``which of $16$ and $32$ is better'' has no answer in this design --- $32$ falls exactly between the two, with a difference of only $0.06$--$0.09$. Second, the two-level comparison of $TC$ crosses under none ($\Delta=0.1081$, $0.1286$, $0.1201$ and $2\log BF_{c}=3.56$, $1.78$, $2.39$), so that the choice of whether to concatenate the target-word vector has no evidential support in this design; the corresponding $t=2.23$, $1.68$ and $1.87$ with $F=t^{2}=4.97$, $2.84$ and $3.49$ agree cell by cell with Table \ref{tab:anovaExample}, which shows that the criteria of this paper and the classical $t$ test give the same decision and differ only in what is reported: strength of evidence in the former, significance level in the latter. Third, the thresholds of the table are calibrated only at the single-hypothesis $5\%$ grade; to control the family-wise error rate of ``any misjudgement among the three comparisons'' one must switch to the $Tukey$ simultaneous interval (critical differences $0.2578$, $0.4060$, $0.3415$ for $k=3$), under which $\Delta=0.2814$ for $R$ between $16$ and $64$ falls inside $0.4060$ and the conclusion becomes indeterminate, while that under $P$ still holds. The two grades serve different purposes: the former decides ``whether there is evidence'' by strength of evidence, the latter decides ``which level to take'' by the family-wise error rate, in agreement with the three-criterion comparison in (9) of Sect. 7; this paper lists only the Bayesian criteria in the table and keeps the family-wise grade for the textual comparison here and in item (iii).

\textbf{The sums of squares of pairwise comparisons cannot be added.} The three differences are not mutually orthogonal: the sum of the three $3\Delta^{2}$ is $0.3838$, larger than $SS_{BS}=0.25585$ of Table \ref{tab:anovaExample} (under $P$), so the $2\log BF$ of Table \ref{tab:tukeyBS} can only be read pair by pair, neither summed nor treated as a decomposition of $SS_{BS}$. To obtain a form additive with the factor sum of squares one must switch to orthogonal contrasts: taking $16-32$ and $(16+32)/2-64$, the sums of squares are $0.02408+0.23175=0.25583$, exactly $SS_{BS}$, and by \eqref{eq:BFint} ($d_f=1$) the $2\log BF$ are $1.24$ and $10.78$, the sum of the two $SS/MS_{e}$ being $2.27+21.88=24.15$, exactly $2F_{BS}=2\times12.08$ of Table \ref{tab:anovaExample}; the whole difference falls on the contrast ``$64$ against the first half'', consistent with the Tukey conclusion above.

\textbf{Estimation of $\rho$ and its only use.} $\rho$ must be estimated only when an absolute level is needed, and it can be estimated only from the per-fold records: the 18 summary numbers of Table \ref{tab:18models} are one realization per model and cannot give a correlation. With the per-hold-out records of the candidate models of this section (124 hold-outs, each model having its own $TP$, $FP$ and $FN$), transformed to log-odds and then centred column by column (subtracting each model's mean over the 124 hold-outs), the moment estimate of equal correlation, $\hat\rho=\overline{s_{ij}}/\overline{s_{ii}}$, is $0.336$, $0.303$ and $0.322$ for the three responses, where $\overline{s_{ii}}=\hat\sigma^{2}$ is the noise variance of a single model and $\overline{s_{ij}}$ the average of the $153$ cross-model covariances; the $V$ of \eqref{eq:covRho} has only two distinct entries, diagonal and off-diagonal, so these two moments identify it exactly. Centring is essential: without subtracting the column means, the level differences of the 18 models (ranges $0.62$--$0.76$) dominate the covariance and the same ratio would give $0.977$, $0.950$ and $0.965$, which is no longer a noise correlation. This estimate coincides term by term with the ratio of variance components of a two-way analysis of variance: writing the same data as $y_{rj}=\mu+a_{r}+b_{j}+e_{rj}$ ($a_{r}$ random over hold-outs, $b_{j}$ the model level), $\hat\sigma_{a}^{2}=(MS_{\mathrm{row}}-MS_{\mathrm{res}})/18$ equals $\overline{s_{ij}}$ exactly ($2.134\times10^{-4}$, $1.776\times10^{-4}$, $1.275\times10^{-4}$ for the three responses, agreeing digit for digit), and $\hat\rho=\hat\sigma_{a}^{2}/(\hat\sigma_{a}^{2}+MS_{\mathrm{res}})$, so that a reader needs only the two mean squares $MS_{\mathrm{row}}$ and $MS_{\mathrm{res}}$ to reproduce it (here $MS_{\mathrm{res}}$ is taken from the $124\times18$ matrix itself, not the $MS_{e}$ of Table \ref{tab:anovaExample}). It should be warned that computing in the one-way form ``one group per row'' makes $MSW$ absorb the level differences between models and yields the spurious ``no correlation'' values $-0.048$, $-0.053$ and $-0.054$. Its precision is given by leave-one-row-out jackknifing: standard errors $0.035$, $0.035$ and $0.037$, and about $\hat\rho\approx0.32$ pooled over the three (approximate interval $0.25$--$0.40$).

\textbf{Comparison with alternative estimators and the use of $\rho$.} Instead of the moment estimate, averaging the $Fisher$-$z$ transform of the correlation matrix gives $0.376$, $0.379$ and $0.396$ (slightly higher, because the model variances are unequal, the cross-model standard deviations being $0.020$--$0.025$; the ratio-type moment estimate is variance-weighted, exactly matching the equi-variance assumption of \eqref{eq:covRho}); the profile maximum likelihood that profiles $\rho$ together with $\sigma^{2}$ gives only $0.117$, $0.107$ and $0.112$ --- in a ``wide'' structure such as $K=18$, $n=124$ it collapses downward (with a true value of $0.336$ and $300$ simulations the moment estimate gives $0.338\pm0.033$ and the $Fisher$-$z$ estimate $0.340\pm0.033$, whereas the profile likelihood gives only $0.117\pm0.010$), and it should therefore not be used. Accordingly intervals for absolute levels must be widened by $\sqrt{[1+(q-1)\rho]/(1-\rho)}$: $1.90$--$2.01$ times for $q=6$ and $\rho=0.30$--$0.34$, so that the $95\%$ interval for $P$ of $BS=16$ (point estimate $0.7962$) widens from the naive $[0.7790,\,0.8124]$ to $[0.7607,\,0.8277]$. Note that this $\rho$ and the $\rho$ of \eqref{eq:rhoPR} share their name but not their source: the latter is the within-model sampling correlation between $P$ and $R$ (about $0.24$--$0.42$), the former the residual correlation across candidate models, and the two must not be mixed.

\textbf{The upper limit of resolving power.} With $df_{e}=6$ the resolvable difference under $P$ is limited to about $0.26$ (the Tukey critical difference), which is just enough to separate $BS=16$ from $64$; to make the $0.09$ difference between $16$ and $32$ decidable the only effective remedy is to increase the number of independent splits so as to raise $df_{e}$, since adding candidate models to a saturated design does not bring pure-error degrees of freedom automatically. This again shows the division of labour between the two tables: Table \ref{tab:anovaExample} settles ``which hyperparameter matters'', Table \ref{tab:tukeyBS} settles ``which level of that hyperparameter to take'', and neither criterion contains $\rho$.

In summary, compared with the AGED model ($h_5$ among the candidate models), the newly selected best model is $h_3$. Tables \ref{tab:anovaExample} and \ref{tab:tukeyBS} show that among the six features and hyperparameters only $BS$ plays a decisive role: it is the only factor crossing the decision threshold ($\log BF$ of $9.86$ and $6.88$ under $P$ and $F_1$, and $5.18$ under $R$, only $0.08$ short of $5.26$ and hence marginal), and the difference between $BS=16$ and $64$ crosses the threshold under all three responses ($\log BF_{c}=11.08$, $6.11$, $7.93$), so the advantage of $h_3$ over $h_5$ comes mainly from changing $BS$ from $32$ to $16$. None of the differences between the other five factors crosses the threshold: $WUR$ and $TC$ reach only $\log BF=4.37$ and $3.57$ under $P$ (against thresholds $5.26$ and $4.30$) and cross under none of the three, $ES$, $LR$ and $TW$ are further away; the values $WUR=0.2$ and $LR=5\times10^{-5}$ taken by $h_3$ are therefore not chosen because they are significantly better than the other levels but because they cannot be distinguished at the resolving power of this design, which also explains why the $F_1$ of $h_{10}$ and $h_3$ differ by only $0.0019$. To tune the model further one should therefore first refine the grid on $BS$ (for instance between $8$ and $16$), and raise the error degrees of freedom by increasing the number of independent splits without enlarging the candidate-model set; otherwise the $0.06$--$0.09$ difference between $BS=16$ and $32$ will remain undecidable in this design, and the choice among the levels of the other five factors requires separate replicated experiments.
\textbf{(7) Construction of the vote-aggregated model.} Ranking the 18 candidate models in decreasing order of $F_1$ gives
\begin{align}
h_3,\ h_{10},\ h_5,\ h_2,\ h_{16},\ \dots
\end{align}
Pairwise comparison of adjacent models by the Bayesian test gives Table~\ref{tab:h3h10h5}.

\begin{table}[!htbp]
\centering
\small
\caption{Bayesian tests of the $F_1$ differences between adjacent models.}
\label{tab:h3h10h5}
\begin{tabular}{ccccc}
\toprule
Hypothesis & $Pr(H_0)$ & $BF$ & Corrected threshold & Significance \\
\midrule
$H_0: h_3>h_{10}$ vs $H_1: h_3<h_{10}$ & 0.8394 & 5.23  & $1\cdot e(F_1)$   & Bare mention \\
$H_0: h_{10}>h_5$ vs $H_1: h_{10}<h_5$ & 0.9997 & $>500$ & $150\cdot e(F_1)$ & Very strong \\
$H_0: h_5>h_2$ vs $H_1: h_5<h_2$ & 0.8165 & 4.45  & $1\cdot e(F_1)$ & Bare mention \\
\bottomrule
\end{tabular}
\par\smallskip
{\footnotesize \footnotesize Note: $e(F_1)=1.98$. \textbf{Conclusion:} $h_3$ and $h_{10}$ do not differ significantly, but both are significantly better than $h_5$ and the other models.}

\end{table}

Ranking the 18 candidate models by decreasing $F_1$, models $h_3$ and $h_{10}$ are significantly better than the others while not differing significantly from each other, so they can be further aggregated by voting. Applying incremental voting step by step, the aggregated model $\{h_3+h_{10}\}$ obtained from the two models is the best; see Table~\ref{tab:h3h10}.

\begin{table}[!htbp]
\centering
\small
\caption{Bayesian test comparing the $\{h_3+h_{10}\}$ model with $h_3$.}
\label{tab:h3h10}
\begin{tabular}{ccccccc}
\toprule
Measure & $h_5$ & $h_3$ & $\{h_3+h_{10}\}$ & $BF$ & Corrected threshold & Significance \\
\midrule
$P$    & 0.79982 & 0.81390 & 0.81743 & 6.20 & $1\cdot2.17$ & Bare mention \\
$R$    & 0.75964 & 0.76553 & 0.76624 & 1.39 & $1\cdot2.12$ & No difference \\
$F_1$  & 0.77921 & 0.78898 & 0.79100 & 3.58 & $1\cdot1.98$ & Bare mention \\
\bottomrule
\end{tabular}
\par\smallskip
{\footnotesize \footnotesize Note: the $h_5$ column is the result of the AGED hyperparameter configuration under $15{\times}2$ BCV.}

\end{table}

\begin{figure}[!htbp]
\centering
\includegraphics[width=0.72\textwidth]{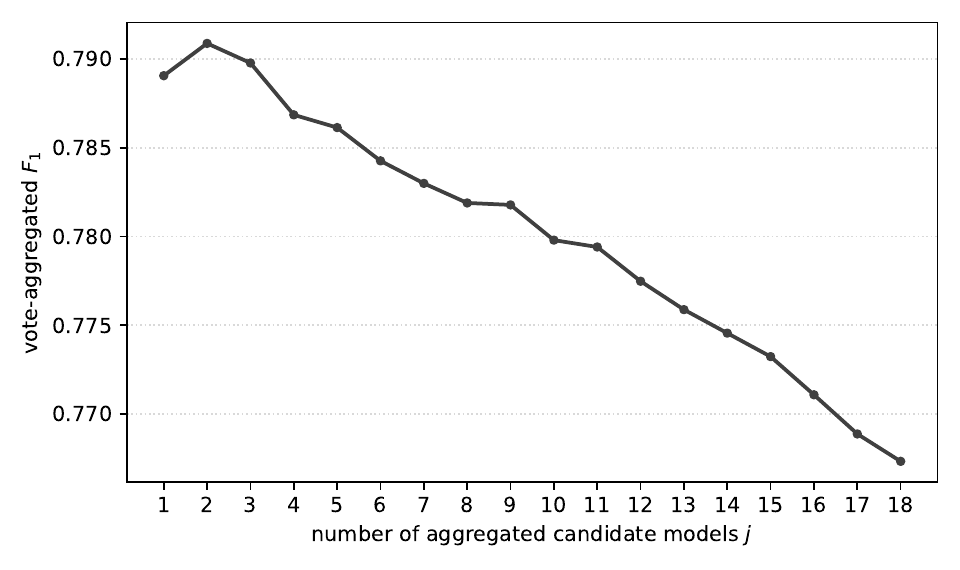}
\caption{Incremental vote aggregation (from $h_3$ and $h_{10}$ onward).}
\label{fig:increvote}
\end{figure}

Figure~\ref{fig:increvote} shows that the incremental vote-aggregated model reaches its maximum at $\{h_3,h_{10}\}$ (the first of the 100 repetitions).

\begin{table}[!htbp]
\centering
\small
\caption{Distribution of the best aggregated model over 100 repetitions of the incremental vote aggregation.}
\label{tab:optdist}
\begin{tabular}{cccccc}
\toprule
Best aggregated model & $h_3$ & $\{h_3+h_{10}\}$ & $\{h_3+h_{10}+h_5\}$ & other \\
\midrule
counts ($m=15$) & 9  & 88 & 3 & 0 \\
counts ($m=19$) & 3  & 97 & 0 & 0 \\
\bottomrule
\end{tabular}
\par\smallskip
{\footnotesize \footnotesize Note: $F_1$ is the selection measure throughout; here $h_3$, $h_{10}$ and $h_5$ denote the vote aggregation of three models.}

\end{table}

\textbf{(8) Evaluation of the vote-aggregated model on the open test set of FrameNet 1.7.}

\begin{table}[!htbp]
\centering
\small
\caption{Evaluation of the vote-aggregated model on the open test set of FrameNet 1.7.}
\label{tab:opentest}
\begin{tabular}{ccccc}
\toprule
Measure & AGED & $h_3$ & $\{h_3+h_{10}\}$ & $\{h_3+h_{10}\}$ \\
\midrule
 & HO & $m=15$ & $m=15$ & $m=19$ \\
$P$    & 0.7402 & 0.7678 & \textbf{0.7712} & 0.7707 \\
$R$    & \textbf{0.7546} & 0.7451 & 0.7450 & 0.7453 \\
$F_1$  & 0.7473 & 0.7563 & \textbf{0.7579} & 0.7578 \\
\bottomrule
\end{tabular}
\par\smallskip
{\footnotesize \footnotesize Note: results when the number of splits of the $m{\times}2$ BCV is raised from $m=15$ to $19$.}

\end{table}

The best model $h_3$ selected above was retrained on a larger corpus (with the example sentences added) under the $15{\times}2$ BCV scheme, giving Table~\ref{tab:example}.

\begin{table}[!htbp]
\centering
\small
\caption{Evaluation on the open test set of $h_3$ retrained on FrameNet 1.7 with the example sentences.}
\label{tab:example}
\begin{tabular}{cccccccc}
\toprule
Measure & SOTA* & AGED & $h_3$ & $h_3$ & $h_3$ & $h_3$ & \\
\midrule
 & HO & HO & $m=3$ & $m=7$ & $m=11$ & $m=15$ & \\
$P$    & 0.7580 & 0.7584 & 0.7656 & 0.7670 & 0.7695 & \textbf{0.7695} & \\
$R$    & \textbf{0.7805} & 0.7787 & 0.7734 & 0.7757 & 0.7760 & 0.7766 & \\
$F_1$  & 0.7691 & 0.7684 & 0.7695 & 0.7713 & 0.7728 & \textbf{0.7730} & \\
\bottomrule
\end{tabular}
\par\smallskip
{\footnotesize \footnotesize * SOTA is the result on FrameNet 1.7 with the example sentences and the FE definitions.}

\end{table}

With the same hyperparameter configuration as AGED and the $15{\times}2$ BCV vote-aggregated model, on the test set of Ce Zheng et al. (2022) (the open test set of FrameNet 1.7) we obtain $P=0.75523$, $R=0.74444$ and $F_1=0.74980$, slightly above the $F_1=0.7473$ of AGED on the test set. It should be noted that the vote aggregation here follows the distributionally constrained scheme: the 31 two-fold CVs with the smallest KL distance among the candidate splits of a $2000{\times}2$ BCV form the $31{\times}2$ BCV, and votes are accumulated in increasing order of KL distance, the result reported being that of the first 15 folds. This differs from Table~\ref{tab:example}, where the model is selected by $F_1$ among the 18 candidate models and retrained with the example sentences added, so the absolute levels of the two should not be compared directly.

\textbf{(9) Summary of the SRL experiments on FrameNet 1.7.}

(i) Minimum sample size $n$: analysing the minimum sample size required for the class distribution of semantic roles to be consistent between the training and validation sets, the split of Ce Zheng et al. (2022) --- the commonly used approximately $8{:}1$ split for SRL on FrameNet --- cannot satisfy the requirement, whereas a $5{:}5$ split can.

(ii) Significance of the model: for $m\ge3$ the model learned passes the Bayesian test of significance, that is, the sub-models of the $m{\times}2$ BCV are not random predictors, so that a vote-aggregated model can be built.

(iii) Optimal model: under $m{\times}2$ BCV, the best model among the 18 candidates is $h_3$ and the second best is $h_{10}$; under the Bayesian tests both $h_3$ and $h_{10}$ are significantly better (very strong evidence) than the optimal configuration of Ce Zheng et al. (2022) (AGED), namely $h_5$. Aggregating $h_3$ and $h_{10}$ by voting gives $\{h_3+h_{10}\}$, a slight further improvement over $h_3$ with bare-mention evidence.

(iv) Evaluation on the open test set of FrameNet 1.7: the $F_1$ of the aggregated model $\{h_3+h_{10}\}$ reaches 0.7579, about 1\% above the 0.7473 of the AGED configuration of Ce Zheng et al. (2022).

(v) Importance of features and hyperparameters: by the analysis of variance under the equal-correlation assumption of Sect. 7 ($\sigma^{2}$ estimated by $MS_{e}$ and integrated out, the decision threshold inverted from the $5\%$ quantile of the $F$ test as in \eqref{eq:BFtest2}), $BS$ is the only factor crossing the threshold ($\log BF$ of $9.86$ and $6.88$ under $P$ and $F_1$, and $5.18$ under $R$, only $0.08$ short of $5.26$ and hence marginal), and the difference between $BS=16$ and $BS=64$ crosses the threshold under all three responses, so that the improvement of the best model $h_3$ over AGED ($h_5$) comes mainly from changing $BS$ from $32$ to $16$; $WUR$ and $TC$ come closest to their thresholds under precision ($\log BF=4.37$ and $3.57$, against $5.26$ and $4.30$) without crossing them ($3.57$ still $0.73$ short of $4.30$), and $ES$, $LR$ and $TW$ are further away under all three responses, so that the choice of whether to concatenate the target-word vector ($TC$) or how to weight the attention of the target word ($TW$) cannot be declared significant in this design and one can only take the level that is best in point estimate ($TC=0$, $TW=1$).

(vi) Reproducibility of the results: both for selecting the optimal model and for the Bayesian tests of features and hyperparameters, the modeling by $m{\times}2$ BCV Bayesian inference is clearly more reproducible than under the conventional single hold-out split; the selection of the best model is reproducible with probability 0.93 under $15{\times}2$ BCV and 0.99 under $29{\times}2$ BCV, against only about 0.60 for a single hold-out split (Table~\ref{tab:reproMS}); the importance and the level comparisons of the features and hyperparameters carry a further piece of robustness evidence, namely that $BS$ ranks first under all three responses and that the difference between $BS=16$ and $64$ holds under all three, so that the conclusion does not change with the choice of response ($P$, $R$ or $F_1$).

\section{Conclusion}

For supervised learning on text data, the commonly used hold-out validation lacks a corresponding statistical inference, which is the main reason for its low reproducibility and limited credibility. This paper therefore treats data splitting as an experimental design and, drawing on the factorial effect model and analysis of variance of statistics, establishes a Bayesian inference framework that covers the whole modeling process. Bayesian inference is adopted because the estimates of performance measures are not normally distributed and because the results of repeated splits are mutually correlated, so that the classical factorial effect model and analysis of variance have to be modified accordingly.

For a given text data set $D_n$, we assume that the label classes in the corpus follow a multinomial distribution, that each annotation unit is assigned at random to the training or the validation set, and that the prior of each class is the non-informative uniform Dirichlet distribution. The posterior distributions of the label frequencies of the training and validation sets are then also Dirichlet, and the KL divergence between them is obtained. We further prove that, as the sample size grows, the expectation of the discrepancy between the training and validation distributions (KL divergence and JS divergence) tends to a finite constant for both $5{:}5$ and $8{:}2$ splits; the result concerns the expectation, a single split still fluctuating at random; under power-law long tails the premises of the analytic derivation no longer hold, and the corresponding regularities are supported empirically by Monte Carlo simulation, which also confirms that the KL divergence of the $5{:}5$ split is smaller than that of the $8{:}1$ and $8{:}2$ splits. Taking the distributional consistency of the training and validation sets as a basic requirement, we also discuss the minimum sample size needed for supervised learning on text data.

We derive the Bayesian posterior distributions of the simple-average and the vote-aggregated estimators of $P,R,F_1$ under block-regularized cross-validation ($m{\times}2$ BCV), and prove that the expectation of the vote-aggregated estimator does not decrease with $m$ and is strictly larger than that of the simple-average estimator, and that its limit as $m$ tends to infinity exists and is a non-trivial upper bound which characterizes the highest performance attainable by a model under $m{\times}2$ BCV. Moreover, when the sub-models are weak classifiers ($p^{(i,k)}>1/d$), vote aggregation makes the mode, the expectation and the signal-to-noise ratio of the class posterior probabilities increase with $m$, the increase being larger for more classes; this is precisely the source of the improved robustness of the estimates under vote aggregation.

For the selection and importance analysis of features and hyperparameters, we first give the Bayesian test for comparing two models, and then derive the Bayesian test of model significance (which decides whether each candidate model is significantly better than random guessing). On this basis we introduce the assumption that the candidate models share the same correlation ($\rho$) into the analysis of variance of the orthogonal design, and prove that this assumption leaves both $F$ and $2\log BF$ for comparing the factors unchanged, that $MS_{e}$ estimates exactly the noise $\sigma^{2}(1-\rho)$ of a contrast, and that $\rho$ is therefore needed only for intervals of absolute levels; on that basis we obtain the significance tests of the features and hyperparameters, the ranking of their importance, and the multiple comparisons among the levels of a significant feature (the $Tukey$ simultaneous interval and the Bayes factor both reported), none of whose criteria requires $\rho$ to be estimated. Along the way we also give the transform of the bounded measures $P$, $R$ and $F_1$ to the log-odds scale on which the decomposition is exact, the closed form of the correlation between $P$ and $R$ within a model, and the blockwise additivity of the log marginal likelihood, whose residual is the lack-of-fit term.

On this basis we construct the incremental vote-aggregation model, and take the mode of its vote-aggregated estimate as the final performance of the model on a given data set $D_n$.

This paper provides a complete Bayesian inference methodology for the whole process of text-data modeling and a more reliable route to it. It should be emphasized that the framework is not restricted to classical statistical models or to small and medium-scale experiments: in the few-shot fine-tuning of large pretrained models, where the annotated corpus and the validation set are smaller and the conclusions more sensitive to splitting, block constraints on document integrity and the variance reduction of vote aggregation are all the more valuable, so that the method also applies to the selection of features, prompts and hyperparameters in the fine-tuning of large models. Future work will apply the framework to the fine-tuning evaluation of larger pretrained models and study the trade-off between the number of resampling repetitions $m$ and the fine-tuning cost.

\bibliographystyle{plainnat}
\bibliography{references_en}

\end{document}